\documentclass[10pt,twocolumn,letterpaper]{article}

\usepackage[pagenumbers]{template}      %

\usepackage{multirow} 
\usepackage[table]{xcolor}
\usepackage[T1]{fontenc}    %
\usepackage{microtype}      %
\usepackage{tcolorbox}
\usepackage{array}
\usepackage{pifont}
\usepackage{tikz}
\usepackage{float}
\usepackage{stfloats}

\newcommand{\numtasks}{\ensuremath{8}}
\newcommand{\qwenThreeZero}{\mbox{Qwen-VL-3\,32B}}  
\newcommand{\qwenThreeFive}{\mbox{Qwen-VL-3.5\,27B}}  
\newcommand{\gemmaFour}{\mbox{Gemma-4-E4B}}  

\newcommand{\projectlink}{{\footnotesize\hypersetup{urlcolor=magenta}\url{https://potpov.github.io/vlm-drawing/}}}
\newcommand{\taskspacelink}{{\footnotesize\url{https://potpov.github.io/vlm-drawing/space}}}

\definecolor{gtgreen}{HTML}{22A046}
\providecolor{predblue}{HTML}{154ABD}

\newcommand{\cmark}{\ding{51}}
\newcommand{\xmark}{\textcolor{black!30}{\ding{55}}}

\newcommand{\slot}[1]{\texttt{\{#1\}}}

\providecommand{\galdir}{figs/qualitatives}
\newcommand{\galcell}[2]{{\setlength{\fboxsep}{0pt}\setlength{\fboxrule}{0.4pt}%
  \fbox{\includegraphics[width=#1]{\galdir/#2}}}}
\newcommand{\galcap}[2]{\parbox[t]{#1}{\centering\scriptsize #2}}

\newcommand{\galrowp}[2]{\raisebox{0.5#1}[0pt][0pt]{%
  \rotatebox[origin=c]{90}{\parbox{#1}{\centering\scriptsize\textbf{#2}}}}}
\newcolumntype{?}{!{\color{black!25}\vrule width 0.6pt}}

\newlength{\galwimg}\newlength{\galwimggap}\newlength{\galwimgtrip}
\newcommand{\galimgwidths}{%
  \setlength{\galwimggap}{6pt}%
  \setlength{\galwimg}{\dimexpr(\linewidth-4.8pt-8pt-\galwimggap)/6\relax}%
  \setlength{\galwimgtrip}{\dimexpr3\galwimg+6.4pt\relax}}
\newcommand{\gtrip}[1]{\galcell{\galwimg}{#1_input.png} & \galcell{\galwimg}{#1_base.png} & \galcell{\galwimg}{#1_ours.png}}
\newcommand{\itask}[1]{\multicolumn{6}{@{}c@{}}{\textbf{#1}}}
\newcommand{\ibal}[1]{\parbox[t]{\galwimgtrip}{\scriptsize\leftskip=0pt plus .5\hsize
  \rightskip=\leftskip\parfillskip=0pt\spaceskip=\fontdimen2\font\relax#1}}
\newcommand{\icaps}[2]{\multicolumn{3}{@{}c@{\hspace{\galwimggap}}}{\ibal{#1}} & \multicolumn{3}{@{}c@{}}{\ibal{#2}}}

\usepackage{microtype}
\definecolor{cvprblue}{rgb}{0.21,0.49,0.74}
\usepackage{subfiles}
\usepackage[pagebackref,breaklinks,colorlinks,allcolors=cvprblue]{hyperref}

\def\confName{}
\def\confYear{}

\title{Measuring and Improving Drawing Abilities in Vision-Language Models\\through the Lens of Human Cognition}

\author{
\begin{tabular}{cccc}
Marco Cipriano$^{1}$ & Hannah Gao$^{2}$ & Idan Shenfeld$^{2}$ & Gerard de Melo$^{1}$\\
{\tt\small marco.cipriano@hpi.de} & {\tt\small hanngao@mit.edu} & {\tt\small idanshen@mit.edu} & {\tt\small gdm@demelo.org}
\end{tabular}\\[1.2em]
\begin{tabular}{cc}
Antonio Torralba$^{2}$ & Yael Vinker$^{2,3}$\\
{\tt\small torralba@mit.edu} & {\tt\small yael.vinker@weizmann.ac.il}
\end{tabular}\\
\rule{0pt}{1.8em}{\small $^{1}$Hasso Plattner Institute \quad
$^{2}$MIT CSAIL \quad
$^{3}$Weizmann Institute of Science}
}

\begin{document}

\maketitle
\addtocontents{toc}{\protect\setcounter{tocdepth}{-1}}
\begin{abstract}
Alongside language, drawing is a fundamental means by which humans communicate ideas and reason visually. Despite growing interest in giving AI systems this capability, what it means for a model to draw remains poorly defined. Existing methods focus on individual drawing tasks, leaving open whether AI systems can acquire general-purpose drawing abilities.
Building on research in human cognition, we introduce a unified drawing task space\footnote{\taskspacelink.} organized along two dimensions: the source of visual content and the degree of transformation required.
Mapping existing methods onto this space shows that drawing capabilities remain fragmented across specialized systems. We then introduce a benchmark of \numtasks{} tasks spanning different regions of the space and evaluate 20 open-weight and closed-source VLMs. 
Strong models perform well on symbolic tasks such as plotting functions but struggle to place strokes precisely relative to visual input. Reasoning improves coarse spatial decisions but not precise stroke placement.
Finally, we construct synthetic training data guided by the task space. Fine-tuning on this data improves stroke placement, with gains transferring to unseen tasks while largely preserving general language performance.
Project page: \projectlink
\end{abstract}    
\section{Introduction}
\begin{figure}[t]
    \centering
    \begin{minipage}[c]{0.4\linewidth}
        \centering
        \includegraphics[width=\linewidth]{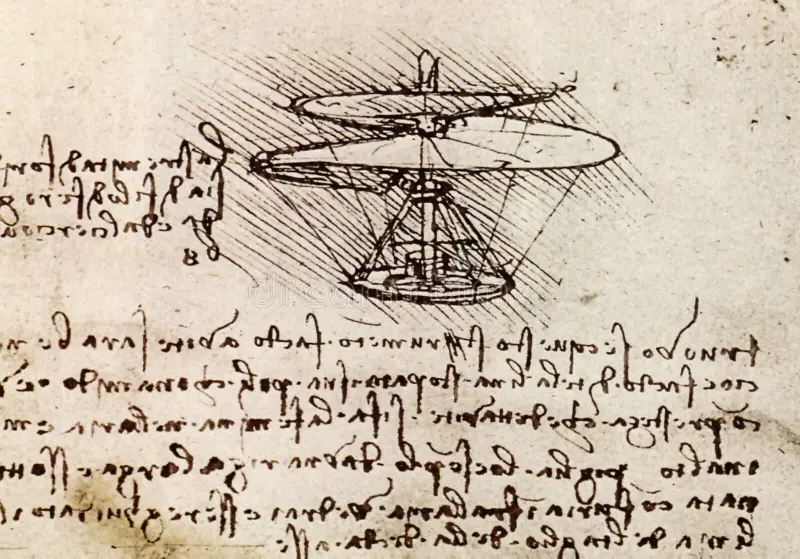}

        \small (a) Leonardo da Vinci
    \end{minipage}
    \hfill
    \begin{minipage}[c]{0.4\linewidth}
        \centering
       \includegraphics[width=\linewidth,trim={1.5cm 12cm 1.2cm 5cm},
    clip]{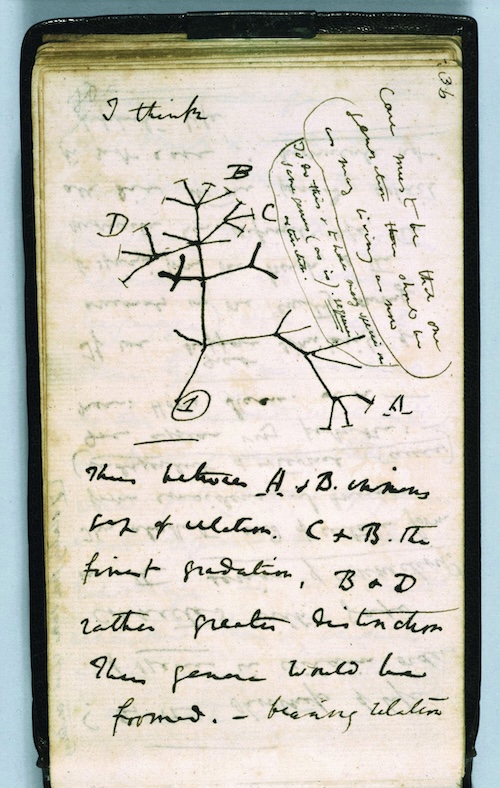}

        \small (b) Charles Darwin
    \end{minipage}

    \caption{
        \emph{Drawing as a tool for visual thinking.}
        (a) Leonardo da Vinci's aerial screw (late 15th century) illustrates
        how drawing can support the exploration of novel
        mechanical designs.
        (b) Charles Darwin's evolutionary tree (1837)
        illustrates how drawing can help develop and
        communicate abstract scientific ideas.
    }
    \label{fig:davinci}
\end{figure}

Drawing begins with a simple act: making marks on a surface.
Yet the resulting representation is remarkably rich, combining visual, spatial, and symbolic information.
A drawing can depict what is seen, communicate spatial relations, abstract away unnecessary detail, or give visual form to a new idea.
For example, Leonardo da Vinci used drawings to explore designs for flying machines centuries before powered flight became possible (\cref{fig:davinci}).
Drawing has therefore been widely used in cognitive science, psychology, and neuroscience to investigate how humans perceive, organize, reason about, and communicate information~\cite{raimo2021neural,fan2023drawing,tversky2013visualizing}.

Drawing also has a long history in computer vision, graphics, and human-computer interaction, spanning sketch understanding~\citep{eitz2012tuberlin,xu2023freehand}, stroke-based rendering~\citep{hertzmann2003survey}, sketch generation~\citep{ha2018sketchrnn,vinker2022clipasso}, sketch-based design~\citep{kazi2017dreamsketch,igarashi1999teddy}, and interactive drawing tools~\citep{lee2011shadowdraw,kazi2014draco}.
These approaches, however, largely target specific tasks and applications rather than drawing as a general-purpose tool.
More recently, large language models (LLMs) have opened new possibilities, from generating drawings from language \cite{vinker2025sketchagent} to incorporating graphical actions into model reasoning~\citep{hu2024sketchpad,collins2026sketchvlm,menon2024whiteboard}.
Yet existing works remain largely limited to constrained graphical actions, such as auxiliary lines, bounding boxes, or annotations, rather than the free-form drawing humans use to explore, develop, and communicate ideas.
More fundamentally, we lack a common framework for characterizing and evaluating drawing as a general-purpose capability, making it difficult to assess the breadth of current models' abilities and identify their limitations.

\looseness=-1
To address this gap, we introduce a unified drawing task space grounded in research on human drawing across cognitive science, psychology, neuroscience, and design.
Inspired by accounts of the cognitive processes involved in drawing~\citep{fan2023drawing}, we organize tasks along two dimensions: \emph{the source of visual content}, ranging from memory to perception, and \emph{the degree of transformation}, ranging from faithful reproduction to invention.
The space relates tasks from different research traditions, and provides a common framework for evaluating and developing computational drawing capabilities.

We first map existing computational drawing methods onto this space, showing that drawing capabilities remain fragmented across specialized systems.
We then develop a benchmark of \numtasks{} tasks spanning different regions of the space and evaluate 20 open-weight and closed-source VLMs.
Our results reveal uneven drawing abilities: while the strongest models perform well on structured symbolic tasks, such as plotting mathematical functions, most struggle to place strokes precisely relative to visual input.
In particular, 15 of 20 models achieve near-zero success in closing an open polygon with a single straight line.
Reasoning improves certain spatial decisions but does not consistently improve fine-grained stroke placement, highlighting a gap between determining what to draw and executing the corresponding graphical actions accurately.

Finally, we use the same task space to guide the generation of synthetic training data and investigate whether drawing abilities learned from simple tasks transfer to more complex, unseen ones.
We train three open-weight VLMs using a two-stage procedure combining drawing-specific supervised fine-tuning with on-policy distillation to recover reasoning behavior.
Despite the simplicity of the training data, the resulting models improve on several unseen benchmark tasks, including complex-figure copying, shape completion, and object sketch generation, without object-level sketch supervision.
General language and multimodal benchmark performance is also largely preserved.

Together, our work establishes a framework for systematically studying drawing capabilities in AI systems and provides initial evidence that these capabilities can be improved and transferred across different drawing tasks.

\begin{figure*}[t]
    \centering
    \includegraphics[width=\linewidth]{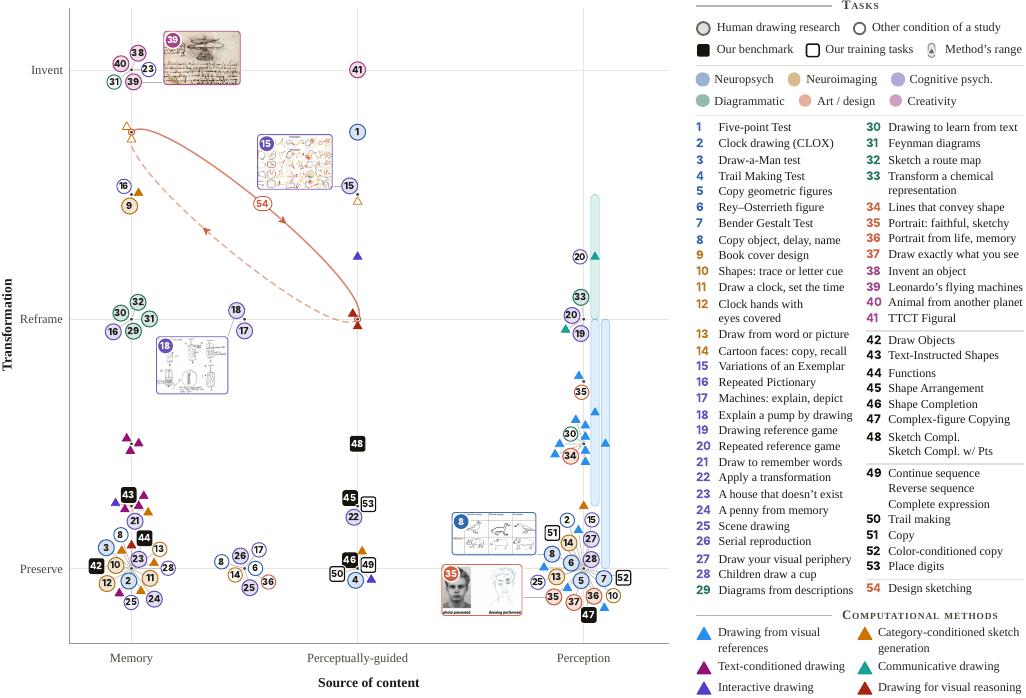}
    \caption{\textbf{Our drawing task space.} Tasks are positioned by their source of content (horizontal) and degree of transformation (vertical); numbers refer to the task list on the right.
Circles represent human drawing tasks, colored by research discipline.
Triangles represent computational drawing methods, colored by method family; shaded areas indicate the range each method covers.
Filled and outlined squares indicate our benchmark and training tasks (\cref{sec:benchmark,sec:learning_to_draw}). Full interactive version: \taskspacelink.}
    \label{fig:sketch_tasks_in_space}
\end{figure*}   

\section{Related Work}
Our work builds on research in human drawing and cognition, which informs the construction of our drawing task space. We discuss the relevant cognitive literature and its relationship to our framework in \cref{sec:taskspace}. Here, we focus on computational approaches to drawing and the evaluation of drawing capabilities in AI systems.

\paragraph{Computational Drawing}
Computational drawing spans a wide range of tasks and representations.
Early approaches used rule-based methods to generate stylized drawings from images or 3D models, controlling stroke placement, density, and style~\citep{salisbury1994interactive,salisbury1997orientable,kalnins2002wysiwyg,decarlo2002stylization,markosian1997real,hertzmann2003survey}.
Learning-based approaches subsequently enabled free-form sketch generation, often modeling drawings as stroke sequences learned from large sketch datasets~\citep{ha2018sketchrnn,bhunia2020pixelor,das2020beziersketch,ribeiro2020sketchformer,wang2023sketchknitter}.
Later approaches leverage pretrained vision-language and diffusion models to guide the optimization of vector strokes for image- and text-conditioned drawing~\citep{vinker2022clipasso,vinker2023clipascene,frans2022clipdraw,xing2023diffsketcher,arar2025swiftsketch}.
More recently, language models have been used to generate vector graphics as code, such as SVG or TikZ~\citep{rodriguez2025starvector,xing2025llm4svg,yang2025omnisvg,belouadi2024automatikz,sharma2024visioncheckup}, and drawings directly through graphical commands, including open-vocabulary sketch generation~\citep{vinker2025sketchagent,du2026teaching,greydanus2026pengpt}.
Other approaches incorporate drawing into model reasoning~\citep{collins2026sketchvlm,wu2026reinforcing}, toward using drawing as a tool for thinking.
However, these methods largely restrict drawing to simple graphical operations, such as auxiliary lines, bounding boxes, or annotations, leaving broader free-form drawing capabilities unexplored.

\paragraph{Evaluating Drawing Capabilities}
Evaluations of computational drawing have traditionally been tailored to individual tasks.
For reconstruction and image-conditioned drawing, evaluations commonly measure geometric similarity, correspondence to visual references, and perceptual quality~\citep{mo2021virtualsketching,li2019photosketching,arar2025swiftsketch}.
Sketch generation is often assessed through recognizability using pretrained classifiers or vision-language models~\citep{song2018shortcut,bhunia2020pixelor,vinker2022clipasso,xing2023diffsketcher}, distributional similarity using metrics such as FID~\citep{das2020beziersketch,ge2021creative}, or human judgments of visual quality, style, recognizability, and creativity~\citep{berger2013style,vinker2022clipasso,kampelmuhler2020synthesizing,ge2021creative}.
Recent work has begun to examine drawing within general-purpose models.
Most closely related to ours, SketchVLM~\citep{collins2026sketchvlm} introduces a training-free framework that enables VLMs to produce SVG annotations over input images, evaluating both visual reasoning and drawing tasks such as part labeling and connecting dots.
Whereas SketchVLM uses drawing to support and explain visual reasoning, our work treats drawing as the object of study, evaluating it as a general-purpose capability.
We introduce a unified task space to characterize and evaluate drawing across diverse activities, and investigate whether drawing abilities learned from simple tasks transfer to more complex, unseen ones.
\vspace{-0.2cm}
\section{A Unified Drawing Task Space}
\label{sec:taskspace}
Drawing has been widely used to study human cognition, including visuospatial construction~\citep{gainotti2018constructional,melrose2013association,bai2021visuospatial}, visual memory~\citep{bainbridge2019drawings,wammes2016drawing,ferber2007shared}, executive function~\citep{royall1998clox,lee2008neural}, conceptual knowledge~\citep{karmiloff1990constraints}, and communication~\citep{fan2020pragmatic,huey2023explanatory}, across behavioral, clinical, and neuroimaging studies~\citep{trojano2009cognitive,raimo2021neural}.
\citet{fan2023drawing} integrate several of these research traditions into a unified cognitive account, describing how perception, memory, and social inference contribute to different drawing activities.
However, these processes often overlap, making their relative contributions difficult to isolate in individual tasks, particularly when comparing humans and AI systems.

Building on these insights, we introduce a unified drawing task space organized along two more directly observable dimensions: the \emph{source of content} and the \emph{degree of transformation}.
These dimensions allow us to map drawing tasks from different disciplines into a common space (\cref{fig:sketch_tasks_in_space}).
We discuss connections to prior frameworks in Appendix~\ref{app:TaskSpaceLiterature}.

\paragraph{Source of Content}
The first axis describes the extent to which a drawing's content comes from an available visual reference or must be constructed from memory and prior knowledge.
This distinction is well established in cognitive neuroscience: drawing from observation and memory engage overlapping but partly distinct neural processes~\citep{ferber2007shared,miall2009drawing,raimo2021neural}.
We distinguish three regions along this continuum:
\begin{itemize}
    \item[] \textbf{Memory-based:} Content is derived from episodic or semantic memory without an available visual reference, as in recalling a previously observed figure or drawing a familiar object.
    \item[] \textbf{Perceptually-guided:} Visual input provides partial information or constraints, requiring prior knowledge to complete or extend the representation, as in completing a partial sketch.
    \item[] \textbf{Perception-based:} Content is determined by a given visual reference, as in copying a figure or an observed scene.
\end{itemize}

\paragraph{Transformation} The second axis describes how much a drawing must depart from its source, ranging from faithful reproduction to reinterpretation and invention.
Research on communicative drawing shows that people adapt visual representations to their goals, selectively emphasizing, simplifying, or omitting features~\citep{fan2020pragmatic,huey2023explanatory}.
We distinguish three regions along this continuum:
\begin{itemize}
    \item[] \textbf{Preserve:} Tasks that require faithful reproduction of existing visual content or structure, as in copying a figure or recalling a previously observed drawing.
    \item[] \textbf{Reframe:} Tasks that require reorganizing or reinterpreting information into a different visual form, often to reveal relationships or emphasize particular aspects, as in constructing an explanatory diagram.
    \item[] \textbf{Invent:} Tasks that require developing new concepts, structures, or visual representations beyond what is given, as in designing a novel mechanism or inventing a notation.
\end{itemize}

\noindent A task's position along this axis also reflects how strongly its output is constrained: preserve tasks typically admit a narrow range of correct drawings, reframe tasks allow multiple representations of given content, and invent tasks leave both content and representation open.

\paragraph{Human Drawing Tasks}
We populate the space with tasks from cognitive psychology, neuropsychological assessment, neuroimaging, diagrammatic reasoning, art and design, and creativity research.
Each task is positioned according to its primary source of content and degree of transformation.
\cref{fig:sketch_tasks_in_space} presents an overview, with selected visual examples.
This organization reveals patterns across drawing tasks studied in different disciplines.
For example, copying and recalling a complex figure share similar representational goals but differ in their reliance on perception and memory.
Neuropsychological assessments tend to concentrate near the preserve end of the transformation axis, consistent with their emphasis on reliably scorable outputs.
Invention is comparatively underexplored: in the literature we surveyed, this region is sparsely populated, primarily by creativity tests and historical examples rather than controlled experimental studies.
This may reflect the difficulty of systematically evaluating open-ended drawing activities.

\paragraph{Computational Drawing Methods}
We further use the task space to examine the scope of existing computational drawing methods.
We position representative methods according to the drawing tasks they were designed to address, grouping them into six families (colored triangles in \cref{fig:sketch_tasks_in_space}): drawing from visual references~\cite{salisbury1994interactive,winkenbach1996rendering,salisbury1997orientable,li2019photosketching,liu2020neural,vinker2022clipasso,vinker2023clipascene,arar2025swiftsketch,yi2019apdrawinggan,chan2022linedrawings,winnemoller2012xdog,10.1145/882262.882354,judd2007apparent,huang2019learning}, category-conditioned sketch generation~\cite{ha2018sketchrnn,bhunia2020pixelor,das2020beziersketch,wang2023sketchknitter,ge2021creative,lake2015human,lin2020sketch}, text-conditioned drawing~\cite{xing2023diffsketcher,jain2023vectorfusion,wu2023iconshop,xing2024svgdreamer,tang2024strokenuwa,vinker2025sketchagent}, communicative drawing~\cite{mihai2021learning,qiu2022emergent}, interactive drawing~\cite{davis2016cocreative,huang2020scones,fan2019collabdraw}, and drawing for visual reasoning~\cite{hu2024sketchpad,collins2026sketchvlm,menon2024whiteboard}.

As shown in \cref{fig:sketch_tasks_in_space}, existing computational methods collectively span diverse regions of the task space, but their coverage is uneven and fragmented across specialized systems.
Most approaches address perception-based reproduction, such as translating photographs into line drawings, or memory-based generation from categories and text.
Perceptually-guided drawing remains underexplored, and individual methods rarely span different sources of visual content.
In contrast, human drawing research investigates a broader range of activities, often comparing drawing from observation and memory within the same study.
General-purpose VLMs offer the potential to draw flexibly across these settings, but the extent of their capabilities remains unclear.
We investigate this through a systematic evaluation.

\section{Evaluating Drawing Capabilities in Vision-Language Models}
\label{sec:benchmark}
Building on our task space (\cref{sec:taskspace}), we develop a benchmark to systematically evaluate drawing capabilities in general-purpose VLMs. We select \numtasks{} tasks spanning different sources of visual content and degrees of transformation, prioritizing tasks that can be systematically generated and evaluated. The benchmark provides an initial evaluation across the task space and can be extended with additional tasks of increasing complexity. We evaluate open-weight and closed-source models using a common drawing representation and task-specific metrics.

\begin{table*}[t]
\centering
\footnotesize
\setlength{\tabcolsep}{.35em}
\renewcommand{\arraystretch}{1.0}

\begin{tabular}{@{}c@{\hspace{.4em}}l ? c ? cccc ccc}
\toprule
& \textbf{Model / Reasoning} & \shortstack{\textbf{Perception-based~$\downarrow$}} & \multicolumn{4}{c}{\textbf{Perceptually-guided}~$\uparrow$} & \multicolumn{3}{c}{\textbf{Memory-based}~$\uparrow$} \\
\cmidrule(lr){3-3}\cmidrule(lr){4-7}\cmidrule(lr){8-10}
&& Complex-Figure & Shape & Shape & Sketch & Sketch & Draw & Text-Instructed & \multirow{2}{*}{Functions} \\
&& Copying & Completion & Arrangement & Compl. & Compl. w/ P. & Objects & Shapes & \\
&& {\scriptsize $n{=}19$} & {\scriptsize $n{=}100$} & {\scriptsize $n{=}100$} & {\scriptsize $n{=}114$} & {\scriptsize $n{=}114$} & {\scriptsize $n{=}100$} & {\scriptsize $n{=}100$} & {\scriptsize $n{=}50$} \\
\midrule
\multirow{14}{*}{\rotatebox[origin=c]{90}{\textit{Open models}}}
& LLaVA-OneVision-72B~\cite{li2024llavaonevision} \xmark & \phantom{000.00}\llap{150.91}\,\rlap{{\scriptsize$\pm$79}}\phantom{{\scriptsize$\pm$000}} & 0.00 & 0.00 & 0.07 & 0.06 & 0.00 & 0.02 & 0.00 \\
& Gemma-3-12B~\cite{gemmateam2025gemma3} \xmark & \phantom{000.00}\llap{79.34}\,\rlap{{\scriptsize$\pm$50}}\phantom{{\scriptsize$\pm$000}} & 0.00 & 0.00 & 0.07 & 0.06 & 0.00 & 0.04 & 0.02 \\
& Gemma-3-27B \xmark & \phantom{000.00}\llap{57.13}\,\rlap{{\scriptsize$\pm$35}}\phantom{{\scriptsize$\pm$000}} & 0.00 & 0.00 & 0.07 & 0.07 & 0.00 & 0.10 & 0.06 \\
& \gemmaFour \cmark & \phantom{000.00}\llap{43.32}\,\rlap{{\scriptsize$\pm$43}}\phantom{{\scriptsize$\pm$000}} & 0.00 & 0.20 & 0.16 & 0.19 & 0.04 & 0.30 & 0.10 \\
& InternVL3-38B~\cite{zhu2025internvl} \xmark & \phantom{000.00}\llap{31.81}\,\rlap{{\scriptsize$\pm$18}}\phantom{{\scriptsize$\pm$000}} & 0.00 & 0.00 & 0.05 & 0.09 & 0.01 & 0.13 & 0.04 \\
& InternVL3.5-8B \xmark & \phantom{000.00}\llap{99.12}\,\rlap{{\scriptsize$\pm$109}}\phantom{{\scriptsize$\pm$000}} & 0.00 & 0.18 & 0.07 & 0.08 & 0.02 & 0.34 & 0.08 \\
& Qwen-VL-2.5\,7B~\cite{bai2025qwen25vl} \xmark & \phantom{000.00}\llap{169.74}\,\rlap{{\scriptsize$\pm$382}}\phantom{{\scriptsize$\pm$000}} & 0.00 & 0.00 & 0.08 & 0.09 & 0.00 & 0.00 & 0.02 \\
& Qwen-VL-2.5\,32B \xmark & \phantom{000.00}\llap{112.85}\,\rlap{{\scriptsize$\pm$258}}\phantom{{\scriptsize$\pm$000}} & 0.03 & 0.01 & 0.11 & 0.21 & 0.04 & 0.40 & 0.08 \\
& Qwen-VL-3\,8B (Instruct)~\cite{yang2025qwen3} \xmark & \phantom{000.00}\llap{109.74}\,\rlap{{\scriptsize$\pm$78}}\phantom{{\scriptsize$\pm$000}} & 0.00 & 0.01 & 0.07 & 0.07 & 0.00 & 0.04 & 0.00 \\
& \qwenThreeZero{} (Instruct) \xmark & \phantom{000.00}\llap{36.70}\,\rlap{{\scriptsize$\pm$26}}\phantom{{\scriptsize$\pm$000}} & 0.00 & 0.02 & 0.06 & 0.09 & 0.02 & 0.15 & 0.02 \\
& Qwen-VL-3\,8B (Thinking) \cmark & \phantom{000.00}\llap{92.52}\,\rlap{{\scriptsize$\pm$62}}\phantom{{\scriptsize$\pm$000}} & 0.00 & 0.19 & 0.10 & 0.08 & 0.01 & 0.27 & 0.08 \\
& \qwenThreeZero{} (Thinking) \cmark & \phantom{000.00}\llap{40.62}\,\rlap{{\scriptsize$\pm$42}}\phantom{{\scriptsize$\pm$000}} & 0.00 & 0.50 & 0.13 & 0.17 & 0.05 & 0.63 & 0.62 \\
& \qwenThreeFive \cmark & \phantom{000.00}\llap{18.61}\,\rlap{{\scriptsize$\pm$12}}\phantom{{\scriptsize$\pm$000}} & 0.00 & 0.10 & 0.28 & 0.35 & 0.20 & 0.79 & 0.62 \\
& Qwen3.8-27B \cmark & \phantom{000.00}\llap{\textbf{3.66}}\,\rlap{{\scriptsize$\pm$2}}\phantom{{\scriptsize$\pm$000}} & \textbf{0.37} & \textbf{0.77} & \textbf{0.49} & \textbf{0.54} & \textbf{0.44} & \textbf{0.95} & \textbf{0.98} \\
\midrule
\multirow{6}{*}{\rotatebox[origin=c]{90}{\textit{Closed}}}
& GPT-5.4~\cite{singh2025openai} \cmark & \phantom{000.00}\llap{8.35}\,\rlap{{\scriptsize$\pm$5}}\phantom{{\scriptsize$\pm$000}} & 0.01 & 0.08 & 0.30 & 0.42 & 0.32 & 0.84 & 0.38 \\
& GPT-5.6-sol \cmark & \phantom{000.00}\llap{\textbf{2.08}}\,\rlap{{\scriptsize$\pm$1}}\phantom{{\scriptsize$\pm$000}} & 0.99 & 0.46 & 0.69 & 0.73 & \textbf{0.65} & 0.97 & \textbf{1.00} \\
& Claude Haiku 4.5~\cite{anthropic2025haiku45} \cmark & \phantom{000.00}\llap{18.52}\,\rlap{{\scriptsize$\pm$9}}\phantom{{\scriptsize$\pm$000}} & 0.09 & 0.13 & 0.17 & 0.26 & 0.07 & 0.63 & 0.24 \\
& Claude Opus 5~\cite{anthropic2026opus5} \cmark & \phantom{000.00}\llap{6.63}\,\rlap{{\scriptsize$\pm$14}}\phantom{{\scriptsize$\pm$000}} & 0.02 & 0.16 & 0.62 & 0.66 & 0.58 & 0.98 & 0.98 \\
& Gemini 3.8 Flash~\cite{googledeepmind2026gemini38flash} \cmark & \phantom{000.00}\llap{3.95}\,\rlap{{\scriptsize$\pm$3}}\phantom{{\scriptsize$\pm$000}} & \textbf{1.00} & \textbf{0.81} & \textbf{0.72} & \textbf{0.76} & 0.63 & \textbf{0.99} & 0.84 \\
& Gemini 3.5 Flash-Lite \cmark & \phantom{000.00}\llap{17.68}\,\rlap{{\scriptsize$\pm$16}}\phantom{{\scriptsize$\pm$000}} & 0.44 & 0.29 & 0.39 & 0.49 & 0.44 & 0.79 & 0.86 \\
\bottomrule
\end{tabular}
\caption{\textbf{Open and closed models on our drawing benchmark}, grouped by the source of content (Sec.~\ref{subsec:benchmark_task_description}). \emph{Perception-based} drawing combines the Bender-Gestalt and Rey-Osterrieth figures; we report the mean symmetric Chamfer distance in pixels $\pm$ standard deviation across figures (lower is better). \emph{Perceptually-guided} and \emph{memory-based} tasks report accuracy; \emph{Sketch Completion} and \emph{Draw Objects} use CLIP top-1 accuracy, for which the original human drawings reach 0.86 and 0.76, respectively. \cmark{} indicates evaluation with reasoning enabled. Bold marks the best entry per column within each section.}
\label{tab:results-open-closed}
\end{table*}

\subsection{Tasks}
\label{subsec:benchmark_task_description}
We organize the tasks according to their source of visual content, from perception-based to memory-based drawing. The Input column of \cref{fig:visual-res} illustrates each task.

\textbf{Perception-based drawing.}
\emph{Complex-Figure Copying}, inspired by the Bender-Gestalt Test~\cite{lafhal2025bender} and the Rey-Osterrieth Complex Figure Test~\cite{rey1941examen,osterrieth1944test}, requires accurately reproducing a given geometric figure.

\textbf{Perceptually-guided drawing.}
Three tasks require drawing in relation to an existing visual reference.
\emph{Shape Completion} requires adding a missing edge to close a polygon, while \emph{Shape Arrangement} requires placing a polygon at a specified position relative to a given shape.
\emph{Sketch Completion} requires extending a partial object sketch from the TU-Berlin dataset~\cite{eitz2012tuberlin} into a recognizable object, allowing greater freedom in how the input is interpreted and completed.
We also evaluate a variant (\emph{Sketch Completion w/ Points}) that provides the existing strokes as drawing commands.

\textbf{Memory-based drawing.}
The remaining tasks require drawing from textual instructions without a visual reference.
\emph{Draw Objects} asks models to sketch familiar object categories from the QuickDraw dataset~\cite{ha2018sketchrnn}.
\emph{Functions} requires plotting linear, polynomial, trigonometric, exponential, logarithmic, reciprocal, and square-root functions.
\emph{Text-Instructed Shapes} includes three geometric construction subtasks: arranging polygons in a specified sequence, inscribing a polygon in a circle, and drawing nested shapes.

\subsection{Evaluation Protocol}
\looseness=-1
\textbf{Output representation.}
For consistent evaluation, all models use a common drawing format based on SVG polylines.
Models output sequences of commands: \texttt{M x y} moves the pen to $(x,y)$, and \texttt{L x y} draws a line segment from the current position to $(x,y)$.
Each prompt includes the format specification and a valid example, and we parse the resulting commands into SVG drawings for visualization and evaluation.

\textbf{Evaluation metrics.}
We use task-specific metrics reflecting the different drawing objectives.
For \emph{Complex-Figure Copying}, we report the symmetric Chamfer distance in pixels between points sampled along the generated and reference strokes on the original $504\times504$ canvas, retaining all segment endpoints and adding samples at intervals of at most 15\,px (Appendix~\ref{app:metric-chamfer}).
For \emph{Shape Completion}, a prediction is deemed correct if the symmetric per-point Chamfer match rate between the predicted strokes and the missing edge reaches at least 90\%, with a 10\,px tolerance.
This accommodates small endpoint errors and edges drawn as multiple strokes while rejecting deviations from the target edge (Appendix~\ref{app:metric-chamfer}).
For \emph{Shape Arrangement}, geometric checks verify the type and regularity of the predicted polygon and require all its points to lie on the specified side of the reference bounding box (Appendix~\ref{app:metric-shape}).

\emph{Draw Objects} and \emph{Sketch Completion} admit many valid drawings, so we measure recognizability using zero-shot CLIP top-1 accuracy over 345 QuickDraw and 245 TU-Berlin categories, respectively.
Under the same protocol, the original human drawings achieve 0.76 and 0.86 (Appendix~\ref{app:metric-clip}).
For \emph{Functions} and \emph{Text-Instructed Shapes}, which have no reference drawing, GPT-5.4 judges whether the rendered drawing satisfies the instruction (Appendix~\ref{app:metric-judge}).
Unparseable outputs count as incorrect for all accuracy metrics.

\ifdefined\galwmis\else\newlength{\galwmis}\fi
\ifdefined\galtaskw\else\newlength{\galtaskw}\fi
\ifdefined\galwimg\else\newlength{\galwimg}\fi

\begin{figure}[t]
\centering
\renewcommand{\galdir}{figs/qualitatives/poor_performance}

\setlength{\tabcolsep}{0.5pt}
\renewcommand{\arraystretch}{0.3}
\setlength{\fboxrule}{0.3pt}

\setlength{\galtaskw}{0.11\linewidth}
\setlength{\galwmis}{%
  \dimexpr(\linewidth-\galtaskw-15pt)/5\relax
}
\setlength{\galwimg}{\dimexpr\galwmis-0.8pt\relax}

\newcommand{\mistask}[1]{%
  \begin{minipage}[t][\galwmis][c]{\galtaskw}
    \centering
    \fontsize{6.5}{7.5}\selectfont
    \bfseries
    \raggedright
    #1\par
  \end{minipage}%
}

\newcommand{\mistopcell}[1]{%
  \begin{minipage}[t]{\galwmis}
    \vspace{0pt}%
    \galcell{\galwimg}{#1}%
  \end{minipage}%
}

\newcommand{\misinput}[2]{%
  \begin{minipage}[t]{\galwmis}
    \vspace{0pt}%
    \leavevmode
    \rlap{%
      \begin{minipage}[t][\galwmis][t]{\galwmis}
        \vspace{4pt}%
        \centering
        \parbox[t]{0.9\galwmis}{%
          \centering
          \fontsize{6}{7}\selectfont
          \color{black}#2%
        }%
      \end{minipage}%
    }%
    \galcell{\galwimg}{#1}%
  \end{minipage}%
}

\renewcommand{\misinput}[2]{%
  \begin{minipage}[t]{\galwmis}
    \vspace{0pt}%
    \begin{tikzpicture}
      \node[inner sep=0pt, outer sep=0pt, anchor=north west]
        (img) at (0,0) {\galcell{\galwimg}{#1}};
      \node[
        anchor=south,
        align=center,
        text width=0.85\galwmis,
        inner sep=0pt,
        font=\fontsize{6}{7}\selectfont
      ] at ([yshift=4pt]img.south) {#2};
    \end{tikzpicture}%
  \end{minipage}%
}

\newcommand{\misblankinput}[1]{%
  \begin{minipage}[t]{\galwmis}
    \vspace{0pt}%
    \setlength{\fboxsep}{0pt}%
    \fbox{%
      \parbox[t][\dimexpr\galwmis-2\fboxrule\relax][b]%
        {\dimexpr\galwmis-2\fboxrule\relax}{%
        \centering
        \fontsize{6}{7}\selectfont #1%
        \par\vspace*{4pt}%
      }%
    }%
  \end{minipage}%
}

\newcommand{\misplaceholder}{%
  \begin{minipage}[t]{\galwmis}
    \vspace{0pt}%
    \parbox[c][\galwmis][c]{\galwmis}{%
      \centering
      \fontsize{7}{8}\selectfont
      \color{gray}Placeholder%
    }%
  \end{minipage}%
}

{\scriptsize
  \textcolor{black}{\rule{9pt}{1.5pt}}\,Input
  \qquad
  \textcolor{predblue}{\rule{9pt}{1.5pt}}\,Generated
}
\par\vspace{4pt}

\begin{tabular}{@{}lccccc@{}}

\fontsize{7}{8}\selectfont\textbf{Task} &
\fontsize{7}{8}\selectfont\textbf{Input} &
\shortstack{\scriptsize\textbf{Gemma-3}\\
            \scriptsize\textbf{27B}} &
\shortstack{\scriptsize\textbf{Qwen-VL-3.5}\\
            \scriptsize\textbf{27B}} &
\shortstack{\scriptsize\textbf{Qwen3.8}\\
            \scriptsize\textbf{27B}} &
\shortstack{\scriptsize\textbf{Claude}\\
            \scriptsize\textbf{Opus 5}} \\[4pt]

\mistask{Complex-Figure Copying} &
\mistopcell{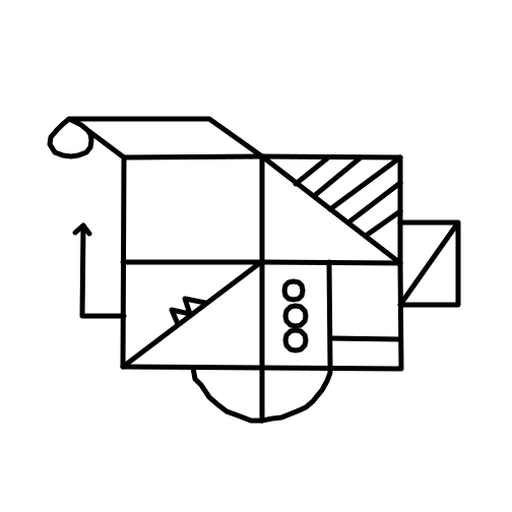} &
\mistopcell{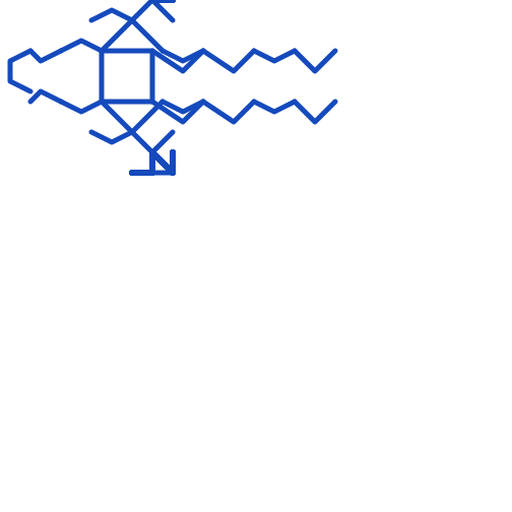} &
\mistopcell{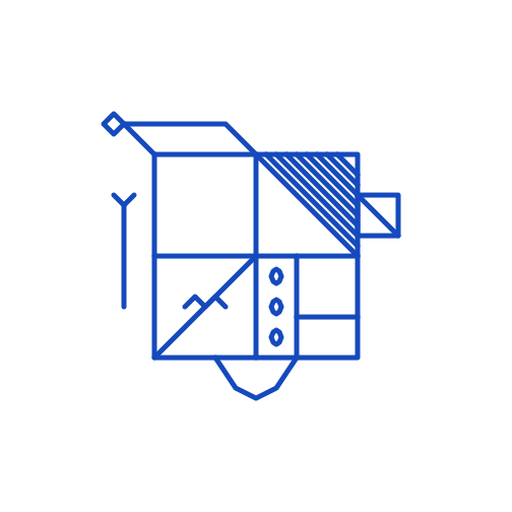} &
\mistopcell{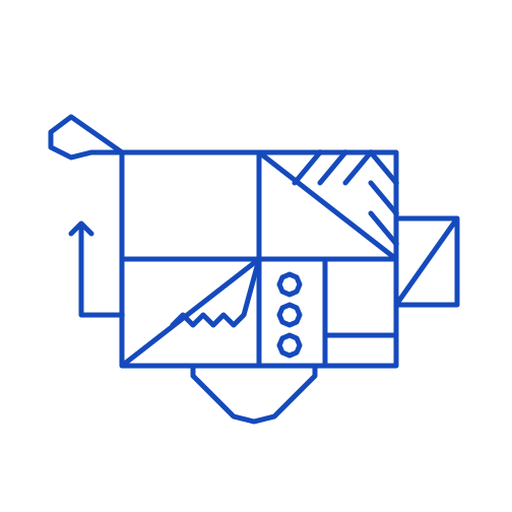} &
\mistopcell{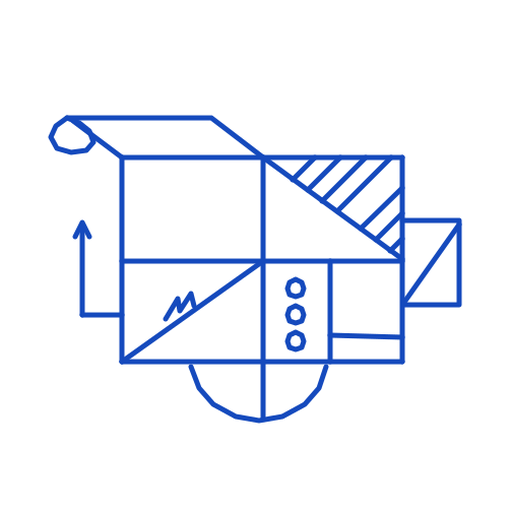} \\[3pt]

\mistask{Shape Completion} &
\misinput{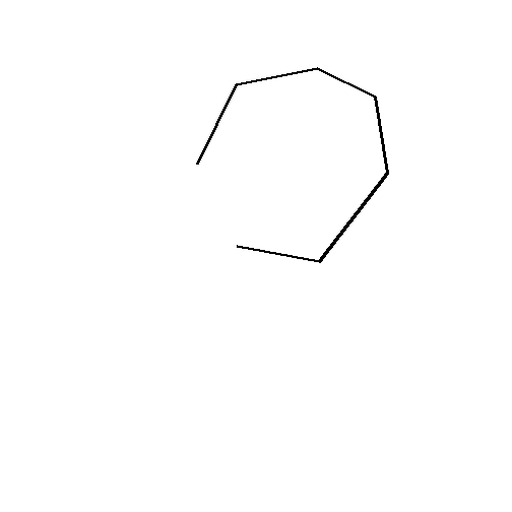}{Close the polygon} &
\mistopcell{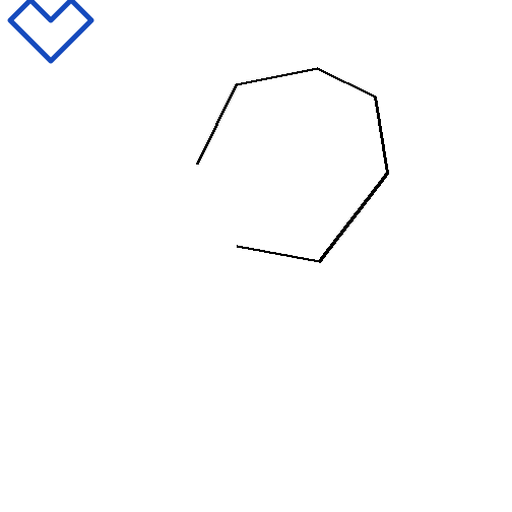} &
\mistopcell{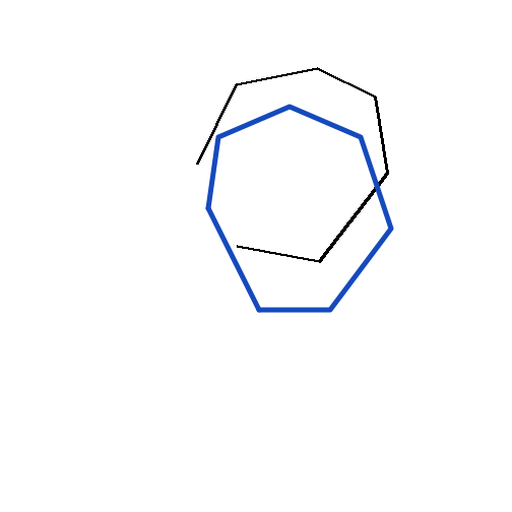} &
\mistopcell{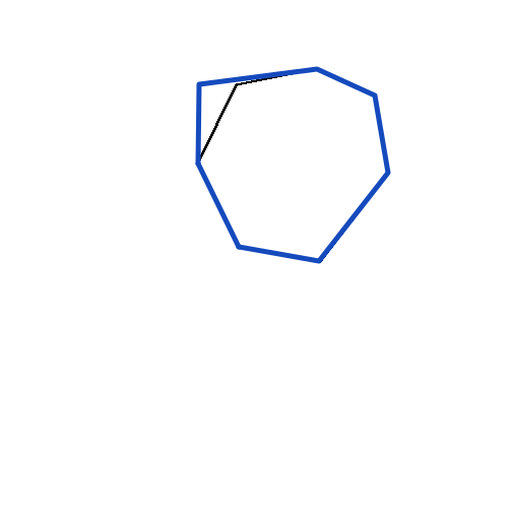} &
\mistopcell{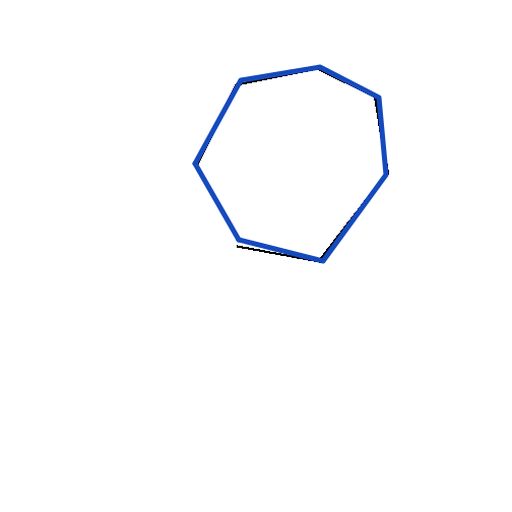} \\[3pt]

\mistask{Shape Arrangement} &
\misinput{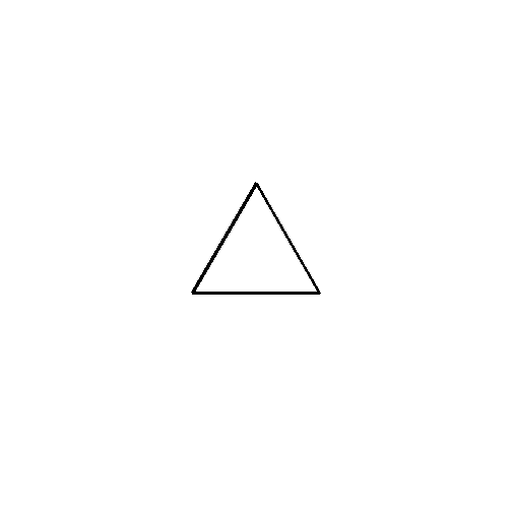}{Hexagon left of triangle} &
\mistopcell{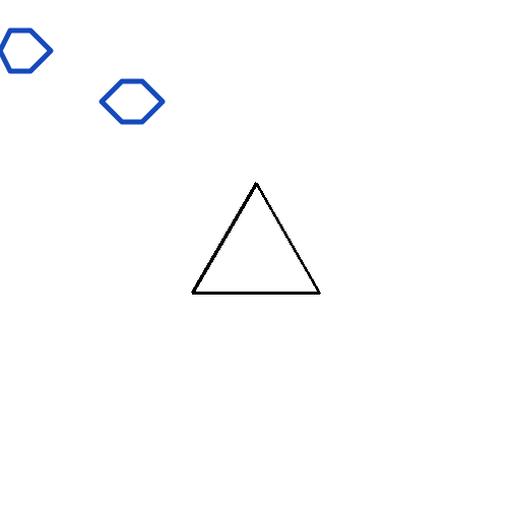} &
\mistopcell{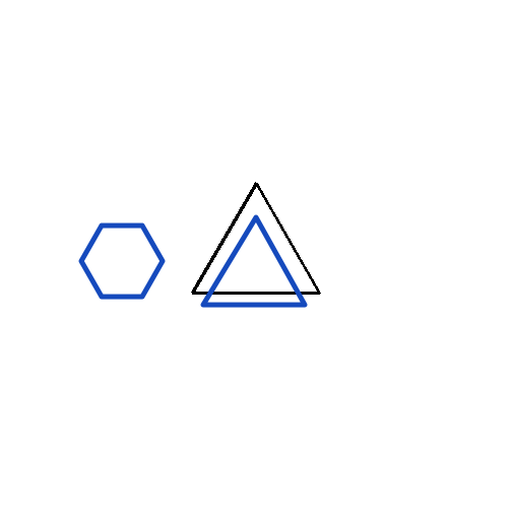} &
\mistopcell{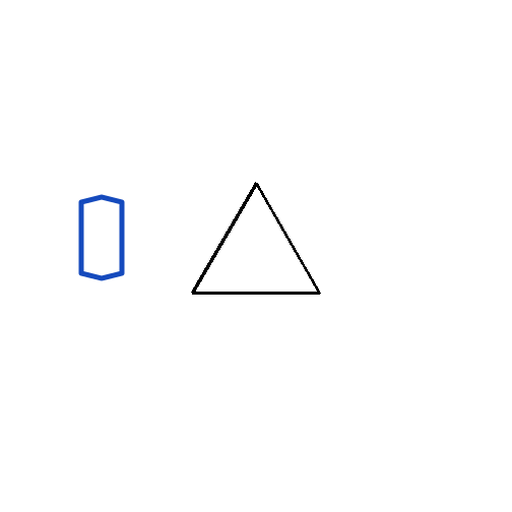} &
\mistopcell{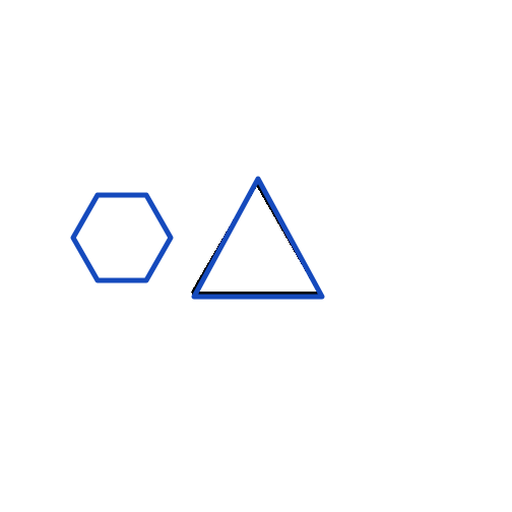} \\[3pt]

\mistask{Sketch Completion} &
\misinput{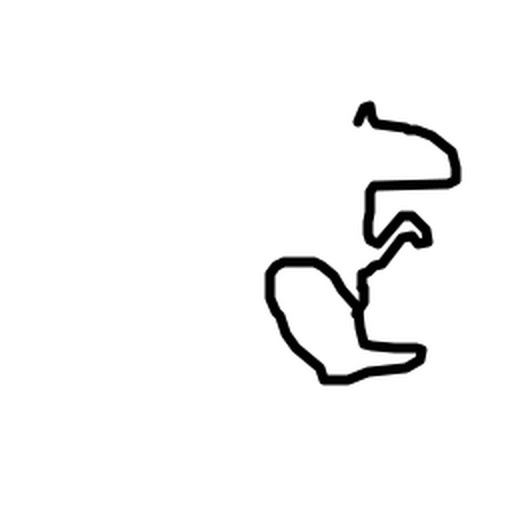}{Squirrel} &
\mistopcell{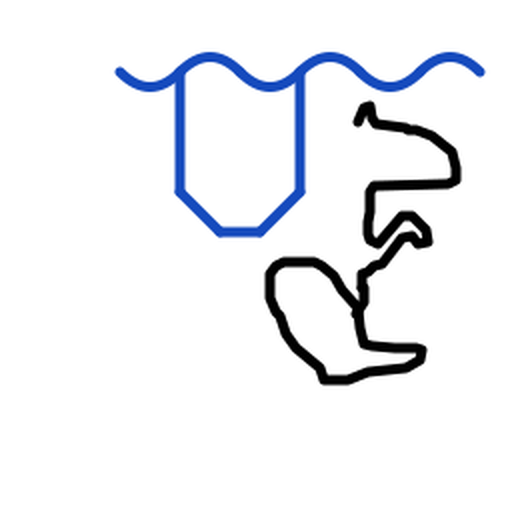} &
\mistopcell{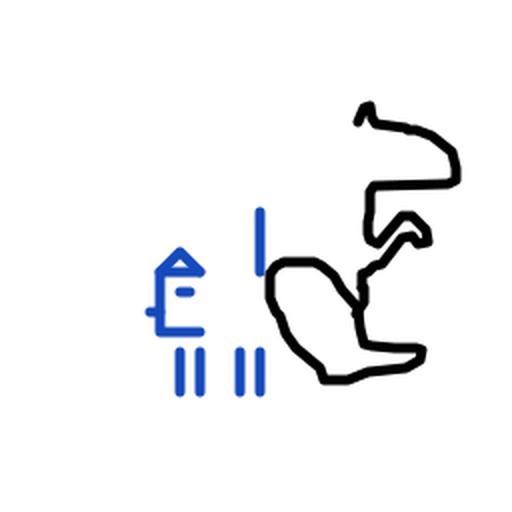} &
\mistopcell{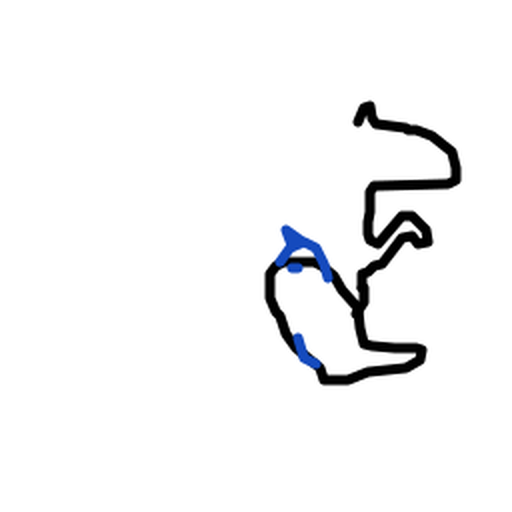} &
\mistopcell{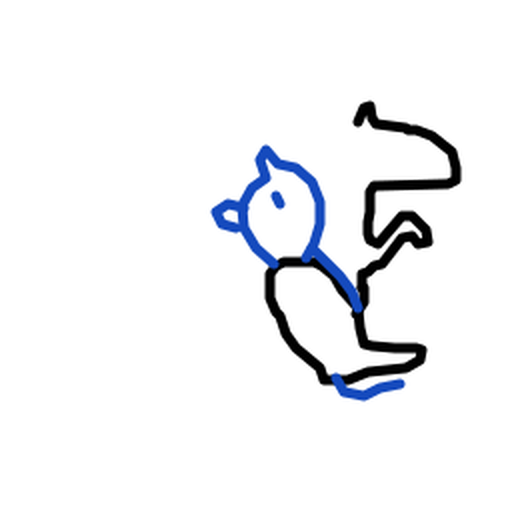} \\[3pt]

\mistask{Sketch Completion w/ Points} &
\misinput{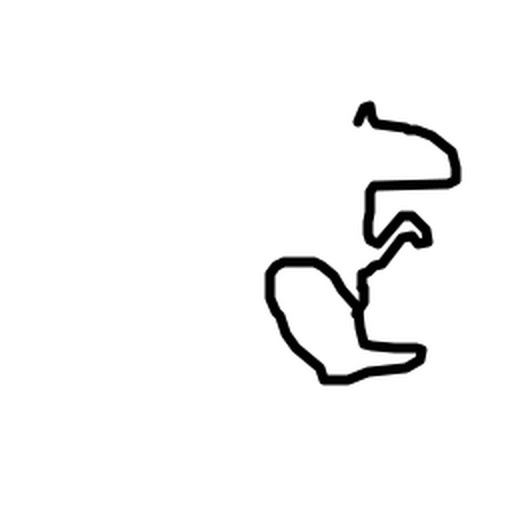}{Squirrel} &
\mistopcell{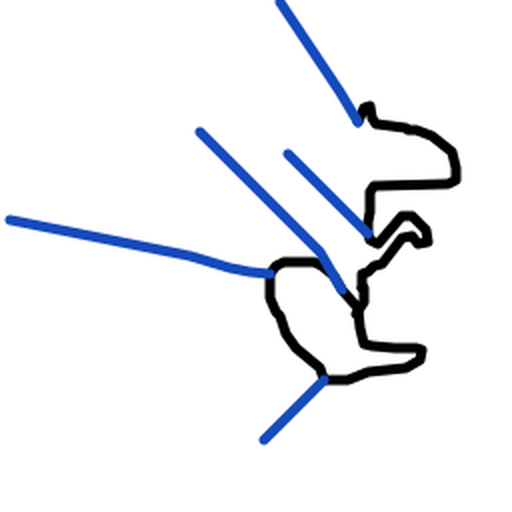} &
\mistopcell{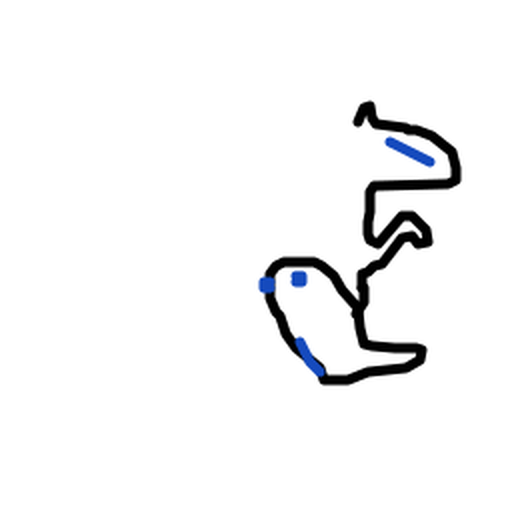} &
\mistopcell{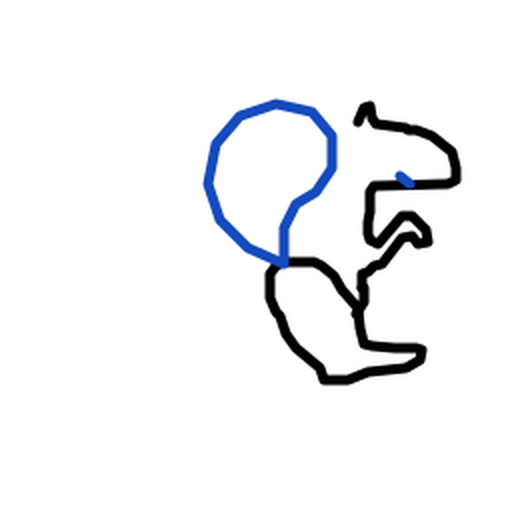} &
\mistopcell{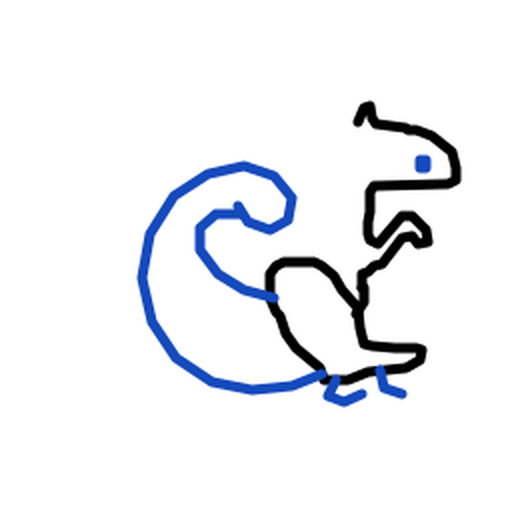} \\[3pt]

\mistask{Draw Objects} &
\misblankinput{Draw a kangaroo} &
\mistopcell{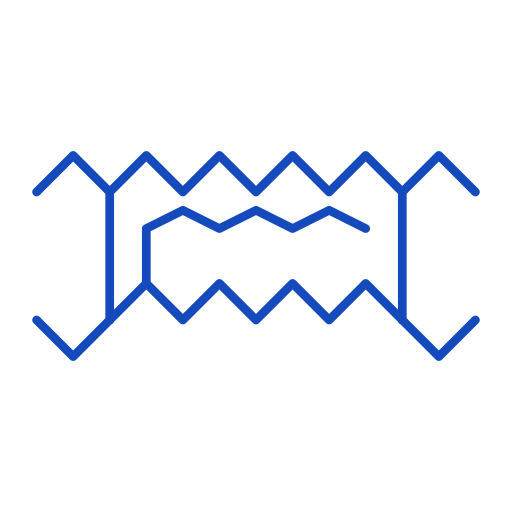} &
\mistopcell{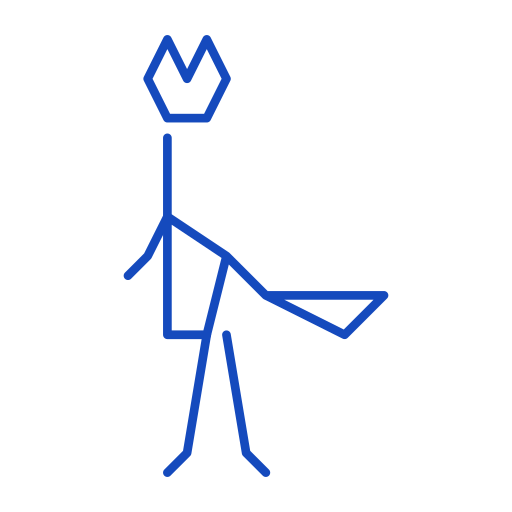} &
\mistopcell{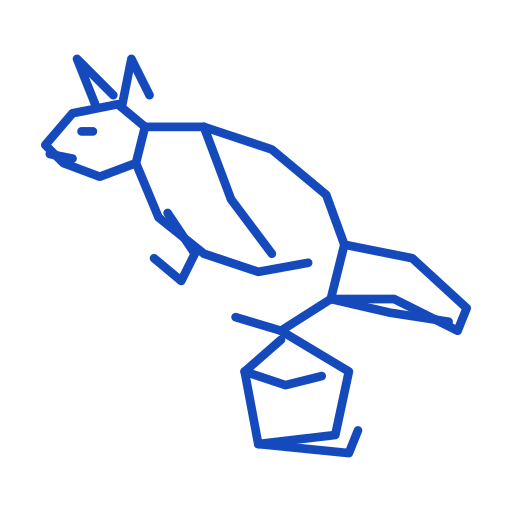} &
\mistopcell{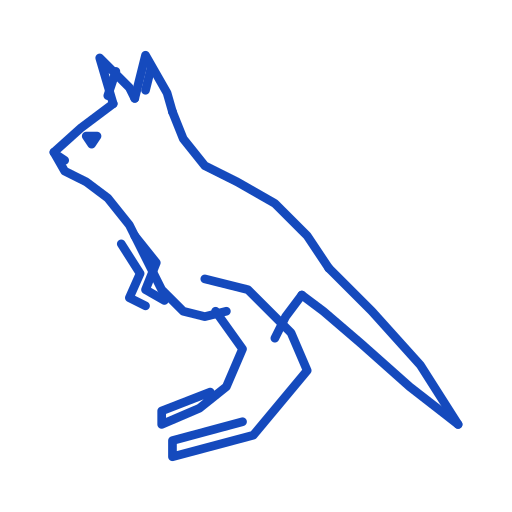} \\[3pt]

\mistask{Text-In\-structed Shapes} &
\misblankinput{4 squares,\\ increasing\\ in size} &
\mistopcell{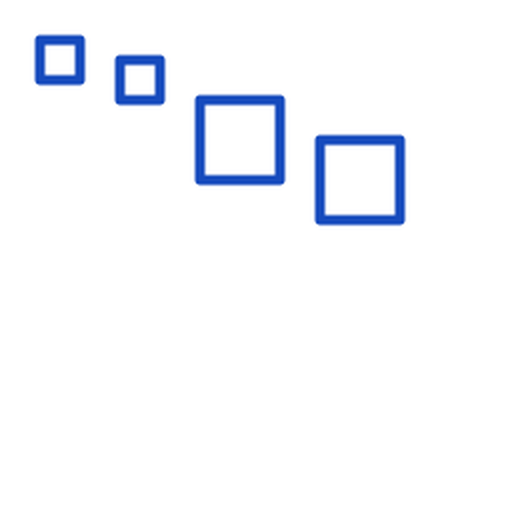} &
\mistopcell{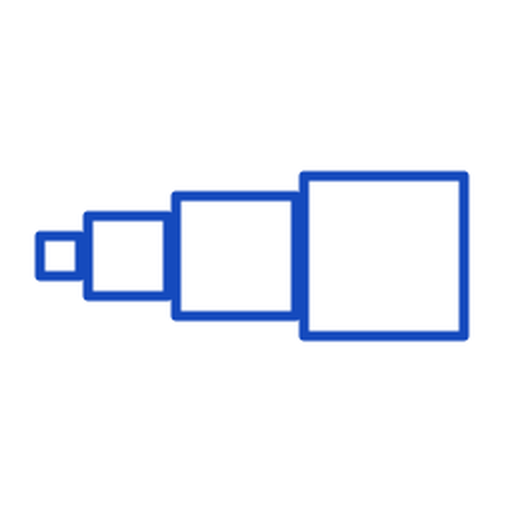} &
\mistopcell{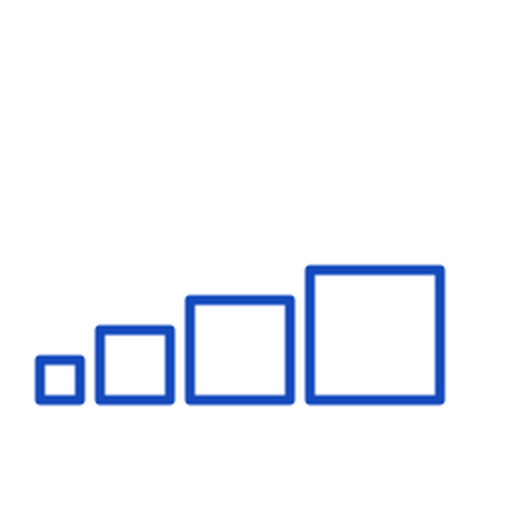} &
\mistopcell{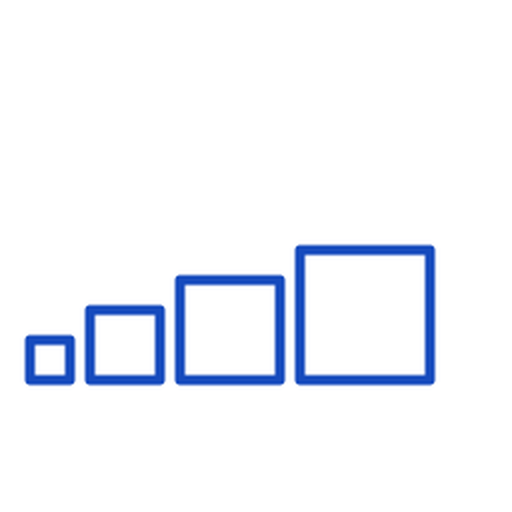} \\[3pt]

\mistask{Functions} &
\misblankinput{Plot $y{=}{-}x^{2}{+}4$} &
\mistopcell{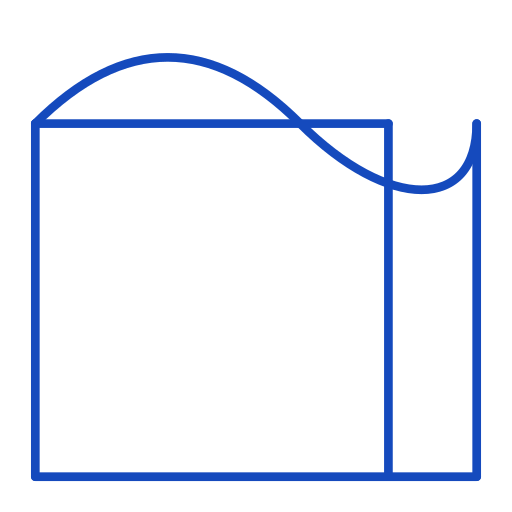} &
\mistopcell{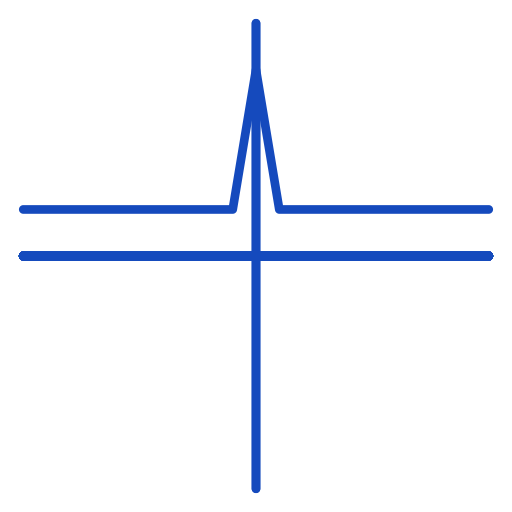} &
\mistopcell{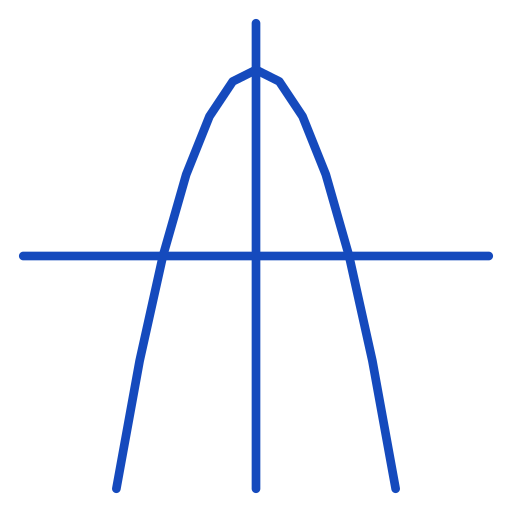} &
\mistopcell{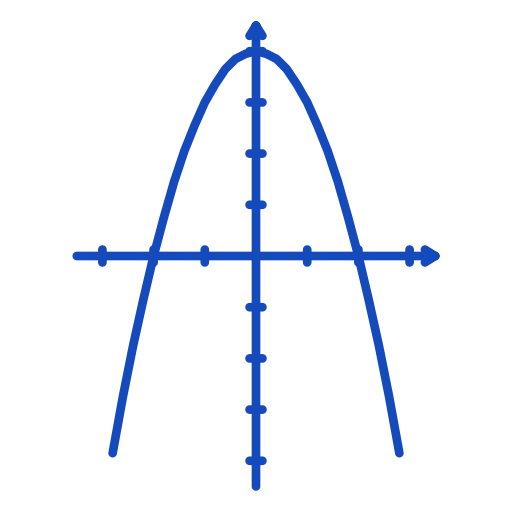} \\

\end{tabular}
\caption{\textbf{Overview of benchmark tasks with example outputs.}
Black strokes indicate the input, and blue strokes show model outputs.
Models frequently struggle with precise stroke placement relative to visual input, while stronger models succeed on \emph{Text-Instructed Shapes} and \emph{Functions}.
On \emph{Shape Completion}, Claude Opus 5 redraws the entire polygon rather than adding only the missing edge.  All models use reasoning except Gemma-3-27B.}
\label{fig:visual-res}
\end{figure}

\subsection{Results and Discussion}
\label{subsec:benchmark_discussion}
\cref{tab:results-open-closed} reports the performance of open-weight and closed-source VLMs across our \numtasks{} benchmark tasks. Overall, 97.4\% of model outputs contain valid, parseable SVG drawings that can be evaluated using our metrics.

\textbf{Difficulty with visually grounded drawing.}
Most models struggle with tasks requiring precise stroke placement relative to visual input.
On \emph{Complex-Figure Copying}, 12 of 14 open-weight models obtain mean Chamfer distances above 30\,px, producing substantial distortions in geometry and scale (\cref{fig:visual-res}, first row).
Qwen3.8-27B is a notable exception (3.66\,px), approaching the best closed-source model, GPT-5.6-sol (2.08\,px).
Even on \emph{Shape Completion}, which requires drawing a single straight line between two endpoints, 15 of 20 models score at or near zero (\cref{fig:visual-res}, second row).
These results highlight the difficulty of translating visual information into precise graphical actions.

\textbf{Uneven capabilities across drawing tasks.}
Performance varies substantially across tasks, with success on structured geometric and symbolic tasks not necessarily extending to free-form drawing.
Qwen-VL-3 32B (Thinking) achieves 0.50 accuracy on \emph{Shape Arrangement} and 0.63 on \emph{Text-Instructed Shapes}, but only 0.05 on \emph{Draw Objects} and 0.13 on \emph{Sketch Completion}.
Similarly, Qwen3.8-27B achieves 0.95 on \emph{Text-Instructed Shapes} and 0.98 on \emph{Functions}, yet only 0.44 and 0.49 on \emph{Draw Objects} and \emph{Sketch Completion}, respectively.
As shown in \cref{fig:visual-res}, models that accurately construct geometric shapes can still produce unrecognizable sketches of familiar objects.
Providing existing stroke coordinates as text improves \emph{Sketch Completion} accuracy for most models, suggesting that difficulties in interpreting visual references contribute to these failures.

\textbf{Reasoning versus graphical execution.}
We examine the effect of reasoning through controlled comparisons of Qwen-VL-3 at 8B and 32B, each evaluated with and without reasoning.
Reasoning substantially improves tasks requiring coarse spatial or symbolic decisions: \emph{Shape Arrangement} accuracy increases from 0.01 to 0.19 for 8B and from 0.02 to 0.50 for 32B, with similar gains on \emph{Text-Instructed Shapes} and \emph{Functions}, particularly for the larger model.

In contrast, reasoning provides no consistent improvement in tasks requiring precise stroke placement.
On \emph{Complex-Figure Copying}, Chamfer distance changes from 109.74 to 92.52\,px for 8B and from 36.70 to 40.62\,px for 32B, both within one standard deviation, while \emph{Shape Completion} accuracy remains zero for both models.
These results suggest that stronger reasoning does not necessarily translate into more accurate graphical execution (Appendix~\ref{app:reasoning_drawing}).
Together with the uneven performance across tasks, this motivates investigating whether targeted drawing supervision can improve capabilities on tasks beyond those encountered during training.

\begin{figure}[t]
  \centering
  \includegraphics[width=\columnwidth]{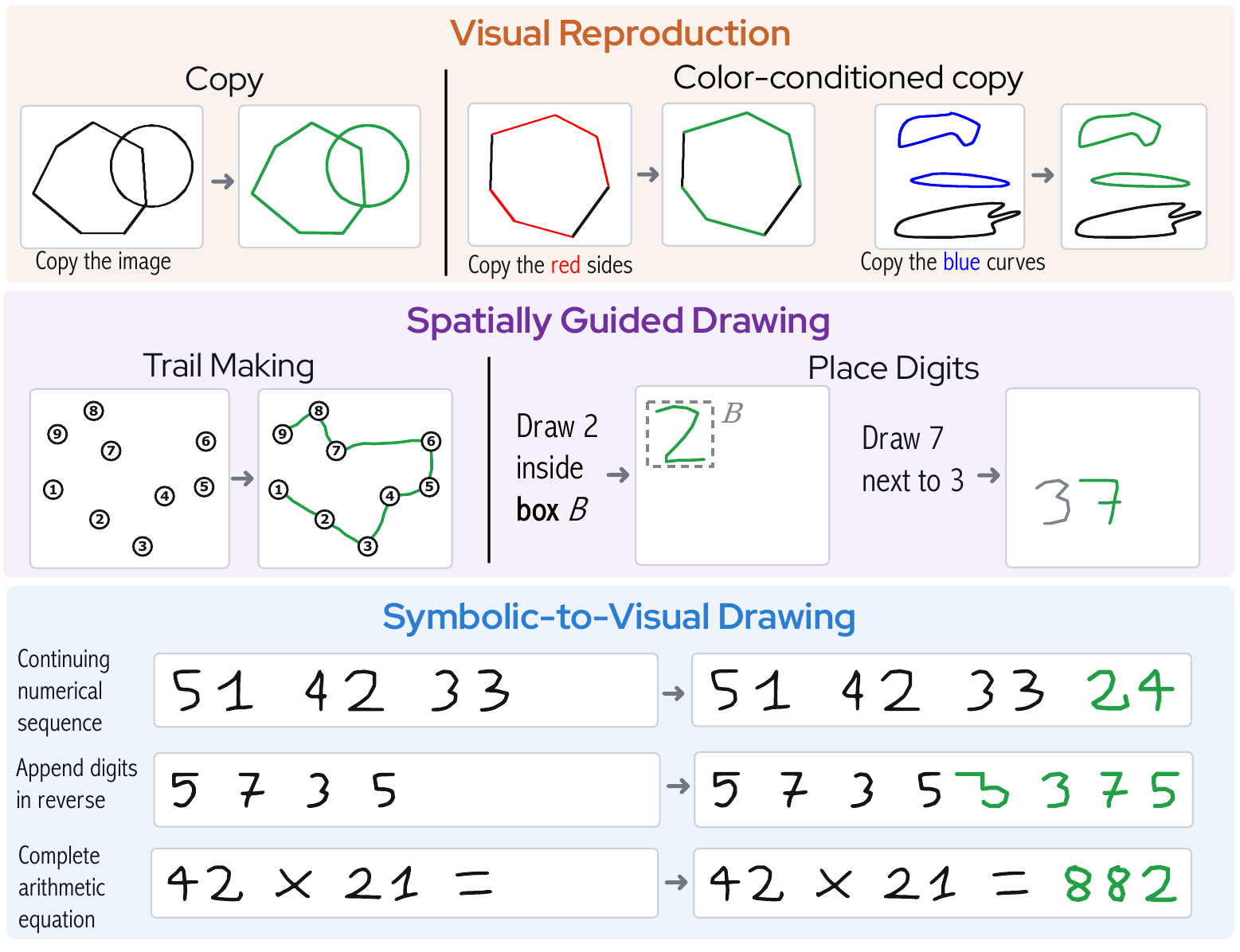}
  \caption{\textbf{Training tasks by family.} \textcolor{gtgreen}{\textbf{Green}} strokes mark targets; \textcolor{gray}{\textbf{gray}} shows context provided in the prompt.}
  \label{fig:training-tasks}
\end{figure}

\section{Improving Drawing Capabilities}
\label{sec:learning_to_draw}
Our evaluation reveals substantial limitations in current VLMs' drawing capabilities, from basic stroke placement to uneven performance across drawing tasks. We investigate whether training on simple, automatically generated instances of such drawing tasks can address these limitations, and whether the learned abilities transfer to more complex, unseen tasks.
Guided by our task space, we construct a synthetic training dataset covering diverse drawing requirements. We fine-tune three open-weight VLMs on this data and evaluate their performance on our benchmark.

\subsection{Training Tasks and Data Generation}
\label{subsec:synthetic_tasks}
We use the task space to select tasks with diverse drawing requirements, focusing on those whose inputs and target drawings can be generated automatically, enabling large-scale supervision without human-annotated drawings.
We organize them into three families: Visual Reproduction, Spatially Guided Drawing, and Symbolic-to-Visual Drawing.

\textbf{Visual Reproduction} (\cref{fig:training-tasks}, orange).
These tasks require reproducing geometric figures from visual references, either in full or selectively.
We generate figures from parametric primitives, including polygons and closed curves of varying complexity.
In addition to \emph{Copy}, \emph{Color-Conditioned Copy} requires reproducing only strokes of a specified color or excluding them.
These tasks involve visual grounding, content selection, and accurate stroke placement.

\textbf{Spatially Guided Drawing} (\cref{fig:training-tasks}, purple).
These tasks combine spatial reasoning with graphical execution, requiring models to generate and place new strokes according to spatial constraints.
In \emph{Trail Making}, numbered points must be connected in a specified order using a continuous trajectory. We generate target paths by fitting Bézier curves through the ordered points, sampling positions along them, and introducing small perturbations.
Other tasks require placing specified digits at given coordinates or relative to existing strokes, provided either visually or as drawing commands.
These tasks combine spatial grounding with the generation and placement of graphical content.

\looseness=-1
\textbf{Symbolic-to-Visual Drawing} (\cref{fig:training-tasks}, blue).
These tasks combine symbolic reasoning with graphical generation, requiring models to infer what to draw from numerical or symbolic context rather than reproducing existing content or following spatial constraints.
They include continuing numerical sequences, appending digits in reverse order, and completing arithmetic expressions by drawing the missing digits.
We automatically generate diverse training examples by varying graphical primitives, spatial layouts, colors, and textual instructions. We additionally apply visual and prompt augmentations to increase diversity. 
The resulting dataset contains approximately 82.8K examples (62M tokens): 25K for Visual Reproduction, 47.8K for Spatially Guided Drawing, and 10K for Symbolic-to-Visual Drawing.
Further details are provided in Appendix~\ref{app:dataset_construction}.

\subsection{Training Procedure}
We train three reasoning VLMs from two model families: Qwen-VL-3 32B, Qwen-VL-3.5 27B, and Gemma-4-E4B.
We first fine-tune each model on a shuffled mixture of drawing tasks, using LoRA adapters~\cite{hu2021lora} on the visual and language components and computing the loss only over completion tokens.
While this substantially improves performance on the training tasks (Appendix~\ref{app:sft_results}), it also suppresses reasoning behavior, as the generated targets contain almost no reasoning traces.
For Qwen-VL-3 32B, the proportion of predictions containing reasoning drops from 100\% to below 8\%, accompanied by declining performance on reasoning-dependent benchmark tasks (Appendix~\ref{app:distillation_results}).

To recover reasoning behavior, we apply text-only on-policy distillation~\cite{agarwal2024gkd}, using the fine-tuned model as the student and its original checkpoint as the teacher.
Using prompts from the Alpaca instruction-following dataset~\cite{taori2023alpaca}, we distill the teacher into the student on the student's own responses, without additional drawing supervision.
Reasoning returns to its original rate within the first 4K distillation samples for all three models.
We continue distillation for 19K samples and use the final checkpoint for evaluation.

\begin{table}[t]
\centering
\footnotesize
\setlength{\tabcolsep}{.35em}
\renewcommand{\arraystretch}{1.1}
\newcolumntype{O}{>{\columncolor[gray]{0.93}}c} %
\resizebox{\linewidth}{!}{
\begin{tabular}{l cO cO cO}
\toprule
& \multicolumn{2}{c}{\shortstack{Qwen-VL-3 32B}}
& \multicolumn{2}{c}{\shortstack{Qwen-VL-3.5 27B}}
& \multicolumn{2}{c}{\shortstack{Gemma-4-E4B}} \\
\cmidrule(lr){2-3}\cmidrule(lr){4-5}\cmidrule(lr){6-7}
\textbf{Task} {\scriptsize($n$)} & Base & Ours & Base & Ours & Base & Ours \\
\midrule
\multicolumn{7}{l}{\textit{Perception-based}~$\downarrow$} \\
\hspace{.5em}Complex-figure
  & 40.62 & \textbf{10.58} & 18.61 & \textbf{3.85} & 43.32 & \textbf{23.21} \\[-.2em]
\hspace{1em}Copying {\scriptsize(19)}
  & {\scriptsize$\pm$42} & {\scriptsize$\pm$14} & {\scriptsize$\pm$12} & {\scriptsize$\pm$3} & {\scriptsize$\pm$43} & {\scriptsize$\pm$12} \\
\midrule
\multicolumn{7}{l}{\textit{Perceptually-guided}~$\uparrow$} \\
\hspace{.5em}Shape Completion {\scriptsize(100)}
  & 0.00 & \textbf{0.54} & 0.00 & \textbf{0.78} & 0.00 & \textbf{0.26} \\
\hspace{.5em}Shape Arrangement {\scriptsize(100)}
  & 0.50 & \textbf{0.66} & 0.10 & \textbf{0.47} & 0.20 & \textbf{0.21} \\
\hspace{.5em}Sketch Compl. {\scriptsize(114)}
  & 0.13 & \textbf{0.17} & 0.28 & \textbf{0.35} & 0.16 & \textbf{0.22} \\
\hspace{.5em}Sketch Compl. w/ P. {\scriptsize(114)}
  & 0.17 & \textbf{0.18} & 0.35 & 0.35 & \textbf{0.19} & 0.14 \\
\midrule
\multicolumn{7}{l}{\textit{Memory-based}~$\uparrow$} \\
\hspace{.5em}Draw Objects {\scriptsize(100)}
  & 0.05 & \textbf{0.11} & 0.20 & \textbf{0.23} & 0.04 & \textbf{0.07} \\
\hspace{.5em}Text-Instructed Shapes {\scriptsize(100)}
  & 0.63 & \textbf{0.75} & 0.79 & \textbf{0.89} & 0.30 & \textbf{0.32} \\
\hspace{.5em}Functions {\scriptsize(50)}
  & 0.62 & \textbf{0.74} & \textbf{0.62} & 0.44 & \textbf{0.10} & 0.02 \\
\bottomrule
\end{tabular}
}
\caption{\textbf{Drawing benchmark performance before and after training.} Results for three reasoning VLMs, comparing the original models (\emph{Base}) with models trained using SFT and on-policy distillation (\emph{Ours}, shaded columns). \emph{Complex-figure Copying} reports Chamfer distance in pixels (lower is better); all other tasks report accuracy (higher is better).
Bold indicates the better result within each pair; $n$ denotes the number of samples per task.}
\label{tab:models-improvements-scores}
\end{table}

\subsection{Results}
\begin{figure}[t]
\centering
\renewcommand{\galdir}{figs/qualitatives/benchmark_img_input_results}
\galimgwidths
\newcommand{\gcellv}[2]{{\setlength{\fboxsep}{0pt}\setlength{\fboxrule}{0.4pt}%
  \fbox{\includegraphics[viewport=#1,clip,width=\galwimg]{\galdir/#2}}}}
\newcommand{\gtripv}[2]{\gcellv{#1}{#2_input.png} & \gcellv{#1}{#2_base.png} & \gcellv{#1}{#2_ours.png}}
\setlength{\tabcolsep}{1pt}
\renewcommand{\arraystretch}{0.95}
{\scriptsize
\begin{tabular}{@{}ccc@{\hspace{\galwimggap}}ccc@{}}
\toprule
\textbf{Input} & \textbf{Baseline} & \textbf{Ours} & \textbf{Input} & \textbf{Baseline} & \textbf{Ours} \\
\midrule
\itask{Complex-Figure Copying} \\ \addlinespace[2pt]
\gtrip{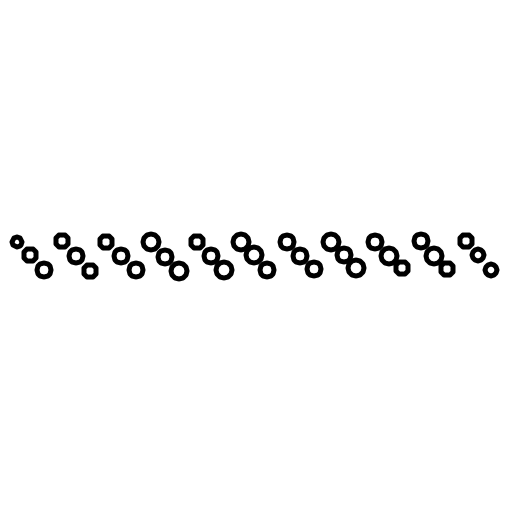} & \gtrip{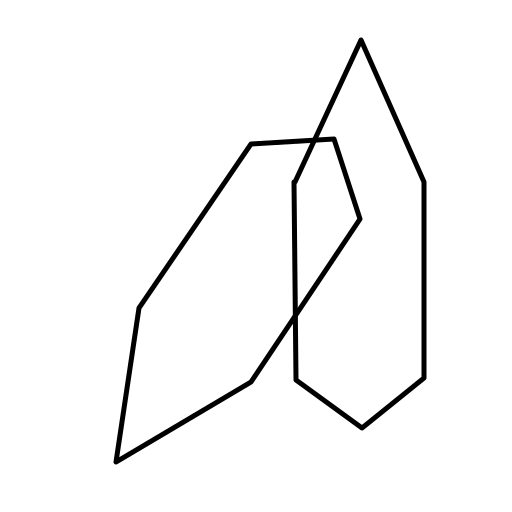} \\
\gtrip{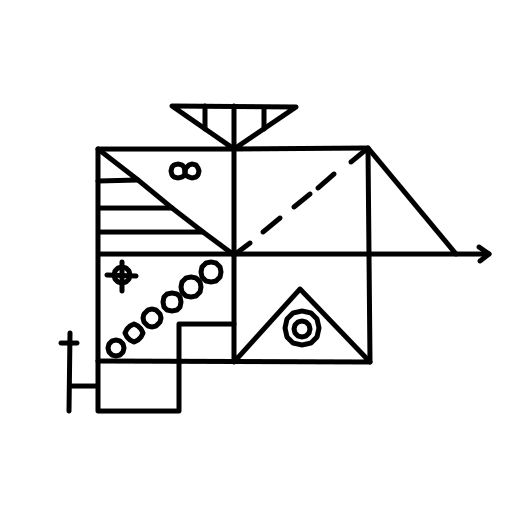} & \gtrip{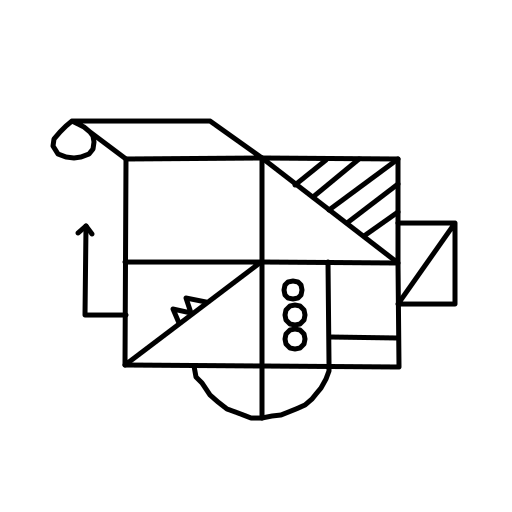} \\ \addlinespace[4pt]
\itask{Shape Completion} \\ \addlinespace[2pt]
\gtripv{25 27 327 330}{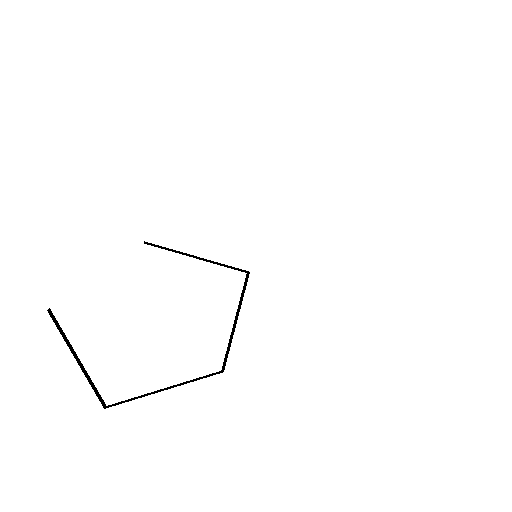} & \gtripv{214 105 472 363}{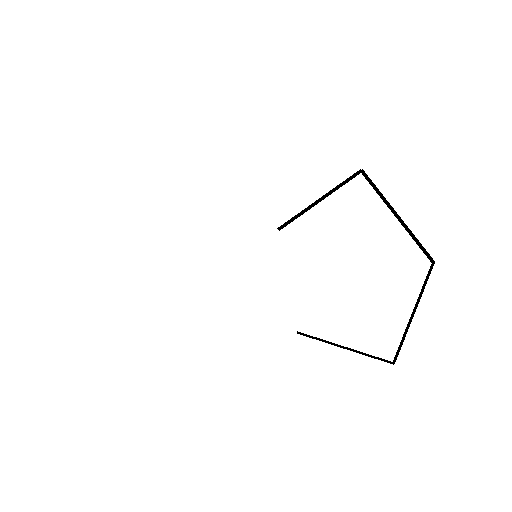} \\ \addlinespace[4pt]
\itask{Shape Arrangement} \\ \addlinespace[2pt]
\gtripv{81 132 329 380}{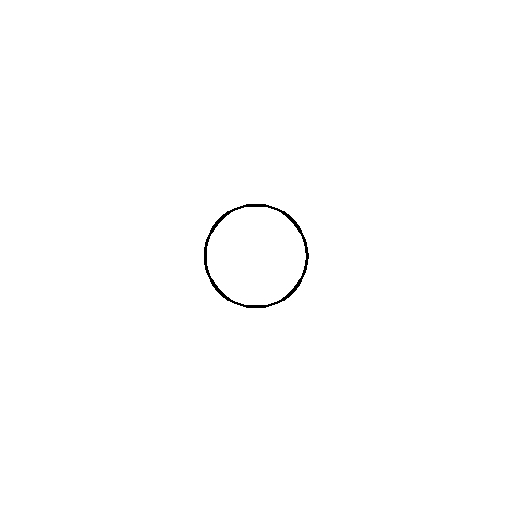} & \gtripv{106 147 325 366}{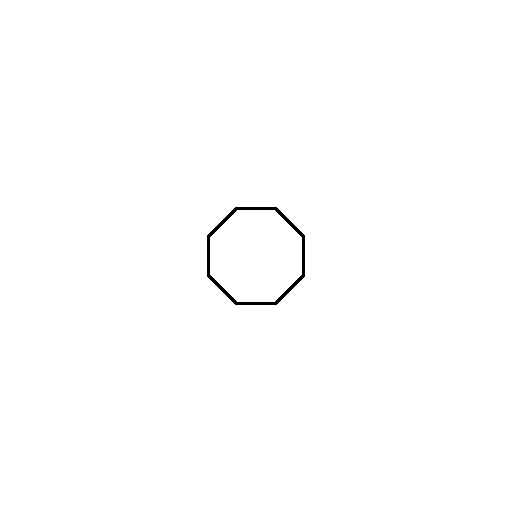} \\
\icaps{A hexagon to the left of the circle}{A triangle to the left of the octagon} \\ \addlinespace[4pt]
\itask{Sketch Completion} \\ \addlinespace[2pt]
\gtripv{116 131 364 379}{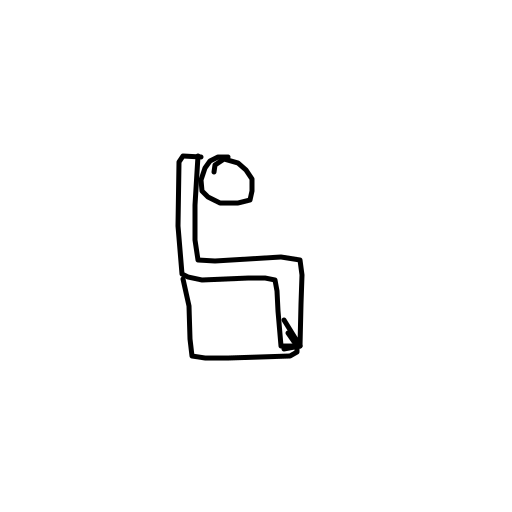} & \gtripv{149 152 357 359}{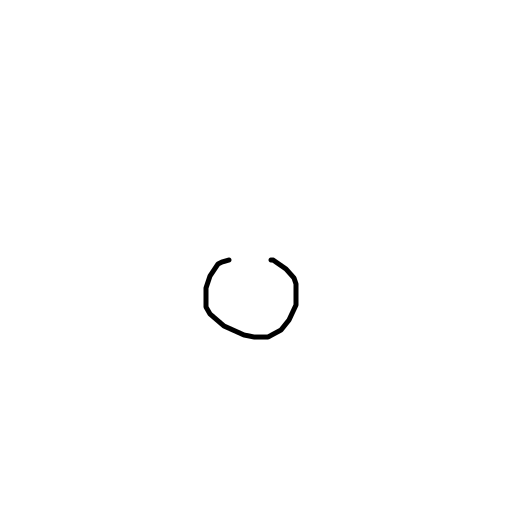} \\
\icaps{A person sitting}{A snowman} \\ \addlinespace[1pt]
\bottomrule
\end{tabular}\par}
\caption{\textbf{Held-out benchmark tasks with visual input.}
Comparison of \qwenThreeFive{} before and after training.
Predictions are shown in \textcolor{predblue}{blue}, inputs shown in black.}
\label{fig:qual-benchmark-image}
\end{figure}

\cref{tab:models-improvements-scores} compares each model before and after training on our \numtasks{} benchmark tasks.
Across all three backbones, the largest and most consistent gains appear on tasks requiring precise stroke placement relative to visual input.
On \emph{Complex-Figure Copying}, mean Chamfer distance decreases from 40.62 to 10.58\,px for \qwenThreeZero{}, from 18.61 to 3.85\,px for \qwenThreeFive{}, and from 43.32 to 23.21\,px for \gemmaFour{}.
On \emph{Shape Completion}, where all three backbones initially score zero, the trained models reach accuracies of 0.54, 0.78, and 0.26, respectively.
After training, \qwenThreeFive{} copies figures more accurately than Claude Opus 5 (6.63\,px) and GPT-5.4 (8.35\,px), and is surpassed only by GPT-5.6-sol and Gemini 3.8 Flash on \emph{Shape Completion} (\cref{tab:results-open-closed}).
\cref{fig:qual-benchmark-image} illustrates these improvements.

\begin{figure}[t]
\centering
\edef\galdir{\galdir/training_samples_solved} 
\ifdefined\galwtp\else\newlength{\galwtp}\newlength{\galwtpair}\newlength{\galwtgap}\newlength{\galwtstrip}\fi
\setlength{\galwtgap}{6pt}
\setlength{\galwtp}{\dimexpr(\linewidth-3.2pt-4pt-\galwtgap)/4\relax}
\setlength{\galwtpair}{\dimexpr2\galwtp+2.8pt\relax}
\setlength{\galwtstrip}{\dimexpr\galwtp*100/185\relax}%
\newcommand{\tcell}[3]{{\setlength{\fboxsep}{0pt}\setlength{\fboxrule}{0.4pt}%
  \fbox{\includegraphics[viewport=#2,clip,width=\galwtp,height=#1]{\galdir/#3}}}}
\newcommand{\tcap}[1]{\multicolumn{2}{@{}c@{}}{\galcap{\galwtpair}{#1}}}

\setlength{\tabcolsep}{1pt}
\renewcommand{\arraystretch}{0.95}
{\scriptsize
\begin{tabular}{@{}cc@{\hspace{\galwtgap}}cc@{}}
\toprule
\textbf{Baseline} & \textbf{Ours} & \textbf{Baseline} & \textbf{Ours} \\
\midrule
\tcell{\galwtp}{0 0 512 512}{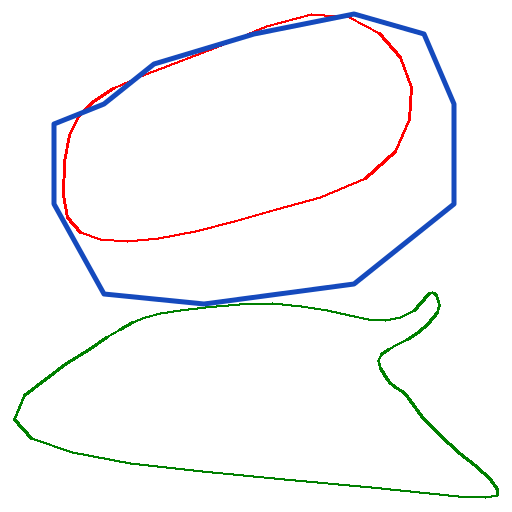} & \tcell{\galwtp}{0 0 512 512}{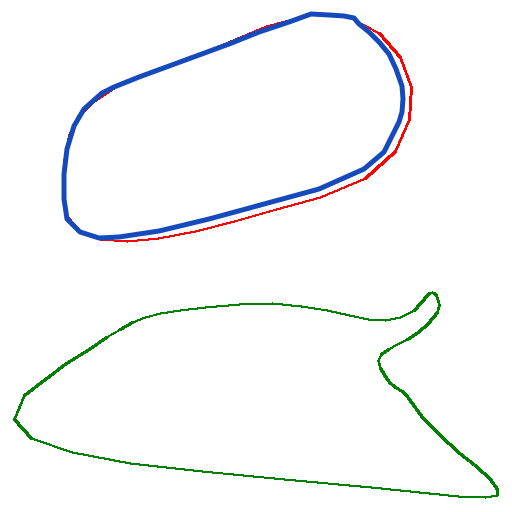} & \tcell{\galwtp}{19 31 285 297}{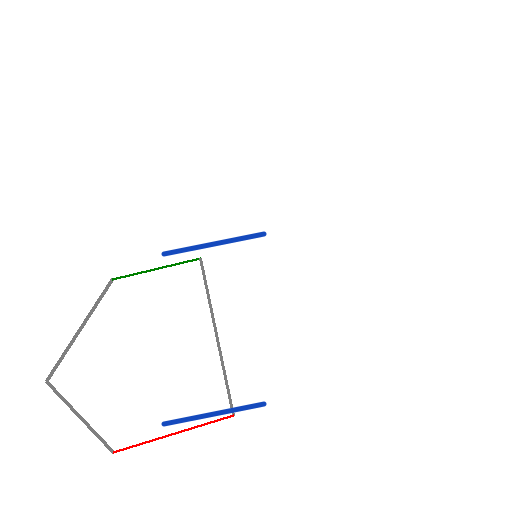} & \tcell{\galwtp}{19 31 285 297}{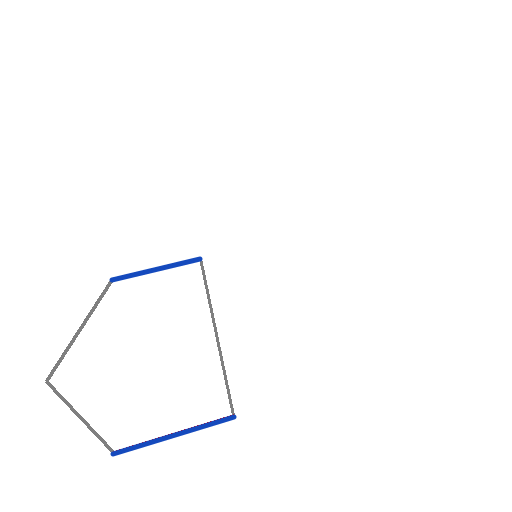} \\
\tcap{Copy the \textcolor{red}{red} curves} & \tcap{Copy all \textbf{but} the \textcolor{black!65}{grey} sides} \\ \addlinespace[3pt]
\tcell{\galwtp}{50 71 331 352}{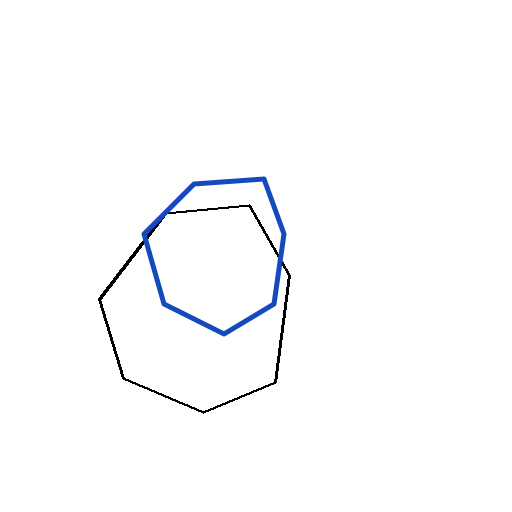} & \tcell{\galwtp}{50 71 331 352}{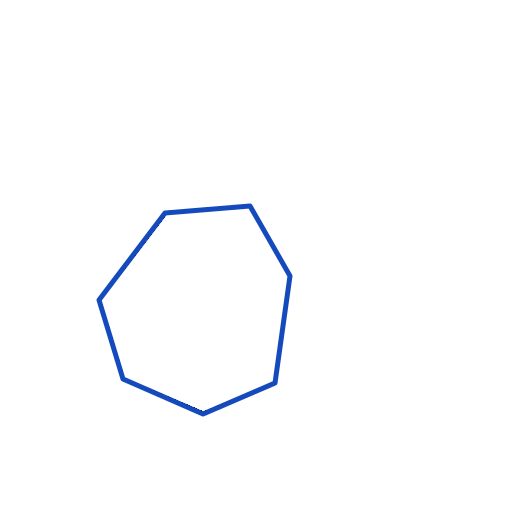} & \tcell{\galwtp}{25 28 475 478}{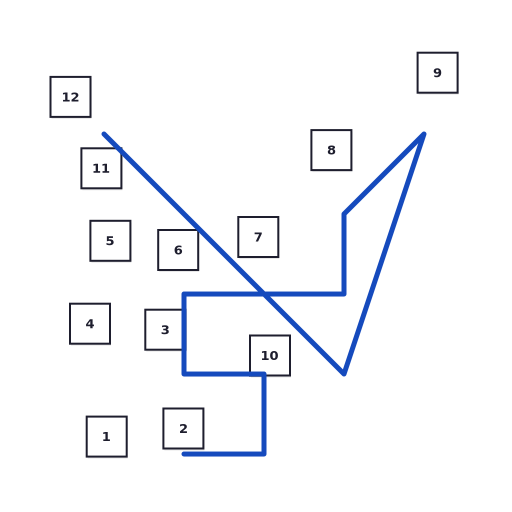} & \tcell{\galwtp}{25 28 475 478}{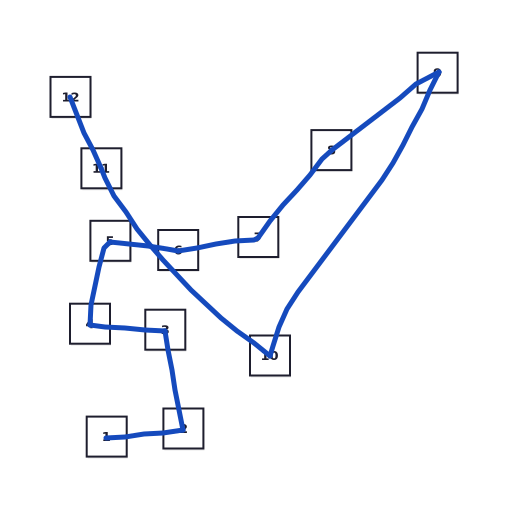} \\
\tcap{Copy the image} & \tcap{Connect the numbered squares in order} \\ \addlinespace[3pt]
\tcell{\galwtstrip}{1 167 498 435}{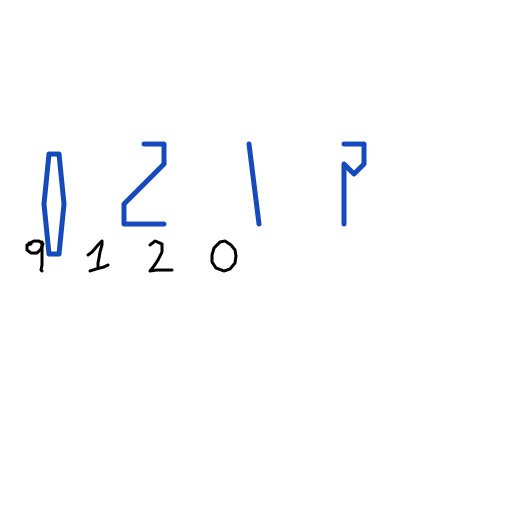} & \tcell{\galwtstrip}{1 167 498 435}{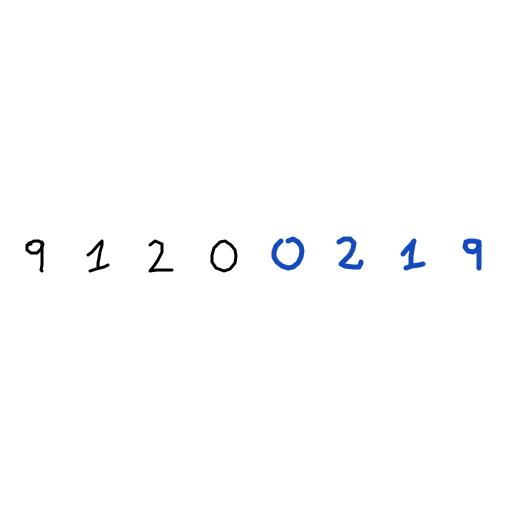} & \tcell{\galwtstrip}{206 49 462 187}{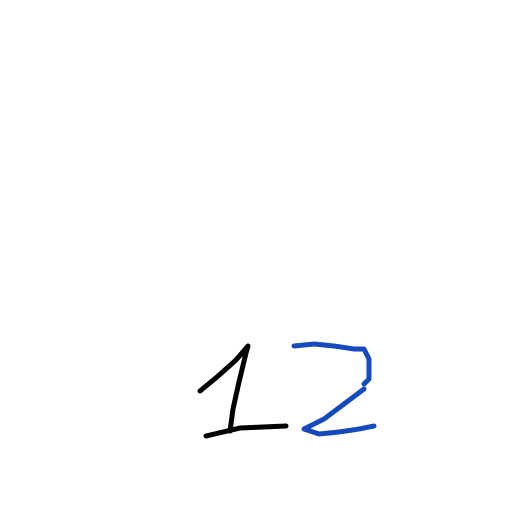} & \tcell{\galwtstrip}{206 49 462 187}{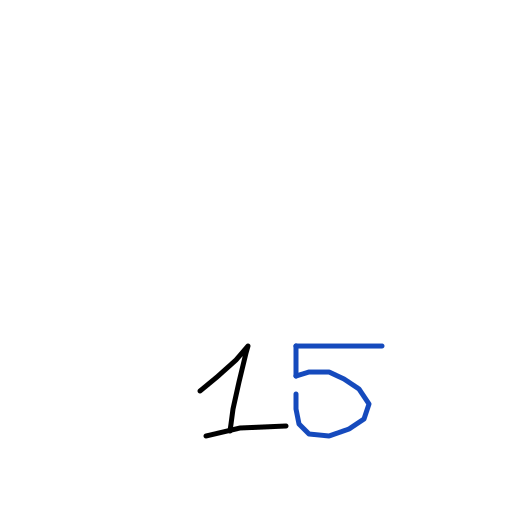} \\
\tcap{Append in reverse order} & \tcap{Draw a 5 next to 1} \\ \addlinespace[1pt]
\bottomrule
\end{tabular}\par}

\caption{\textbf{Example outputs on training tasks.}
Comparison of \qwenThreeFive{} before and after training.
Predictions are shown in \textcolor{predblue}{blue}, overlaid on the input where applicable.}
\label{fig:our_training}
\end{figure}

\begin{figure}[t]
\centering
\renewcommand{\galdir}{figs/qualitatives/benchmark_prompt_input_results}
\setlength{\tabcolsep}{1.5pt}
\renewcommand{\arraystretch}{0.95}
\newcommand{\gc}[1]{\galcap{\galwtxt}{\scriptsize #1}}
\ifdefined\galwtxt\else\newlength{\galwtxt}\fi
\setlength{\galwtxt}{\dimexpr(\linewidth-40pt)/6\relax}
\newcommand{\galtask}[1]{\multicolumn{2}{c}{\scriptsize\textbf{#1}}}
\newcommand{\gcv}[2]{{\setlength{\fboxsep}{0pt}\setlength{\fboxrule}{0.4pt}%
  \fbox{\includegraphics[viewport=#1,clip,width=\galwtxt]{\galdir/#2}}}}
\begin{tabular}{@{}c@{\hspace{3pt}}cc@{\hspace{6pt}}cc@{\hspace{6pt}}cc@{}}
\toprule
 & \galtask{Draw Objects} & \galtask{Text-Instructed Shapes} & \galtask{Functions} \\
\cmidrule(lr){2-3}\cmidrule(lr){4-5}\cmidrule(lr){6-7}
\galrowp{\galwtxt}{Baseline}
 & \gcv{91 91 421 421}{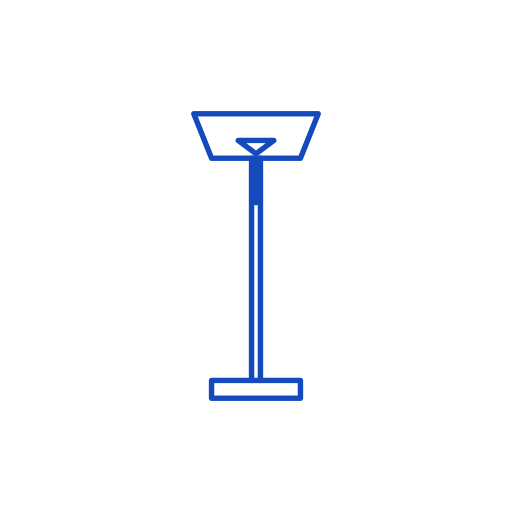} & \gcv{121 121 391 391}{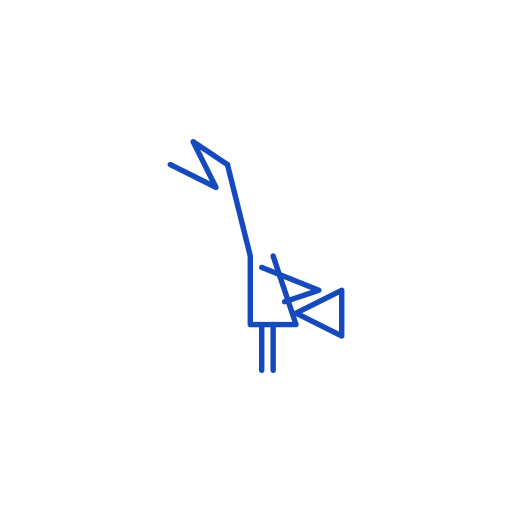}
 & \gcv{130 130 382 382}{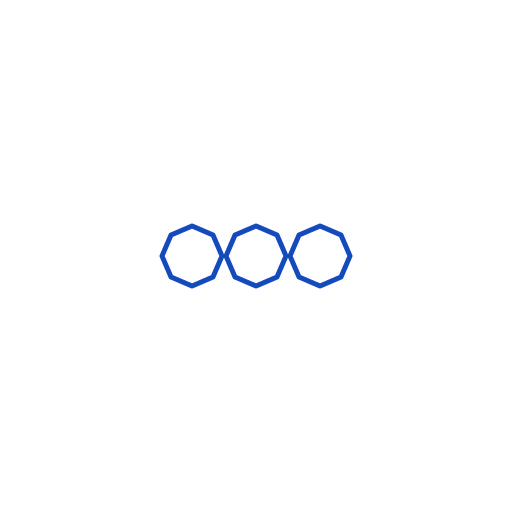} & \gcv{124 130 376 382}{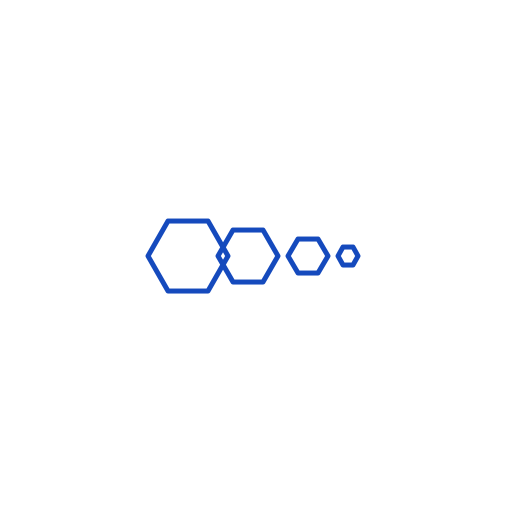}
 & \gcv{87 86 426 425}{functions_031_base.png} & \gcv{87 86 426 425}{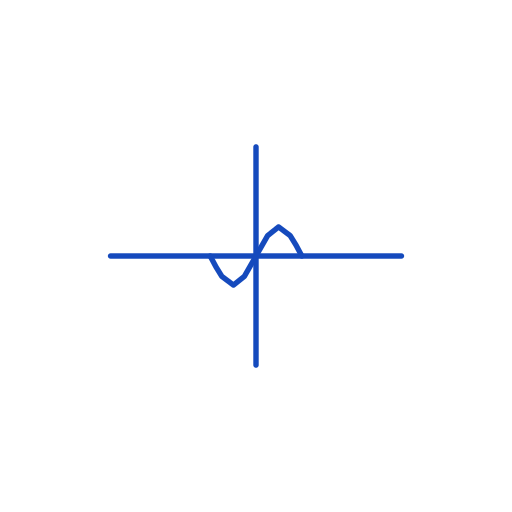} \\
\galrowp{\galwtxt}{Ours}
 & \gcv{91 91 421 421}{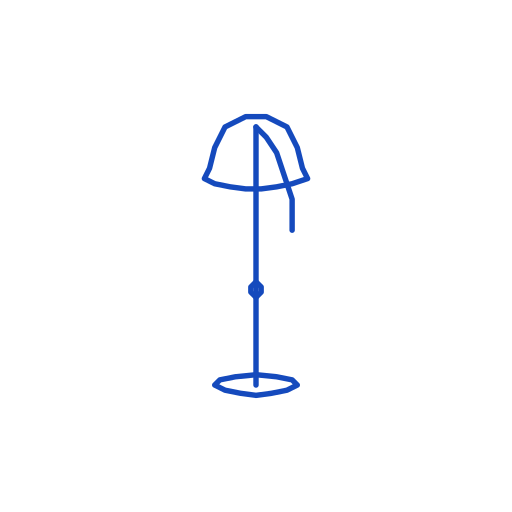} & \gcv{121 121 391 391}{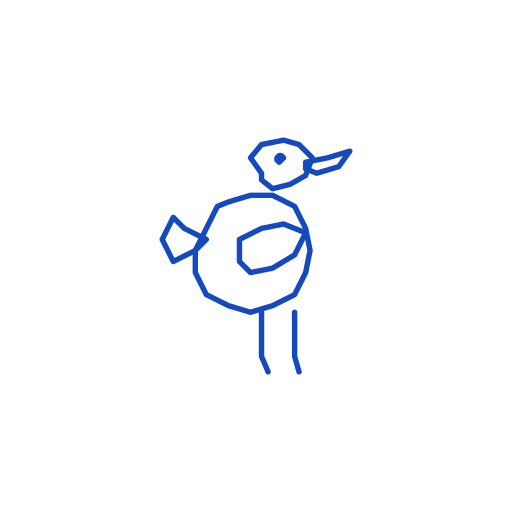}
 & \gcv{130 130 382 382}{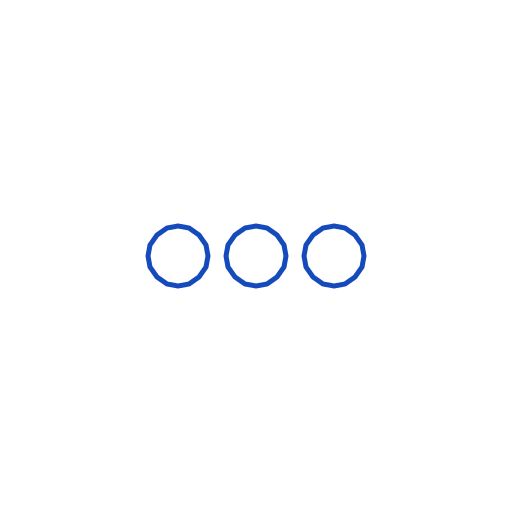} & \gcv{124 130 376 382}{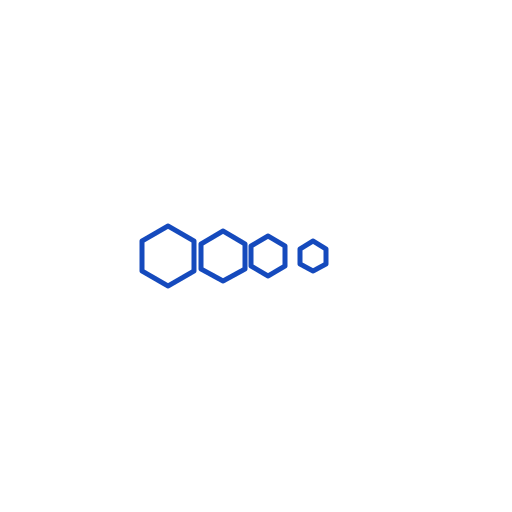}
 & \gcv{87 86 426 425}{functions_031_ours.png} & \gcv{87 86 426 425}{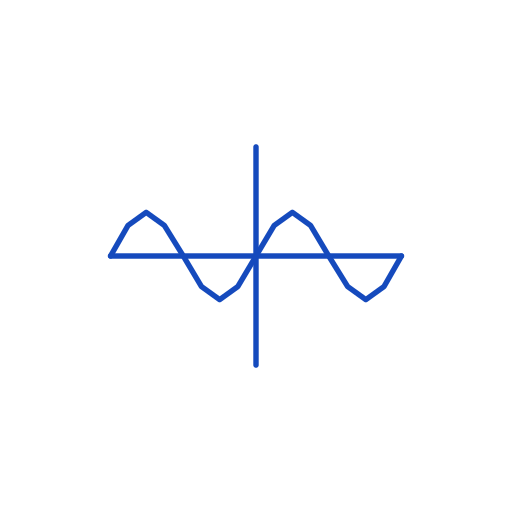} \\[-3pt]
 & \gc{floor lamp} & \gc{bird}
 & \gc{A row of 3 circles} & \gc{4 hexagons, decreasing, left to right}
 & \gc{$y = x^3$} & \gc{$y = 2\sin(x)$} \\[1pt]
\bottomrule
\end{tabular}
\caption{\textbf{Held-out benchmark tasks without visual input.}
Comparison of \qwenThreeFive{} before and after training, given only textual instructions.}
\label{fig:qual-benchmark-text}
\end{figure}

Although \emph{Shape Completion} uses polygons similar to those in our Visual Reproduction tasks (\cref{fig:our_training}), none of the training tasks involves completing a partial figure.
Success therefore requires applying the learned stroke-placement skills to a new task.
Improvements also extend to other drawing tasks, although they are less consistent.
On \emph{Shape Arrangement}, accuracy increases from 0.10 to 0.47 for \qwenThreeFive{} and from 0.50 to 0.66 for \qwenThreeZero{}, while \gemmaFour{} shows little change (0.20 to 0.21).
Gains on \emph{Draw Objects} and \emph{Sketch Completion} are smaller (at most seven percentage points) and not statistically significant at our sample sizes.
Qualitatively, however, the trained models produce more continuous, curved strokes when drawing familiar objects (\cref{fig:qual-benchmark-text}), despite receiving no object-level drawing supervision. Appendix \ref{app:qualitative} presents qualitative results for every model across all tasks.

However, improvements are not uniform across the task space.
On \emph{Functions}, accuracy decreases from 0.62 to 0.44 for \qwenThreeFive{} and from 0.10 to 0.02 for \gemmaFour{}.
The latter also declines on \emph{Sketch Completion w/ Points}, from 0.19 to 0.14.
These results highlight the challenge of improving drawing capabilities across diverse tasks without degrading existing abilities.

Overall, training on simple, automatically generated drawing tasks improves performance on several unseen tasks, particularly those requiring precise stroke placement.
These gains are achieved without using human drawing demonstrations, providing initial evidence that drawing skills acquired through synthetic supervision can generalize beyond the training tasks.

\section{Conclusion}
\label{sec:conclusion}
This paper introduces a unified drawing task space grounded in human cognition, providing a framework for systematically studying drawing as a general-purpose capability in AI systems. Our evaluation of 20 state-of-the-art VLMs reveals substantial gaps in their drawing abilities: performance varies widely across tasks, even basic visually guided drawing remains challenging, and stronger reasoning does not necessarily lead to more accurate graphical execution. We further showed that training on simple synthetic drawing tasks can substantially improve these abilities and generalize to unseen tasks, without human drawing demonstrations. Together, our findings provide a foundation for developing AI systems that can use drawing flexibly for visual communication, creation, and reasoning.

\paragraph{Limitations and Future Directions}
Our benchmark and training tasks primarily cover the Preserve and Reframe regions of the task space, leaving Invention largely unexplored. Evaluating tasks that require developing new ideas, structures, or abstract visual representations poses challenges beyond measuring reproduction accuracy or recognizability.

Our training results highlight key challenges for further exploration. While synthetic supervision substantially improves geometric accuracy and stroke placement, fine-tuning exclusively on this data can lead to gains that remain uneven across tasks, with limited improvements in free-form sketch generation and performance degradations on particular tasks. Developing training methods that improve drawing capabilities across diverse tasks while preserving existing reasoning abilities remains an important direction for future work.

Finally, our evaluation uses a common text-based drawing representation, enabling consistent comparisons across models. Follow-up work could expand on this to provide insights about capabilities expressed through other representations or interfaces.

\section*{Acknowledgments}

This work was funded by the Hasso Plattner Foundation through the Designing for Sustainability research program, a joint initiative of the MIT Morningside Academy for Design and the Hasso Plattner Institute.

{
    \small
    \bibliographystyle{ieeenat_fullname}
    \bibliography{main}

@String(CVPR= {IEEE Conf. Comput. Vis. Pattern Recog.})

@String(ICCV= {Int. Conf. Comput. Vis.})

@String(TOG= {ACM Trans. Graph.})

@String(ICLR = {Int. Conf. Learn. Represent.})

@String(AAAI = {AAAI})

@String(CVPR  = {CVPR})

@String(ICCV  = {ICCV})

@String(TOG   = {ACM TOG})

@String(ICLR  = {ICLR})

@inproceedings{agarwal2024gkd,
  author    = {Agarwal, Rishabh and Vieillard, Nino and Zhou, Yongchao and Stanczyk, Piotr and Ramos Garea, Sabela and Geist, Matthieu and Bachem, Olivier},
  title     = {On-policy distillation of language models: Learning from self-generated mistakes},
  booktitle = {International Conference on Learning Representations ({ICLR})},
  year      = {2024},
  url       = {https://openreview.net/forum?id=3zKtaqxLhW}
}

@inproceedings{hu2021lora,
  author    = {Hu, Edward J. and Shen, Yelong and Wallis, Phillip and Allen-Zhu, Zeyuan and Li, Yuanzhi and Wang, Shean and Wang, Lu and Chen, Weizhu},
  title     = {{LoRA}: Low-rank adaptation of large language models},
  booktitle = {International Conference on Learning Representations ({ICLR})},
  year      = {2022},
  url       = {https://openreview.net/forum?id=nZeVKeeFYf9}
}

@article{li2024llavaonevision,
  author  = {Li, Bo and Zhang, Yuanhan and Guo, Dong and Zhang, Renrui and Li, Feng and Zhang, Hao and Zhang, Kaichen and Zhang, Peiyuan and Li, Yanwei and Liu, Ziwei and Li, Chunyuan},
  title   = {{LLaVA-OneVision}: Easy visual task transfer},
  journal = {Transactions on Machine Learning Research ({TMLR})},
  year    = {2025},
  url     = {https://openreview.net/forum?id=zKv8qULV6n}
}

@article{bai2025qwen25vl,
  author  = {Bai, Shuai and Chen, Keqin and Liu, Xuejing and Wang, Jialin and Ge, Wenbin and Song, Sibo and Dang, Kai and Wang, Peng and Wang, Shijie and Tang, Jun and Zhong, Humen and Zhu, Yuanzhi and Yang, Ming-Hsuan and Li, Zhaohai and Wan, Jianqiang and Wang, Pengfei and Ding, Wei and Fu, Zheren and Xu, Yiheng and Ye, Jiabo and Zhang, Xi and Xie, Tianbao and Cheng, Zesen and Zhang, Hang and Yang, Zhibo and Xu, Haiyang and Lin, Junyang},
  title   = {{Qwen2.5-VL} technical report},
  journal = {arXiv preprint arXiv:2502.13923},
  year    = {2025},
  doi     = {10.48550/arXiv.2502.13923},
  url     = {https://arxiv.org/abs/2502.13923}
}

@article{gemmateam2025gemma3,
  author  = {{Gemma Team}},
  title   = {{Gemma} 3 technical report},
  journal = {arXiv preprint arXiv:2503.19786},
  year    = {2025},
  doi     = {10.48550/arXiv.2503.19786},
  url     = {https://arxiv.org/abs/2503.19786}
}

@article{yang2025qwen3,
  author  = {Yang, An and others},
  title   = {{Qwen3} technical report},
  journal = {arXiv preprint arXiv:2505.09388},
  year    = {2025},
  doi     = {10.48550/arXiv.2505.09388},
  url     = {https://arxiv.org/abs/2505.09388}
}

@article{zhu2025internvl,
  author  = {Zhu, Jinguo and Wang, Weiyun and Chen, Zhe and Liu, Zhaoyang and Ye, Shenglong and Gu, Lixin and Tian, Hao and Duan, Yuchen and Su, Weijie and Shao, Jie and others},
  title   = {{InternVL3}: Exploring advanced training and test-time recipes for open-source multimodal models},
  journal = {arXiv preprint arXiv:2504.10479},
  year    = {2025},
  doi     = {10.48550/arXiv.2504.10479},
  url     = {https://arxiv.org/abs/2504.10479}
}

@article{singh2025openai,
  author  = {{OpenAI}},
  title   = {{OpenAI} {GPT-5} system card},
  journal = {arXiv preprint arXiv:2601.03267},
  year    = {2025},
  doi     = {10.48550/arXiv.2601.03267},
  url     = {https://arxiv.org/abs/2601.03267}
}

@misc{anthropic2025haiku45,
  author       = {{Anthropic}},
  title        = {{Claude} {Haiku} 4.5 system card},
  howpublished = {\url{https://www.anthropic.com/claude-haiku-4-5-system-card}},
  month        = oct,
  year         = {2025}
}

@misc{anthropic2026opus5,
  author       = {{Anthropic}},
  title        = {{Claude} {Opus} 5 system card},
  howpublished = {\url{https://www.anthropic.com/claude-opus-5-system-card}},
  month        = jul,
  year         = {2026}
}

@misc{taori2023alpaca,
  author       = {Taori, Rohan and Gulrajani, Ishaan and Zhang, Tianyi and Dubois, Yann and Li, Xuechen and Guestrin, Carlos and Liang, Percy and Hashimoto, Tatsunori B.},
  title        = {{Stanford} {Alpaca}: An instruction-following {LLaMA} model},
  howpublished = {\url{https://github.com/tatsu-lab/stanford_alpaca}},
  year         = {2023}
}

@article{fan2023drawing,
  author  = {Fan, Judith E. and Bainbridge, Wilma A. and Chamberlain, Rebecca and Wammes, Jeffrey D.},
  title   = {Drawing as a versatile cognitive tool},
  journal = {Nature Reviews Psychology},
  volume  = {2},
  number  = {9},
  pages   = {556--568},
  year    = {2023},
  doi     = {10.1038/s44159-023-00212-w}
}

@article{wammes2016drawing,
  author  = {Wammes, Jeffrey D. and Meade, Melissa E. and Fernandes, Myra A.},
  title   = {The drawing effect: Evidence for reliable and robust memory benefits in free recall},
  journal = {Quarterly Journal of Experimental Psychology},
  volume  = {69},
  number  = {9},
  pages   = {1752--1776},
  year    = {2016},
  doi     = {10.1080/17470218.2015.1094494}
}

@article{bainbridge2019drawings,
  author  = {Bainbridge, Wilma A. and Hall, Elizabeth H. and Baker, Chris I.},
  title   = {Drawings of real-world scenes during free recall reveal detailed object and spatial information in memory},
  journal = {Nature Communications},
  volume  = {10},
  number  = {1},
  pages   = {5},
  year    = {2019},
  doi     = {10.1038/s41467-018-07830-6}
}

@article{miall2009drawing,
  author  = {Miall, R. Chris and Gowen, Emma and Tchalenko, John},
  title   = {Drawing cartoon faces --- a functional imaging study of the cognitive neuroscience of drawing},
  journal = {Cortex},
  volume  = {45},
  number  = {3},
  pages   = {394--406},
  year    = {2009},
  doi     = {10.1016/j.cortex.2007.10.013}
}

@incollection{gainotti2018constructional,
  author    = {Gainotti, Guido and Trojano, Luigi},
  title     = {Constructional apraxia},
  booktitle = {The Parietal Lobe},
  series    = {Handbook of Clinical Neurology},
  volume    = {151},
  pages     = {331--348},
  publisher = {Elsevier},
  year      = {2018},
  doi       = {10.1016/B978-0-444-63622-5.00016-4}
}

@article{raimo2021neural,
  author  = {Raimo, Simona and Santangelo, Gabriella and Trojano, Luigi},
  title   = {The neural bases of drawing. {A} meta-analysis and a systematic literature review of neurofunctional studies in healthy individuals},
  journal = {Neuropsychology Review},
  volume  = {31},
  number  = {4},
  pages   = {689--702},
  year    = {2021},
  doi     = {10.1007/s11065-021-09494-4}
}

@article{ferber2007shared,
  author  = {Ferber, Susanne and Mraz, Richard and Baker, Nicole and Graham, Simon J.},
  title   = {Shared and differential neural substrates of copying versus drawing: A functional magnetic resonance imaging study},
  journal = {NeuroReport},
  volume  = {18},
  number  = {11},
  pages   = {1089--1093},
  year    = {2007},
  doi     = {10.1097/WNR.0b013e3281ac2143}
}

@article{huey2023explanatory,
  author  = {Huey, Holly and Lu, Xuanchen and Walker, Caren M. and Fan, Judith E.},
  title   = {Visual explanations prioritize functional properties at the expense of visual fidelity},
  journal = {Cognition},
  volume  = {236},
  pages   = {105414},
  year    = {2023},
  doi     = {10.1016/j.cognition.2023.105414}
}

@article{lafhal2025bender,
    author={Lafhal, Hicham and Ahami, Ahami Omar Tohami and Chafik, Kawtar and Goutou, Siham and Atmane, Rochdi},
    title={The {Bender-Gestalt Test}: A systematic review},
    journal={Cureus},
    year={2025},
    volume={17},
    number={3},
    doi = {10.7759/cureus.81122}
}

@article{rey1941examen,
  title={L'examen psychologique dans les cas d'encephalopathie traumatique},
  author={Rey, Andre},
  journal={Archives de psychologie},
  year={1941},
  volume={28},
  pages={286--340}
}

@article{osterrieth1944test,
  title={Le test de copie d'une figure complexe; contribution a l'etude de la perception et de la memoire.},
  author={Osterrieth, Paul Alexandre},
  journal={Archives de psychologie},
  year={1944},
  volume={30},
  pages={206--356}
}

@article{fan2020pragmatic,
  author  = {Fan, Judith E. and Hawkins, Robert D. and Wu, Mike and Goodman, Noah D.},
  title   = {Pragmatic inference and visual abstraction enable contextual flexibility during visual communication},
  journal = {Computational Brain \& Behavior},
  volume  = {3},
  number  = {1},
  pages   = {86--101},
  year    = {2020},
  doi     = {10.1007/s42113-019-00058-7}
}

@article{bai2021visuospatial,
  author  = {Bai, Shuwei and Liu, Wenyan and Guan, Yangtai},
  title   = {The visuospatial and sensorimotor functions of posterior parietal cortex in drawing tasks: A review},
  journal = {Frontiers in Aging Neuroscience},
  volume  = {13},
  pages   = {717002},
  year    = {2021},
  doi     = {10.3389/fnagi.2021.717002}
}

@article{lee2008neural,
  author  = {Lee, Dong Young and Seo, Eun Hyun and Choo, Il Han and Kim, Shin Gyeom and Lee, Jae Sung and Lee, Dong Su and Jhoo, Jin Hyeong and Kim, Ki Woong and Youn, Jong Choul and Woo, Jong Inn},
  title   = {Neural correlates of the {Clock Drawing Test} performance in {Alzheimer's} disease: {A} {FDG-PET} study},
  journal = {Dementia and Geriatric Cognitive Disorders},
  volume  = {26},
  number  = {4},
  pages   = {306--313},
  year    = {2008},
  doi     = {10.1159/000161055}
}

@article{melrose2013association,
  author  = {Melrose, Rebecca J. and Harwood, Dylan and Khoo, Theresa and Mandelkern, Mark and Sultzer, David L.},
  title   = {Association between cerebral metabolism and {Rey--Osterrieth} {Complex} {Figure} {Test} performance in {Alzheimer's} disease},
  journal = {Journal of Clinical and Experimental Neuropsychology},
  volume  = {35},
  number  = {3},
  pages   = {246--258},
  year    = {2013},
  doi     = {10.1080/13803395.2012.763113}
}

@inproceedings{jain2023vectorfusion,
  author    = {Jain, Ajay and Xie, Amber and Abbeel, Pieter},
  title     = {{VectorFusion}: Text-to-{SVG} by abstracting pixel-based diffusion models},
  booktitle = {IEEE/CVF Conference on Computer Vision and Pattern Recognition ({CVPR})},
  pages     = {1911--1920},
  year      = {2023},
  doi       = {10.1109/CVPR52729.2023.00190}
}

@inproceedings{xing2024svgdreamer,
  author    = {Xing, Ximing and Zhou, Haitao and Wang, Chuang and Zhang, Jing and Xu, Dong and Yu, Qian},
  title     = {{SVGDreamer}: Text guided {SVG} generation with diffusion model},
  booktitle = {IEEE/CVF Conference on Computer Vision and Pattern Recognition ({CVPR})},
  pages     = {4546--4555},
  year      = {2024},
  doi       = {10.1109/CVPR52733.2024.00435}
}

@inproceedings{tang2024strokenuwa,
  author    = {Tang, Zecheng and Wu, Chenfei and Zhang, Zekai and Ni, Minheng and Yin, Shengming and Liu, Yu and Yang, Zhengyuan and Wang, Lijuan and Liu, Zicheng and Li, Juntao and Duan, Nan},
  title     = {{StrokeNUWA}: Tokenizing strokes for vector graphic synthesis},
  booktitle = {International Conference on Machine Learning ({ICML})},
  series    = {Proceedings of Machine Learning Research},
  volume    = {235},
  pages     = {47830--47845},
  year      = {2024},
  url       = {https://proceedings.mlr.press/v235/tang24h.html}
}

@article{wu2023iconshop,
  author  = {Wu, Ronghuan and Su, Wanchao and Ma, Kede and Liao, Jing},
  title   = {{IconShop}: Text-guided vector icon synthesis with autoregressive transformers},
  journal = {ACM Transactions on Graphics},
  volume  = {42},
  number  = {6},
  pages   = {230:1--230:14},
  year    = {2023},
  doi     = {10.1145/3618364}
}

@article{vinker2022clipasso,
  author  = {Vinker, Yael and Pajouheshgar, Ehsan and Bo, Jessica Y. and Bachmann, Roman Christian and Bermano, Amit Haim and Cohen-Or, Daniel and Zamir, Amir and Shamir, Ariel},
  title   = {{CLIPasso}: Semantically-aware object sketching},
  journal = {ACM Transactions on Graphics},
  volume  = {41},
  number  = {4},
  pages   = {86:1--86:11},
  year    = {2022},
  doi     = {10.1145/3528223.3530068}
}

@inproceedings{vinker2023clipascene,
  author    = {Vinker, Yael and Alaluf, Yuval and Cohen-Or, Daniel and Shamir, Ariel},
  title     = {{CLIPascene}: Scene sketching with different types and levels of abstraction},
  booktitle = {IEEE/CVF International Conference on Computer Vision ({ICCV})},
  pages     = {4123--4133},
  year      = {2023},
  doi       = {10.1109/ICCV51070.2023.00383}
}

@inproceedings{vinker2025sketchagent,
  author    = {Vinker, Yael and Rott Shaham, Tamar and Zheng, Kristine and Zhao, Alex and Fan, Judith E. and Torralba, Antonio},
  title     = {{SketchAgent}: Language-driven sequential sketch generation},
  booktitle = {IEEE/CVF Conference on Computer Vision and Pattern Recognition ({CVPR})},
  pages     = {23355--23368},
  year      = {2025},
  doi       = {10.1109/CVPR52734.2025.02175}
}

@article{collins2026sketchvlm,
  author  = {Collins, Brandon and Bolton, Logan and Nguyen, Hung Huy and Taesiri, Mohammad Reza and Bui, Trung and Nguyen, Anh Totti},
  title   = {{SketchVLM}: Vision language models can annotate images to explain thoughts and guide users},
  journal = {arXiv preprint arXiv:2604.22875},
  year    = {2026},
  doi     = {10.48550/arXiv.2604.22875},
  url     = {https://arxiv.org/abs/2604.22875}
}

@article{xu2023freehand,
  author  = {Xu, Peng and Hospedales, Timothy M. and Yin, Qiyue and Song, Yi-Zhe and Xiang, Tao and Wang, Liang},
  title   = {Deep learning for free-hand sketch: {A} survey},
  journal = {IEEE Transactions on Pattern Analysis and Machine Intelligence},
  volume  = {45},
  number  = {1},
  pages   = {285--312},
  year    = {2023},
  doi     = {10.1109/TPAMI.2022.3148853}
}

@inproceedings{hu2024sketchpad,
  author    = {Hu, Yushi and Shi, Weijia and Fu, Xingyu and Roth, Dan and Ostendorf, Mari and Zettlemoyer, Luke and Smith, Noah A. and Krishna, Ranjay},
  title     = {Visual sketchpad: Sketching as a visual chain of thought for multimodal language models},
  booktitle = {Advances in Neural Information Processing Systems ({NeurIPS})},
  year      = {2024},
  url       = {http://papers.nips.cc/paper_files/paper/2024/hash/fb82011040977c7712409fbdb5456647-Abstract-Conference.html}
}

@inproceedings{menon2024whiteboard,
  author    = {Menon, Sachit and Zemel, Richard S. and Vondrick, Carl},
  title     = {{Whiteboard-of-Thought}: Thinking step-by-step across modalities},
  booktitle = {Conference on Empirical Methods in Natural Language Processing ({EMNLP})},
  pages     = {20016--20031},
  publisher = {Association for Computational Linguistics},
  year      = {2024},
  doi       = {10.18653/v1/2024.emnlp-main.1117}
}

@inproceedings{xing2023diffsketcher,
  author    = {Xing, XiMing and Wang, Chuang and Zhou, Haitao and Zhang, Jing and Yu, Qian and Xu, Dong},
  title     = {DiffSketcher: Text guided vector sketch synthesis through latent diffusion models},
  booktitle = {Advances in Neural Information Processing Systems ({NeurIPS})},
  volume    = {36},
  year      = {2023},
  url       = {https://proceedings.neurips.cc/paper_files/paper/2023/file/333e67fc4728f147d31608db3ca78e09-Paper-Conference.pdf},
  doi       = {10.52202/075280-0698}
}

@inproceedings{arar2025swiftsketch,
    author = {Arar, Ellie and Frenkel, Yarden and Cohen-Or, Daniel and Shamir, Ariel and Vinker, Yael},
    title = {SwiftSketch: A Diffusion Model for Image-to-Vector Sketch Generation},
    year = {2025},
    isbn = {9798400715402},
    publisher = {Association for Computing Machinery},
    address = {New York, NY, USA},
    url = {https://doi.org/10.1145/3721238.3730612},
    doi = {10.1145/3721238.3730612},
    booktitle = {Proceedings of the Special Interest Group on Computer Graphics and Interactive Techniques Conference Conference Papers},
    articleno = {82},
    numpages = {12},
    series = {SIGGRAPH Conference Papers '25}
}

@inproceedings{wang2023sketchknitter,
  title={SketchKnitter: Vectorized Sketch Generation with Diffusion Models},
  author={Wang, Qiang and Deng, Haoge and Qi, Yonggang and Li, Da and Song, Yi-Zhe},
  booktitle={The Eleventh International Conference on Learning Representations},
  year={2023}
}

@inproceedings{das2020beziersketch,
  title={B{\'e}ziersketch: A generative model for scalable vector sketches},
  author={Das, Ayan and Yang, Yongxin and Hospedales, Timothy and Xiang, Tao and Song, Yi-Zhe},
  booktitle={European conference on computer vision},
  year={2020},
}

@inproceedings{
    ha2018sketchrnn,
    title={A Neural Representation of Sketch Drawings},
    author={David Ha and Douglas Eck},
    booktitle={International Conference on Learning Representations},
    year={2018},
    url={https://openreview.net/forum?id=Hy6GHpkCW},
}

@inproceedings{li2019photosketching,
  author    = {Li, Mengtian and Lin, Zhe and Mech, Radomir and Yumer, Ersin and Ramanan, Deva},
  title     = {{Photo-Sketching}: Inferring contour drawings from images},
  booktitle = {IEEE Winter Conference on Applications of Computer Vision ({WACV})},
  pages     = {1403--1412},
  year      = {2019},
  doi       = {10.1109/WACV.2019.00154}
}

@inproceedings{lee2011shadowdraw,
  author    = {Lee, Yong Jae and Zitnick, C. Lawrence and Cohen, Michael F.},
  title     = {{ShadowDraw}: Real-time user guidance for freehand drawing},
  booktitle = {ACM SIGGRAPH 2011 Papers},
  pages     = {1--10},
  year      = {2011},
  doi       = {10.1145/1964921.1964922}
}

@incollection{tversky2013visualizing,
  author    = {Tversky, Barbara},
  title     = {Visualizing thought},
  booktitle = {Handbook of Human Centric Visualization},
  pages     = {3--40},
  publisher = {Springer},
  year      = {2013}
}

@inproceedings{liu2020neural,
  title={Neural contours: Learning to draw lines from 3d shapes},
  author={Liu, Difan and Nabail, Mohamed and Hertzmann, Aaron and Kalogerakis, Evangelos},
  booktitle={2020 IEEE/CVF Conference on Computer Vision and Pattern Recognition (CVPR)},
  pages={5427--5435},
  year={2020},
  organization={IEEE}
}

@article{royall1998clox,
  author  = {Royall, Donald R. and Cordes, Jeffrey A. and Polk, Marsha},
  title   = {{CLOX}: An executive clock drawing task},
  journal = {Journal of Neurology, Neurosurgery \& Psychiatry},
  volume  = {64}, number = {5}, pages = {588--594}, year = {1998},
  doi     = {10.1136/jnnp.64.5.588}
}

@inproceedings{chan2022linedrawings,
  author    = {Chan, Caroline and Durand, Fr{\'e}do and Isola, Phillip},
  title     = {Learning to generate line drawings that convey geometry and semantics},
  booktitle = {Proceedings of the IEEE/CVF Conference on Computer Vision and Pattern Recognition},
  pages     = {7915--7925},
  year      = {2022},
  url       = {https://arxiv.org/abs/2203.12691}
}

@inproceedings{yi2019apdrawinggan,
  author    = {Yi, Ran and Liu, Yong-Jin and Lai, Yu-Kun and Rosin, Paul L.},
  title     = {Apdrawinggan: Generating artistic portrait drawings from face photos with hierarchical gans},
  booktitle = {Proceedings of the IEEE/CVF Conference on Computer Vision and Pattern Recognition},
  pages     = {10743--10752},
  year      = {2019}
}

@inproceedings{frans2022clipdraw,
  author    = {Frans, Kevin and Soros, L. B. and Witkowski, Olaf},
  title     = {Clipdraw: exploring text-to-drawing synthesis through language-image encoders},
  booktitle = {Proceedings of the 36th International Conference on Neural Information Processing Systems},
  address   = {Red Hook, NY, USA},
  publisher = {Curran Associates Inc.},
  year      = {2022},
  url       = {https://arxiv.org/abs/2106.14843}
}

@inproceedings{ribeiro2020sketchformer,
  author    = {Ribeiro, Leo Sampaio Ferraz and Bui, Tu and Collomosse, John P. and Ponti, Moacir Antonelli},
  title     = {Sketchformer: Transformer-based representation for sketched structure},
  booktitle = {2020 IEEE/CVF Conference on Computer Vision and Pattern Recognition (CVPR)},
  pages     = {14141--14150},
  year      = {2020},
  url       = {https://arxiv.org/abs/2002.10381}
}

@article{bhunia2020pixelor,
  author  = {Bhunia, Ayan Kumar and Das, Ayan and Muhammad, Umar Riaz and Yang, Yongxin and
             Hospedales, Timothy M. and Xiang, Tao and Gryaditskaya, Yulia and Song, Yi-Zhe},
  title   = {Pixelor: a competitive sketching AI agent. So you think you can sketch?},
  journal = {ACM Transactions on Graphics},
  volume  = {39},
  pages   = {166:1--166:15},
  year    = {2020}
}

@inproceedings{ge2021creative,
  author    = {Ge, Songwei and Goswami, Vedanuj and Zitnick, Larry and Parikh, Devi},
  title     = {Creative sketch generation},
  booktitle = {International Conference on Learning Representations},
  year      = {2021},
  url       = {https://arxiv.org/abs/2011.10039}
}

@article{trojano2009cognitive,
  author  = {Trojano, Luigi and Grossi, Dario and Flash, Tamar},
  title   = {Cognitive neuroscience of drawing: Contributions of neuropsychological, experimental and neurofunctional studies},
  journal = {Cortex},
  volume  = {45}, number = {3}, pages = {269--277}, year = {2009},
  doi     = {10.1016/j.cortex.2008.11.015}
}

@article{karmiloff1990constraints,
  author  = {Karmiloff-Smith, Annette},
  title   = {Constraints on representational change: Evidence from children's drawing},
  journal = {Cognition},
  volume  = {34}, number = {1}, pages = {57--83}, year = {1990},
  doi     = {10.1016/0010-0277(90)90031-E}
}

@inproceedings{hendrycks2021mmlu,
  title     = {Measuring Massive Multitask Language Understanding},
  author    = {Hendrycks, Dan and Burns, Collin and Basart, Steven and Zou, Andy and Mazeika, Mantas and Song, Dawn and Steinhardt, Jacob},
  booktitle = {International Conference on Learning Representations},
  year      = {2021},
  url       = {https://openreview.net/forum?id=d7KBjmI3GmQ}
}

@inproceedings{zellers2019hellaswag,
    title = "{H}ella{S}wag: Can a Machine Really Finish Your Sentence?",
    author = "Zellers, Rowan  and Holtzman, Ari  and Bisk, Yonatan  and Farhadi, Ali  and Choi, Yejin",
    editor = "Korhonen, Anna  and Traum, David  and M{\`a}rquez, Llu{\'i}s",
    booktitle = "Proceedings of the 57th Annual Meeting of the {A}ssociation for {C}omputational {L}inguistics",
    month = jul,
    year = "2019",
    address = "Florence, Italy",
    publisher = "Association for Computational Linguistics",
    url = "https://aclanthology.org/P19-1472/",
    doi = "10.18653/v1/P19-1472",
    pages = "4791--4800"
}

@article{sakaguchi2020winogrande,
  title={Winogrande: An adversarial winograd schema challenge at scale},
  author={Sakaguchi, Keisuke and Bras, Ronan Le and Bhagavatula, Chandra and Choi, Yejin},
  journal={Communications of the ACM},
  volume={64},
  number={9},
  pages={99--106},
  year={2021},
  publisher={ACM New York, NY, USA}
}

@inproceedings{lin2022truthfulqa,
  title={Truthfulqa: Measuring how models mimic human falsehoods},
  author={Lin, Stephanie and Hilton, Jacob and Evans, Owain},
  booktitle={Proceedings of the 60th annual meeting of the association for computational linguistics (volume 1: long papers)},
  pages={3214--3252},
  year={2022}
}

@misc{eval-harness,
  author       = {Gao, Leo and Tow, Jonathan and Abbasi, Baber and Biderman, Stella and Black, Sid and DiPofi, Anthony and Foster, Charles and Golding, Laurence and Hsu, Jeffrey and Le Noac'h, Alain and Li, Haonan and McDonell, Kyle and Muennighoff, Niklas and Ociepa, Chris and Phang, Jason and Reynolds, Laria and Schoelkopf, Hailey and Skowron, Aviya and Sutawika, Lintang and Tang, Eric and Thite, Anish and Wang, Ben and Wang, Kevin and Zou, Andy},
  title        = {The Language Model Evaluation Harness},
  month        = 07,
  year         = 2024,
  publisher    = {Zenodo},
  version      = {v0.4.3},
  doi          = {10.5281/zenodo.12608602},
  url          = {https://zenodo.org/records/12608602}
}

@article{eitz2012tuberlin,
  title   = {How Do Humans Sketch Objects?},
  author  = {Eitz, Mathias and Hays, James and Alexa, Marc},
  journal = {ACM Transactions on Graphics},
  volume  = {31},
  number  = {4},
  pages   = {44:1--44:10},
  year    = {2012},
  doi     = {10.1145/2185520.2185540}
}

@article{hertzmann2003survey,
  title   = {A Survey of Stroke-Based Rendering},
  author  = {Hertzmann, Aaron},
  journal = {IEEE Computer Graphics and Applications},
  volume  = {23},
  number  = {4},
  pages   = {70--81},
  year    = {2003},
  doi     = {10.1109/MCG.2003.1210867}
}

@inproceedings{kazi2017dreamsketch,
  title     = {{DreamSketch}: Early Stage 3D Design
               Explorations with Sketching and Generative Design},
  author    = {Kazi, Rubaiat Habib and Grossman, Tovi
               and Cheong, Hyunmin and Hashemi, Ali
               and Fitzmaurice, George},
  booktitle = {Proceedings of the 30th Annual ACM Symposium
               on User Interface Software and Technology},
  pages     = {401--414},
  year      = {2017},
  doi       = {10.1145/3126594.3126662}
}

@inproceedings{kazi2014draco,
  title     = {{Draco}: Bringing Life to Illustrations
               with Kinetic Textures},
  author    = {Kazi, Rubaiat Habib and Chevalier, Fanny
               and Grossman, Tovi and Zhao, Shengdong
               and Fitzmaurice, George},
  booktitle = {Proceedings of the SIGCHI Conference
               on Human Factors in Computing Systems},
  pages     = {351--360},
  year      = {2014},
  doi       = {10.1145/2556288.2556987}
}

@inproceedings{salisbury1994interactive,
  title={Interactive pen-and-ink illustration},
  author={Salisbury, Michael P and Anderson, Sean E and Barzel, Ronen and Salesin, David H},
  booktitle={Proceedings of the 21st annual conference on Computer graphics and interactive techniques},
  pages={101--108},
  year={1994}
}

@inproceedings{kalnins2002wysiwyg,
  title={WYSIWYG NPR: Drawing strokes directly on 3D models},
  author={Kalnins, Robert D and Markosian, Lee and Meier, Barbara J and Kowalski, Michael A and Lee, Joseph C and Davidson, Philip L and Webb, Matthew and Hughes, John F and Finkelstein, Adam},
  booktitle={Proceedings of the 29th annual conference on Computer graphics and interactive techniques},
  pages={755--762},
  year={2002}
}

@inproceedings{igarashi1999teddy,
  author = {Takeo Igarashi and Satoshi Matsuoka
            and Hidehiko Tanaka},
  title = {Teddy: A Sketching Interface for 3D Freeform Design},
  booktitle = {Proceedings of SIGGRAPH},
  pages = {409--416},
  year = {1999},
  doi = {10.1145/311535.311602}
}

@article{mo2021virtualsketching,
  title={General virtual sketching framework for vector line art},
  author={Mo, Haoran and Simo-Serra, Edgar and Gao, Chengying and Zou, Changqing and Wang, Ruomei},
  journal={ACM Transactions on Graphics (TOG)},
  volume={40},
  number={4},
  pages={1--14},
  year={2021},
  publisher={ACM, New York, NY, USA}
}

@inproceedings{markosian1997real,
  title={Real-Time Nonphotorealistic Rendering},
  author={Markosian, Lee and Kowalski, Michael A. and Trychin, Samuel J. and Bourdev, Lubomir D. and Goldstein, Daniel and Hughes, John F.},
  booktitle={Proceedings of SIGGRAPH},
  pages={415--420},
  year={1997},
  doi={10.1145/258734.258894}
}

@article{decarlo2002stylization,
  title={Stylization and Abstraction of Photographs},
  author={DeCarlo, Douglas and Santella, Anthony},
  journal={ACM Transactions on Graphics},
  volume={21},
  number={3},
  pages={769--776},
  year={2002},
  doi={10.1145/566654.566650}
}

@inproceedings{song2018shortcut,
  title={Learning to sketch with shortcut cycle consistency},
  author={Song, Jifei and Pang, Kaiyue and Song, Yi-Zhe and Xiang, Tao and Hospedales, Timothy M},
  booktitle={2018 IEEE/CVF conference on computer vision and pattern recognition},
  pages={801--810},
  year={2018},
  organization={IEEE}
}

@article{berger2013style,
  title={Style and abstraction in portrait sketching},
  author={Berger, Itamar and Shamir, Ariel and Mahler, Moshe and Carter, Elizabeth and Hodgins, Jessica},
  journal={ACM Transactions on Graphics (TOG)},
  volume={32},
  number={4},
  pages={1--12},
  year={2013},
  publisher={ACM, New York, NY, USA}
}

@inproceedings{kampelmuhler2020synthesizing,
  title={Synthesizing human-like sketches from natural images using a conditional convolutional decoder},
  author={Kampelmuhler, Moritz and Pinz, Axel},
  booktitle={Proceedings of the IEEE/CVF winter conference on applications of computer vision},
  pages={3203--3211},
  year={2020}
}

@article{wu2026reinforcing,
  title={Reinforcing spatial reasoning in vision-language models with interwoven thinking and visual drawing},
  author={Wu, Junfei and Guan, Jian and Feng, Kaituo and Liu, Qiang and Wu, Shu and Wang, Liang and Wu, Wei and Tan, Tieniu},
  journal={Advances in Neural Information Processing Systems},
  volume={38},
  pages={143297--143330},
  year={2026}
}

@inproceedings{salisbury1997orientable,
  title={Orientable textures for image-based pen-and-ink illustration},
  author={Salisbury, Michael P and Wong, Michael T and Hughes, John F and Salesin, David H},
  booktitle={Proceedings of the 24th annual conference on Computer graphics and interactive techniques},
  pages={401--406},
  year={1997}
}

@inproceedings{winkenbach1996rendering,
  title={Rendering parametric surfaces in pen and ink},
  author={Winkenbach, Georges and Salesin, David H},
  booktitle={Proceedings of the 23rd annual conference on Computer graphics and interactive techniques},
  pages={469--476},
  year={1996}
}

@inproceedings{du2026teaching,
  title={Teaching an agent to sketch one part at a time},
  author={Du, Xiaodan and Xu, Ruize and Yunis, David and Vinker, Yael and Shakhnarovich, Greg},
  booktitle={European Conference on Computer Vision},
  pages={248--265},
  year={2026},
  organization={Springer}
}

@inproceedings{moetesum2015automated,
  title={Automated scoring of bender gestalt test using image analysis techniques},
  author={Moetesum, Momina and Siddiqi, Imran and Masroor, Uzma and Djeddi, Chawki},
  booktitle={2015 13th International Conference on Document Analysis and Recognition (ICDAR)},
  pages={666--670},
  year={2015},
  organization={IEEE}
}

@article{zhang2021overview,
  title={Overview of the complex figure test and its clinical application in neuropsychiatric disorders, including copying and recall},
  author={Zhang, Xiaonan and Lv, Liangliang and Min, Guowen and Wang, Qiuyan and Zhao, Yarong and Li, Yang},
  journal={Frontiers in neurology},
  volume={12},
  pages={680474},
  year={2021},
  publisher={Frontiers Media SA}
}

@inproceedings{mihai2021learning,
  author    = {Mihai, Daniela and Hare, Jonathon},
  title     = {Learning to Draw: Emergent Communication through Sketching},
  booktitle = {Advances in Neural Information Processing Systems},
  volume    = {34},
  pages     = {7153--7166},
  year      = {2021},
  url       = {https://proceedings.neurips.cc/paper/2021/hash/39d0a8908fbe6c18039ea8227f827023-Abstract.html}
}

@inproceedings{qiu2022emergent,
  author    = {Qiu, Shuwen and Xie, Sirui and Fan, Lifeng and Gao, Tao and Joo, Jungseock and Zhu, Song-Chun and Zhu, Yixin},
  title     = {Emergent Graphical Conventions in a Visual Communication Game},
  booktitle = {Advances in Neural Information Processing Systems},
  volume    = {35},
  pages     = {13119--13131},
  year      = {2022},
  doi       = {10.52202/068431-0953}
}

@inproceedings{davis2016cocreative,
  author    = {Davis, Nicholas and Hsiao, Chih-Pin and Singh, Kunwar Yashraj and Magerko, Brian},
  title     = {Co-Creative Drawing Agent with Object Recognition},
  booktitle = {Proceedings of the AAAI Conference on Artificial Intelligence and Interactive Digital Entertainment},
  volume    = {12},
  number    = {1},
  pages     = {9--15},
  year      = {2016},
  doi       = {10.1609/aiide.v12i1.12863}
}

@inproceedings{huang2020scones,
  author    = {Huang, Forrest and Schoop, Eldon and Ha, David and Canny, John},
  title     = {{Scones}: Towards Conversational Authoring of Sketches},
  booktitle = {Proceedings of the 25th International Conference on Intelligent User Interfaces},
  pages     = {313--323},
  year      = {2020},
  doi       = {10.1145/3377325.3377485}
}

@article{10.1145/882262.882354, author = {DeCarlo, Doug and Finkelstein, Adam and Rusinkiewicz, Szymon and Santella, Anthony}, title = {Suggestive contours for conveying shape}, year = {2003}, issue_date = {July 2003}, publisher = {Association for Computing Machinery}, address = {New York, NY, USA}, volume = {22}, number = {3}, issn = {0730-0301}, url = {https://doi.org/10.1145/882262.882354}, doi = {10.1145/882262.882354}, journal = {ACM Trans. Graph.}, month = jul, pages = {848–855}, numpages = {8} }

@article{judd2007apparent,
  title={Apparent ridges for line drawing},
  author={Judd, Tilke and Durand, Fr{\'e}do and Adelson, Edward},
  journal={ACM transactions on graphics (TOG)},
  volume={26},
  number={3},
  pages={19},
  year={2007},
  publisher={ACM, New York, NY, USA}
}

@article{winnemoller2012xdog,
  title={XDoG: An eXtended difference-of-Gaussians compendium including advanced image stylization},
  author={Winnem{\"o}ller, Holger and Kyprianidis, Jan Eric and Olsen, Sven C},
  journal={Computers \& Graphics},
  volume={36},
  number={6},
  pages={740--753},
  year={2012},
  publisher={Elsevier}
}

@inproceedings{huang2019learning,
  title={Learning to paint with model-based deep reinforcement learning},
  author={Huang, Zhewei and Heng, Wen and Zhou, Shuchang},
  booktitle={Proceedings of the IEEE/CVF international conference on computer vision},
  pages={8709--8718},
  year={2019}
}

@article{lake2015human,
  title={Human-level concept learning through probabilistic program induction},
  author={Lake, Brenden M and Salakhutdinov, Ruslan and Tenenbaum, Joshua B},
  journal={Science},
  volume={350},
  number={6266},
  pages={1332--1338},
  year={2015},
  publisher={American Association for the Advancement of Science}
}

@inproceedings{lin2020sketch,
  title={Sketch-bert: Learning sketch bidirectional encoder representation from transformers by self-supervised learning of sketch gestalt},
  author={Lin, Hangyu and Fu, Yanwei and Xue, Xiangyang and Jiang, Yu-Gang},
  booktitle={2020 IEEE/CVF Conference on Computer Vision and Pattern Recognition (CVPR)},
  pages={6757--6766},
  year={2020},
  organization={IEEE}
}

@inproceedings{fan2019collabdraw,
  title={Collabdraw: an environment for collaborative sketching with an artificial agent},
  author={Fan, Judith E and Dinculescu, Monica and Ha, David},
  booktitle={Proceedings of the 2019 Conference on Creativity and Cognition},
  pages={556--561},
  year={2019}
}

@inproceedings{yue2024mmmu,
  title={Mmmu: A massive multi-discipline multimodal understanding and reasoning benchmark for expert agi},
  author={Yue, Xiang and Ni, Yuansheng and Zhang, Kai and Zheng, Tianyu and Liu, Ruoqi and Zhang, Ge and Stevens, Samuel and Jiang, Dongfu and Ren, Weiming and Sun, Yuxuan and others},
  booktitle={Proceedings of the IEEE/CVF conference on computer vision and pattern recognition},
  pages={9556--9567},
  year={2024}
}

@inproceedings{masry2022chartqa,
  title={Chartqa: A benchmark for question answering about charts with visual and logical reasoning},
  author={Masry, Ahmed and Tan, Jia Qing and Joty, Shafiq and Hoque, Enamul and others},
  booktitle={Findings of the association for computational linguistics: ACL 2022},
  pages={2263--2279},
  year={2022}
}

@inproceedings{rodriguez2025starvector,
  title     = {StarVector: Generating Scalable Vector Graphics Code from Images and Text},
  author    = {Rodriguez, Juan A. and Puri, Abhay and Agarwal, Shubham and Laradji, Issam H. and Rodriguez, Pau and Rajeswar, Sai and Vazquez, David and Pal, Christopher and Pedersoli, Marco},
  booktitle = {Proceedings of the IEEE/CVF Conference on Computer Vision and Pattern Recognition (CVPR)},
  pages     = {16175--16186},
  year      = {2025}
}

@inproceedings{xing2025llm4svg,
  title     = {Empowering {LLMs} to Understand and Generate Complex Vector Graphics},
  author    = {Xing, Ximing and Hu, Juncheng and Liang, Guotao and Zhang, Jing and Xu, Dong and Yu, Qian},
  booktitle = {Proceedings of the IEEE/CVF Conference on Computer Vision and Pattern Recognition (CVPR)},
  pages     = {19487--19497},
  year      = {2025}
}

@inproceedings{yang2025omnisvg,
  title     = {{OmniSVG}: A Unified Scalable Vector Graphics Generation Model},
  author    = {Yang, Yiying and Cheng, Wei and Chen, Sijin and Zeng, Xianfang and Yin, Fukun and Zhang, Jiaxu and Wang, Liao and Yu, Gang and Ma, Xingjun and Jiang, Yu-Gang},
  booktitle = {Advances in Neural Information Processing Systems (NeurIPS)},
  year      = {2025}
}

@inproceedings{belouadi2024automatikz,
  title     = {{AutomaTikZ}: Text-Guided Synthesis of Scientific Vector Graphics with {TikZ}},
  author    = {Belouadi, Jonas and Lauscher, Anne and Eger, Steffen},
  booktitle = {International Conference on Learning Representations (ICLR)},
  year      = {2024}
}

@inproceedings{sharma2024visioncheckup,
  title     = {A Vision Check-up for Language Models},
  author    = {Sharma, Pratyusha and Rott Shaham, Tamar and Baradad, Manel and Fu, Stephanie and Rodriguez-Munoz, Adrian and Duggal, Shivam and Isola, Phillip and Torralba, Antonio},
  booktitle = {Proceedings of the IEEE/CVF Conference on Computer Vision and Pattern Recognition (CVPR)},
  pages     = {14410--14419},
  year      = {2024}
}

@misc{googledeepmind2026gemini38flash,
  author = {{Google DeepMind}},
  title  = {Gemini 3.8 Flash model card},
  year   = {2026},
}

@article{greydanus2026pengpt,
  title={PenGPT: A Generative Transformer for Handwriting and Sketches},
  author={Greydanus, Sam},
  journal={arXiv preprint arXiv:2611.38036},
  year={2026}
}
}

\clearpage
\setcounter{section}{0}
\renewcommand{\thesection}{A\arabic{section}}
\renewcommand{\theHsection}{A\arabic{section}}
\setcounter{figure}{0}\renewcommand{\thefigure}{A\arabic{figure}}
\setcounter{table}{0}\renewcommand{\thetable}{A\arabic{table}}
\renewcommand{\numberline}[1]{#1\hskip 1em\relax}
\addtocontents{toc}{\protect\setcounter{tocdepth}{3}}

\clearpage
\maketitlesupplementary

\setcounter{tocdepth}{3}
\setcounter{secnumdepth}{3}
\tableofcontents

\paragraph{Interactive visualization} An interactive version of the drawing task space is available at \taskspacelink{}.

\section{Implementation Details}
\label{app:hyperparams}

We train all three backbones (\qwenThreeZero, \qwenThreeFive{} and \gemmaFour) with the same
hyperparameters. In both stages we keep the original weights frozen
and train LoRA adapters of rank 16 and scaling factor $\alpha = 16$, attached to every linear
layer of the language model and of the vision encoder. Both stages use the AdamW optimizer with
a cosine learning-rate schedule and clip gradients to a maximum norm of 0.3.

\paragraph{Supervised fine-tuning} The first stage makes a single pass over the training mixture, which takes 324 optimizer steps
at an effective batch size of 256. The learning rate warms up linearly over the first
5\% of the steps to a peak of $2\cdot10^{-4}$ and then decays. We apply a weight decay of 0.001
and a LoRA dropout of 0.05, and limit sequences to 4,096 tokens.

\paragraph{On-policy distillation} The second stage continues training the adapter produced by fine-tuning. Training is fully
on-policy: for every prompt, the current student samples one completion (temperature 0.9,
top-$p$ 0.95), and along that completion we minimize the forward KL divergence
$\mathrm{KL}(p_{\text{teacher}} \,\|\, p_{\text{student}})$ between the two next-token
distributions. To keep this affordable, the divergence is computed over the teacher's 16 most
likely tokens at each position, with the remaining probability mass grouped into a single term.
Prompts and completions are each capped at 1,024 tokens. We train for 155 optimizer steps with
128 rollouts per step, roughly one pass over the 19,944 distillation prompts, at a learning rate
of $4\cdot10^{-5}$ with no warm-up, no weight decay and dropout disabled. The student's weights
are copied to the rollout generator after every step, so every rollout comes from the current
model.

\paragraph{Inference} We evaluated all final VLM checkpoints using greedy decoding (temperature $0$), generating a single response per example. We allocated a thinking budget of $12{,}000$ tokens and an answer budget of $4{,}000$ tokens, totaling a maximum of $16{,}000$ tokens per response, sufficient to answer any benchmark task. Reasoning was enabled for all models that support it. For Qwen3.8-27B, we additionally set the reasoning effort to \texttt{xhigh}.

\paragraph{Hardware} Every run fits on a single node. Fine-tuning runs data-parallel on four NVIDIA H100 (80\,GB)
GPUs with DeepSpeed ZeRO-2. Distillation uses three H100 GPUs: one serves the frozen teacher with vLLM, one serves the student to generate rollouts, and one runs the optimization.
Fine-tuning takes 6.9\,h, 19.4\,h and 3.6\,h for \qwenThreeZero, \qwenThreeFive{} and \gemmaFour{}
respectively, and distillation takes 13.5\,h, 23.7\,h and 5.5\,h.

\section{A Unified Task Space: More Details}
\label{app:TaskSpaceLiterature}

\subsection{Relationship to Prior Cognitive Frameworks of Drawing}
\citet{fan2023drawing} provide an influential synthesis of the drawing literature, framing drawing as a versatile cognitive tool.
Their account emphasizes the interplay between several cognitive processes: \textbf{perception}, which supports the observation and interpretation of visual information; \textbf{memory}, which includes both memories of specific experiences and general knowledge about objects and concepts; and \textbf{social inference}, which allows a drawer to consider what information a viewer needs to understand a representation. \textbf{Motor abilities} also shape drawing production through the physical actions and constraints involved in producing marks.

This perspective helps explain why, for example, drawings of the same object can differ substantially depending on the task and its purpose. Copying an observed object places different demands on perception and memory than reproducing it after the reference has been removed. When drawing to communicate, a person may emphasize features that distinguish an object from alternatives, even when those features are not the most visually prominent. Similarly, a drawing intended to explain how a machine works may emphasize functional relationships, while a drawing intended to depict its appearance may preserve different visual details. Drawing can also support learning, where constructing an external representation influences what the drawer subsequently remembers or understands. These examples illustrate that drawing activities engage multiple interacting processes, and that the resulting representations depend not only on what information is available, but also on what the drawing is intended to accomplish.

\paragraph{From cognitive processes to a common task space} Our work builds on this perspective, with the goal of organizing drawing tasks from different research traditions within a shared space where their relationships can be examined directly. One possibility would be to characterize each task according to its relative reliance on perception, memory, motor processes, and social inference. Such an organization would preserve much of the richness of Fan et al.'s account, but these processes are not independent, and their relative contributions can vary across individuals and contexts. Moreover, a characterization based solely on cognitive processes does not directly describe the relationship between the information available to the drawer and the representation the task requires.

We therefore focus on two complementary properties of drawing activities:
where the visual content comes from, and what the drawer is required to do with that content. These properties motivate our two-dimensional task space, defined by:
\begin{itemize}
    \item \emph{the source of visual content}: the extent to which a drawing is guided by an available visual reference or must be constructed from memory and prior knowledge.
    
    \item \emph{the degree of transformation}: how much the drawing must depart from the available information. Tasks may require preserving the content as faithfully as possible, reframing it into a different representation (e.g., turning a description into a diagram, or simplifying a sketch for a viewer), or inventing content that is not present in any input.
\end{itemize} 

Together, these dimensions make it possible to distinguish tasks that share similar sources of information but require different representational operations, as well as tasks that pursue similar representational goals using different sources. For example, copying a geometric figure and reproducing it from memory share the goal of preserving visual structure but differ in the information available during drawing. Conversely, copying an observed object and producing an explanatory diagram of that object may rely on the same perceptual input but require substantially different transformations.

\begin{figure*}[t]
    \centering
    \includegraphics[width=1\linewidth]{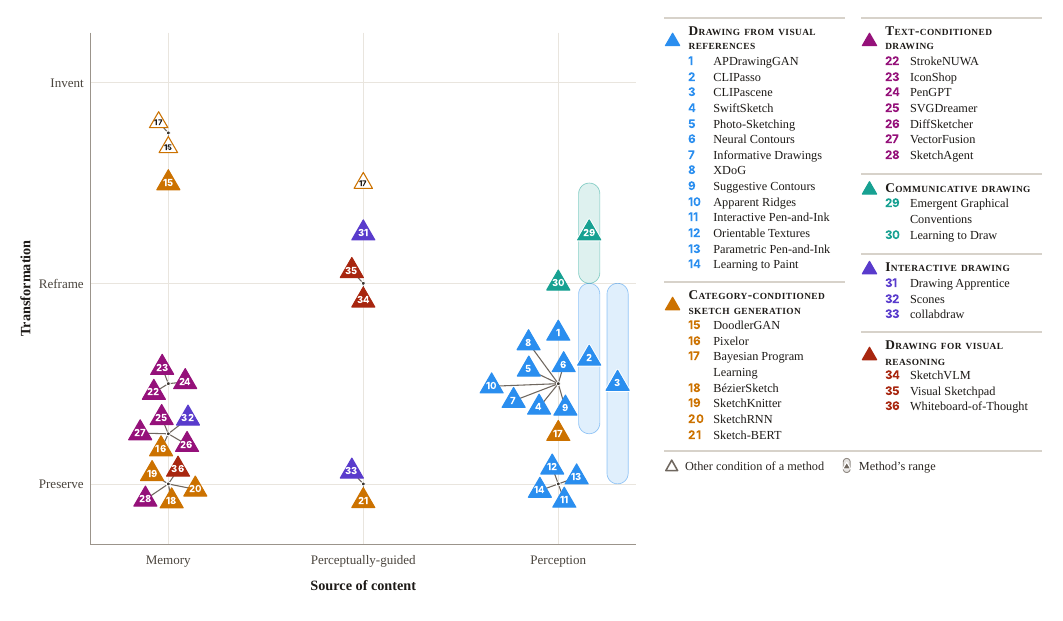}
    \caption{\textbf{Computational methods in the drawing task space.} Each triangle represents an existing computational method and is positioned according to the drawing task addressed in its publication. The methods are grouped and color-coded by family. Shaded areas indicate the range each method covers.}
    \label{fig:sketch_algo_in_space}
\end{figure*}

\paragraph{Relationship to Fan et al} The two axes are designed to remain close to Fan et al.’s account. The source axis directly reflects the balance between perception and memory that they emphasize. The transformation axis captures the range from realistic to abstract drawings that, in their account, results from this balance and from the drawer’s goals. Social inference does not receive its own axis; instead, its effects appear as a reason to transform, since adapting a drawing to a viewer is one way of reframing its content. Finally, the transformation axis extends beyond the scope of Fan et al. to include invention, capturing creative and divergent drawing tasks that are central to many applications but largely absent from their review.

\paragraph{A deliberate reduction of cognitive complexity} Our task space is not intended to replace the richer account of Fan et al., nor to suggest that drawing cognition can be explained by two dimensions. Rather, we retain two properties that are useful for organizing tasks while leaving other aspects of drawing cognition implicit. This has two consequences. First, tasks positioned near one another may still differ in cognitive demands that the space does not capture. Second, a task’s position should not be read as a measure of its psychological difficulty, of the processes engaged by a particular individual, or of the quality of the resulting drawing.

\paragraph{A common frame for human and computational drawing} The benefit of this reduction is a common set of descriptors through which drawing tasks from different traditions can be considered together. Rather than grouping tasks by the field in which they were developed or the function they were designed to investigate, the space emphasizes relationships between their sources of information and their representational demands. Because both properties are defined by the task, the same organization applies to computational drawing research, whose methods span sketch recognition and generation, geometric construction, interactive illustration, visual communication, and reasoning. Mapping these methods alongside established human drawing tasks shows which kinds of drawing current systems address and which remain comparatively unexplored (Figure~\ref{fig:sketch_tasks_in_space} of the main paper).
\\
\subsection{Computational Drawing Methods in the Task Space}
\label{app:sketchingalgs}
\cref{fig:sketch_algo_in_space} maps existing computational methods onto our task space according to the task they were designed to address.

\begin{figure*}[t]
\centering
\includegraphics[width=0.9\linewidth]{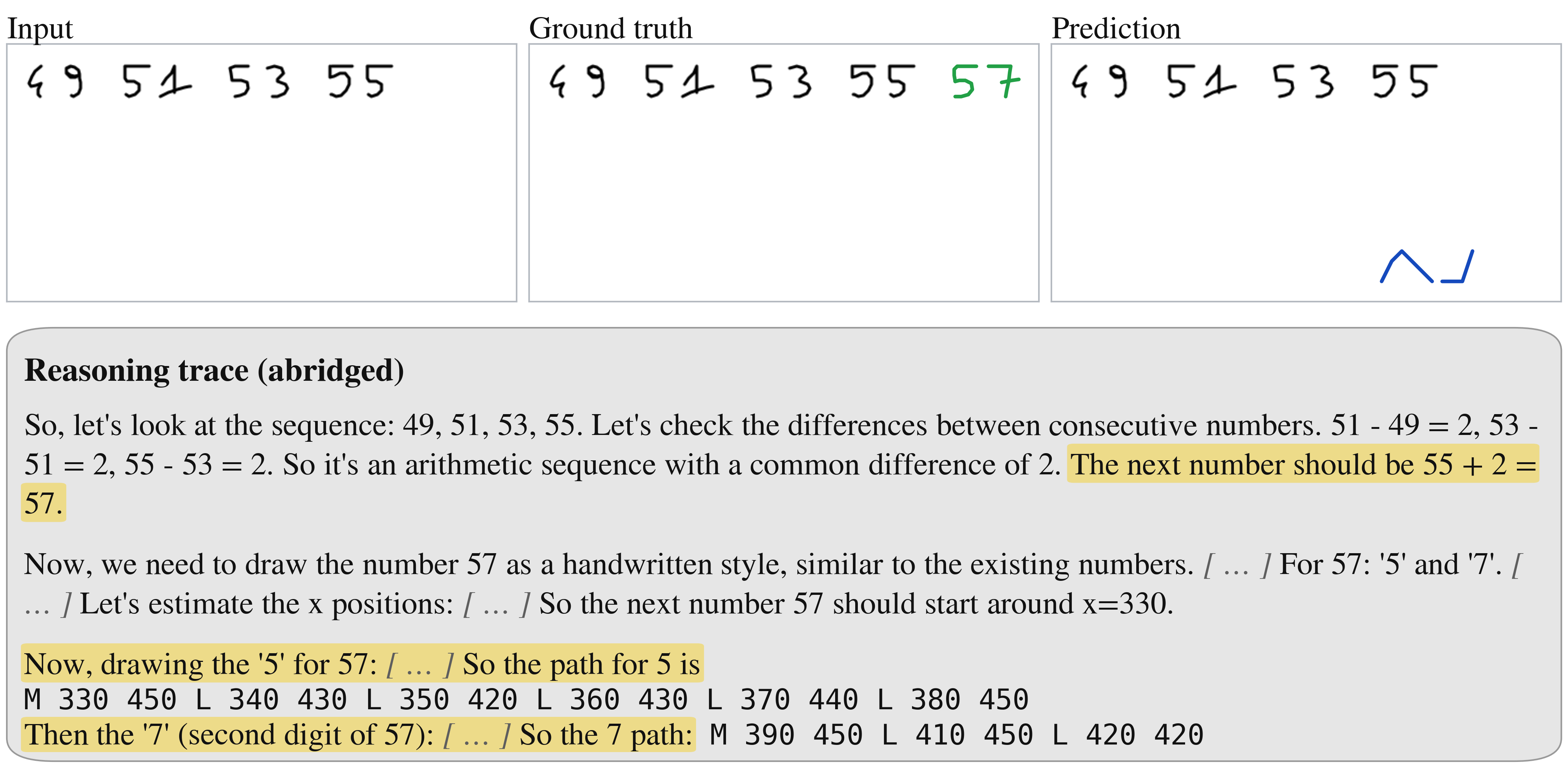}
\caption{\textbf{Example of a prediction for \emph{Continuing numerical sequences}.} The baseline model (\qwenThreeZero{}) identifies the correct answer in its reasoning trace, but its drawing commands fail to render the intended digits.}
\label{fig:reasoning_drawing_gap}
\end{figure*}

\section{The Gap Between Reasoning and Drawing}
\label{app:reasoning_drawing}

In this section we study whether existing models correctly infer what to draw in text, yet fail to translate that reasoning into drawing commands and coordinates. 

Our first clue comes from a qualitative inspection of predictions for \qwenThreeZero{} on the tasks \emph{Continuing numerical sequences} and \emph{Completing arithmetic expressions}. In several cases, the reasoning trace gives the correct textual answer and the model explicitly plans to draw the corresponding digits. Yet the rendered output does not resemble them. 
In \cref{fig:reasoning_drawing_gap} we show one of those cases. The reasoning trace for this sample shows how the model correctly identifies that the solution is the number 57 and attempts to draw each digit. However, the resulting drawing does not resemble the number. 

\begin{table}[b]
\centering
\footnotesize
\setlength{\tabcolsep}{3pt}

\sbox{0}{%
  \begin{tabular}{@{}lcc|cc@{}}
  \toprule
  & \multicolumn{2}{c|}{\textbf{Shape Completion}}
  & \multicolumn{2}{c}{\textbf{Sketch Completion}} \\
  \cmidrule(lr){2-3}\cmidrule(lr){4-5}
  \textbf{Model}
  & \textbf{Reasoning} & \textbf{Drawing}
  & \textbf{Reasoning} & \textbf{Drawing} \\
  \midrule
  \qwenThreeZero{} & 1.00 & 0.00 & 0.72 & 0.13 \\
  Ours             & 1.00 & 0.54 & \textbf{0.78} & \textbf{0.17} \\
  \midrule
  \qwenThreeFive{} & 1.00 & 0.00 & \textbf{0.87} & 0.28 \\
  Ours             & 1.00 & 0.78 & 0.84 & \textbf{0.35} \\
  \midrule
  \gemmaFour{}     & 0.99 & 0.00 & 0.73 & 0.16 \\
  Ours             & 0.96 & 0.26 & \textbf{0.87} & \textbf{0.22} \\
  \bottomrule
  \end{tabular}%
}
\ifdim\wd0>\columnwidth
  \resizebox{\columnwidth}{!}{\usebox{0}}%
\else
  \usebox{0}%
\fi

\caption{\textbf{Reasoning and drawing on completion tasks.}
For Shape Completion ($n{=}100$), Reasoning is the fraction of samples
in which a VLM judge rates the model's approach to the drawing task
as correct, and Drawing is task accuracy.
For Sketch Completion ($n{=}114$), Reasoning is the accuracy of a VLM
judge identifying the target class from the masked trace and the list
of available classes, and Drawing is CLIP top-1 accuracy over the same
class gallery. All scores are on a 0--1 scale.}
\label{tab:reasoning_judge}
\end{table}

Next, we examine this gap quantitatively and more systematically through two experiments on our benchmark tasks. First, for \emph{Shape Completion}, we use a VLM as a judge (Qwen3.8-27B) to decide, based only on its reasoning trace, whether the model understands the task and attempts to locate the missing edge needed to close the shape. We compare these judgments with the drawing accuracy of the task across all three backbones (\cref{tab:reasoning_judge}, left). The judge accepts 99--100\% of baseline traces, while none of the corresponding drawings meet the accuracy threshold. 
Notably, our training raises drawing accuracy from $0$ to between $0.26$ and $0.78$, while reasoning scores remain between $0.96$ and $1.00$.

\begin{figure}[t]
\centering
\includegraphics[width=0.8\linewidth]{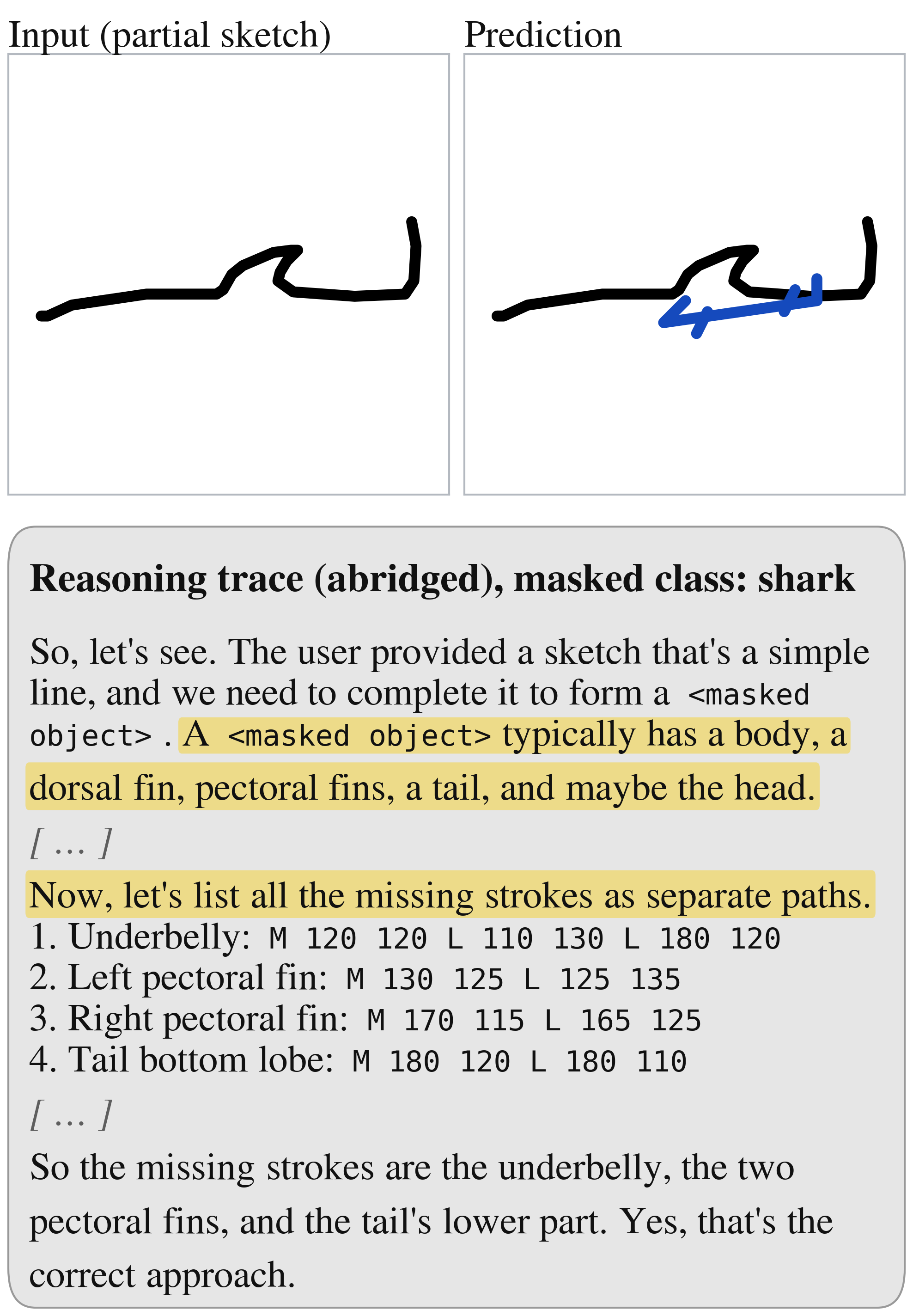}
\caption{\textbf{Example of a prediction for \emph{Sketch Completion}.} The baseline model (\qwenThreeZero{}) identifies the correct parts to draw in its reasoning trace, but its drawing commands fail to render the strokes in the correct position.}
\label{fig:reasoning_drawing_gap_sketch}
\end{figure}

In our second experiment, we investigate, on $114$ \emph{Sketch Completion} examples, whether our baselines correctly break down the task and aim to draw the correct parts in their reasoning. We mask all the explicit references to the target class in each reasoning trace and ask a VLM judge (Qwen3.8-27B) to infer the intended object from the remaining text. We provide the list of classes to the judge. The example in \cref{fig:reasoning_drawing_gap_sketch} illustrates one case where the reasoning trace can still convey the intended object through the descriptions of its parts, meaning the model is correctly describing what elements are already part of the sketch and what is missing to complete it.

\cref{tab:reasoning_judge} also shows that the intended class can be recovered from baseline traces in 71.9--86.8\% of cases. In comparison, CLIP top-1 accuracy on the rendered drawings is only 0.13--0.28 over the same class gallery. These measures assess different aspects of the output, but together suggest that a recognizable drawing intention often fails to translate into a recognizable drawing. Our training mixture improves drawing accuracy for all three backbones and makes the intended class easier to recover from the reasoning trace of two of them.
Together, these results highlight a gap between how models intend to solve a drawing task in text and how effectively they express that solution through drawing commands.

\section{Data Construction}
\label{app:dataset_construction}

This section describes how the input image and the target drawing of each training task were generated.
Furthermore, it provides details on how the training tasks are divided and the augmentations we used. 
We also include additional details on how we designed and built our benchmark tasks.
\subsection{Training Dataset Construction}

\paragraph{Visual Reproduction}
We use different generators for every shape.  For ellipses or irregular polygons we sample one or two closed outlines. Irregular polygons have $3$ to $8$ vertices obtained by placing points around a circle and perturbing their radius and angle at random.
When we sample two outlines, we either keep them apart or shift them until they overlap over at least a quarter of the area of the smaller one. We render the outlines to obtain the input image and keep the paths that generated them as the target drawing.

For the curves we divide the canvas into a grid of up to three rows and three columns and draw one closed curve in each cell. Hence, a sample has between one and nine curves. Inside a cell we scatter 3 to 8 points at random, put them in order around their center, and join them into a closed loop with smooth bends instead of straight sides. We vary how wide the bends are, and how rounded or how sharp the turns come out. We follow the loop with a dense chain of short segments, which becomes the target drawing. Each curve stays inside its own cell, so curves never overlap.

\paragraph{Spatially Guided Drawing}
For \emph{Trail making},  we scatter $4$ to $12$ labeled points over the canvas, keeping a minimum distance between them, and draw each as a circle, a square, a triangle or a plain dot.
We connect them in a given order using B\'ezier curves optimized so that each curve joins its two points without touching any of the others. We use the increasing natural order $1$ to $N$ in half of the samples and a random permutation in the other half. 
We sample positions along these curves and perturb each with a small jitter, so that the resulting polylines resemble human strokes. These polylines become the target drawing.
The input image is rendered from the points alone, without the connecting curves, and the prompt provides the expected sequence.

For \emph{Place digits}, we record the glyphs ourselves as pen strokes through a small annotation interface, collecting $4$ to $7$ handwritten variants of each digit and of the $+$, $-$, $\times$ and $=$ signs.
Every sample takes its glyphs from this bank and rescales them to the size each case requires.

\paragraph{Symbolic-to-Visual Drawing} 
For this family of tasks we build a row of handwritten symbols, render it as the input image, and keep as the target only the digits that continue it: the next term of an arithmetic or geometric progression (\emph{Continuing numerical sequences}), the mirrored copy of the sequence (\emph{Appending digits in reverse order}), or the result of an addition, subtraction or multiplication of one- or two-digit numbers (\emph{Completing arithmetic expressions}). We check that no instance is repeated, within the same split or across splits.

\subsection{Training Subtasks}

\begin{figure}[ht]
  \centering
  \includegraphics[width=0.90\columnwidth]{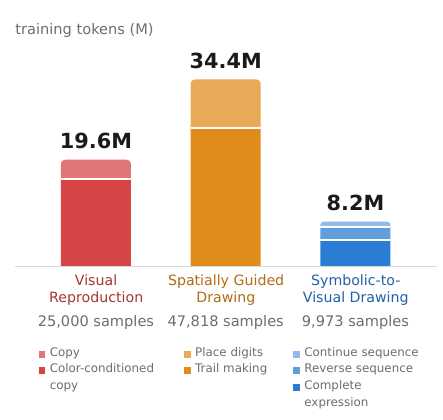}
  \caption{\textbf{Size of our training data.} Target tokens per task family, split by subtask: Visual Reproduction (19.6\,M), Spatially Guided Drawing (34.4\,M) and Symbolic-to-Visual Drawing (8.2\,M), totaling 62.2\,M over 82{,}791 samples.}
  \label{fig:trainingdatasubtasks}
\end{figure}

\cref{fig:trainingdatasubtasks} reports how the dataset divides across subtasks, counted in target tokens: Visual Reproduction splits into \emph{Copy} and \emph{Color-Conditioned Copy} (polygons and curves), Spatially Guided Drawing into \emph{Trail making} and \emph{Place digits}, and Symbolic-to-Visual Drawing into \emph{Continue sequence}, \emph{Reverse sequence} and \emph{Complete expression}. Spatially Guided Drawing is the largest family, with $47{,}818$ samples and $34.4$\,M target tokens. Visual Reproduction reaches $19.6$\,M tokens from $25{,}000$ samples, and Symbolic-to-Visual Drawing has $9{,}973$ samples resulting in $8.2$\,M tokens.

\subsection{Augmentations}
\label{app:augmentations}
\begin{figure}[ht]
  \centering
  \includegraphics[width=\columnwidth]{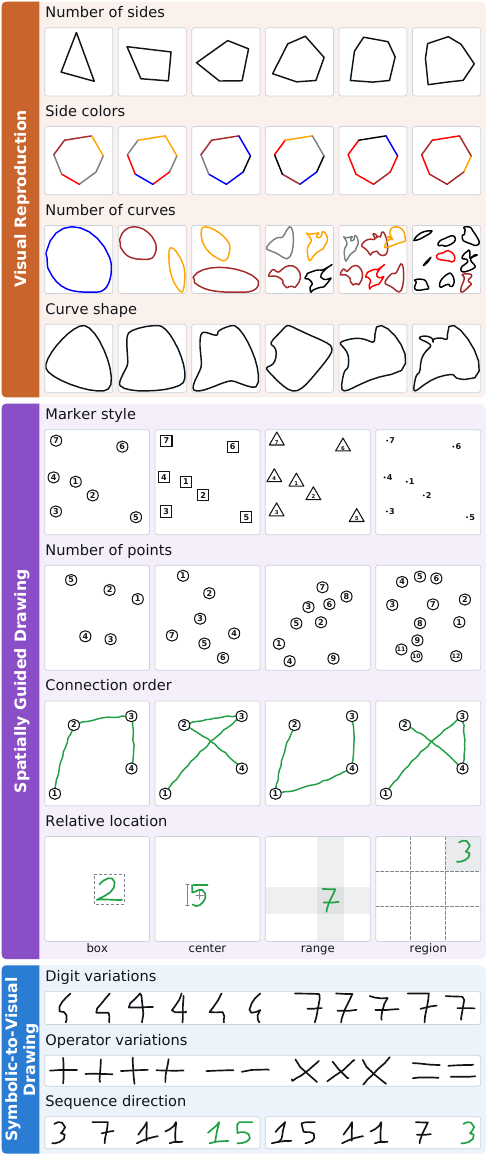}
  \caption{\textbf{Visual augmentations for each of our training tasks.} Tasks are grouped by family, each row varies one factor, and the target is shown in green.}
  \label{fig:visual_aug}
\end{figure}

Every task is parameterized so that a large number of distinct instances can be sampled from it, which allows the model to generalize.
We also designed a series of visual augmentations for each task (\cref{fig:visual_aug}).

Visual Reproduction instances vary in the shape of the primitives to copy and the number of shapes per image: polygons vary in the number of sides, and curves in how irregular their outline is.

For any task involving digits (Spatially Guided Drawing and the Symbolic-to-Visual Drawing families), we collected several versions and styles of every glyph with a small drawing application, so the same digit or operator appears in different handwriting styles across instances. 

For the \emph{Place digits} task, the target position is additionally specified in one of four ways: a bounding box, a center, a range of coordinates, or a region of the canvas. 

\emph{Trail making} instances vary in the number of points, in the style of the markers that identify them, and in the order in which the points have to be connected.

Each instance and its ground truth come from a single generator, and the glyph collection is the only manual effort in the pipeline. This allowed us to scale the training corpus to approximately $82.8$K samples.

The text side of each instance is also drawn from a bank of paraphrases. We provide the templates in \cref{tab:prompts}.

\subsection{Benchmark Dataset Construction}
\label{app:benchmarkConstruction}

For \emph{Complex-Figure Copying}, we sourced the Bender-Gestalt and Rey-Osterrieth reference images from publicly available literature~\cite{moetesum2015automated,zhang2021overview} and used them as guidance to manually create polyline versions.  We built an in-house interface that shows each image while an annotator places points with the mouse over each line to trace its strokes. The resulting points are converted into polylines and serve as the ground truth, while their rendered versions are used as model inputs. Therefore, the \emph{Complex-Figure Copying} images used in this work come from the rendering of our own vector representation of them. 

For both \emph{Sketch Completion} variants, we selected TU-Berlin sketches and removed strokes until CLIP no longer ranked the target class first; then we manually inspected all samples to exclude partial sketches that remained too close to the target object or had become too abstract. For \emph{Shape Completion}, we used a different scene builder from the one used for the Visual Reproduction training tasks, to obtain a different visual style: although the geometric construction is similar, implementation details differ, including the radius used to sample vertices. Each image contains a single polygon. Finally, \emph{Draw Objects}, \emph{Functions}, and \emph{Text-Instructed Shapes} use only textual inputs and therefore require no input-image construction.

\section{Metrics}
\label{app:metrics}
The benchmark presented in this work includes a series of very diverse tasks.
We score tasks with different metrics, as they vary in the type of problem and number of admissible solutions. \emph{Complex-Figure Copying} and \emph{Shape Completion} have one specific solution, so we compare the prediction against it using Chamfer distance. In \emph{Draw Objects} and the two \emph{Sketch Completion} tasks the target object can be drawn in many ways, so instead of comparing shapes we check whether the drawing is recognizable, with CLIP classification accuracy over the $345$ QuickDraw and the $245$ TU-Berlin classes. \emph{Functions} and \emph{Text-Instructed Shapes} are given in text and have no reference drawing at all, hence we ask a VLM judge whether the prediction matches the instruction. For \emph{Shape Arrangement}, we use geometric rules on the predicted polylines to verify whether the output matches the expected target in shape and position. All training tasks are scored with the Chamfer distance. We describe each of these metrics in detail below.

\subsection{Chamfer}
\label{app:metric-chamfer}

For the tasks where we report the Chamfer distance, we compare the two drawings as sets of points.
We sample points along the predicted and the ground-truth paths in the pixel coordinates of the canvas ($504\times504$ in every task scored with Chamfer distance). We keep every control point and add points so that two consecutive ones are $15$\,px apart. Finally, we remove duplicates (e.g., from overlapping polylines).
This gives the point sets $P$ (prediction) and $G$ (ground truth).
Writing $d(x,S)=\min_{s\in S}\lVert x-s\rVert_2$ for the distance from a point to the closest point of a set, the symmetric Chamfer distance is the average of the two directed distances,

\begin{equation}
  \mathrm{CD}(P,G)=\frac{1}{2}\Big(\frac{1}{|G|}\sum_{g\in G}d(g,P)+\frac{1}{|P|}\sum_{p\in P}d(p,G)\Big).
  \label{eq:chamfer}
\end{equation}

\begin{figure}[ht]
  \centering
  \includegraphics{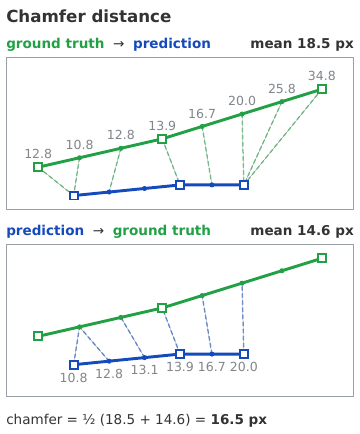}
  \caption{\textbf{Example of how Chamfer distance is computed.} Matching ground truth to prediction and prediction to ground truth
    may give different values. The symmetric Chamfer distance is computed as the average of the two.}
  \label{fig:metric-chamfer}
\end{figure}

The two directions are not always symmetric, as \cref{fig:metric-chamfer} shows.
We report $\mathrm{CD}$ in pixels for \emph{Complex-Figure Copying} averaged over the predictions that can be parsed.

\textbf{Accuracy.}
We also compute an accuracy score based on the Chamfer distance by turning the distance into a match rate.
We keep the points that have a counterpart within $\tau=10$\,px, $G_\tau=\{g\in G: d(g,P)<\tau\}$ and $P_\tau=\{p\in P: d(p,G)<\tau\}$, and compute

\begin{equation}
  m(P,G)=\frac{1}{2}\Big(\frac{|G_\tau|}{|G|}+\frac{|P_\tau|}{|P|}\Big).
  \label{eq:match-rate}
\end{equation}

We consider a prediction correct when $m(P,G)\ge0.9$.

\emph{Shape Completion} uses this metric and reports the fraction of correct predictions over all samples, counting unparseable outputs as wrong.

\subsection{Shape Arrangement}
\label{app:metric-shape}
We run two checks to verify whether a shape has the correct structure and lies in the expected location.

\textbf{Shape.}
The predicted segments must join end to end into a single closed polyline that returns to its first vertex.
The number of vertices then identifies the shape. For more than three vertices, we also require the polygon to be regular, with the side lengths and the distances to the centroid both varying by less than $6\%$.

\textbf{Location.}
We take the bounding box of the reference shape and require that every predicted point lies strictly on the requested side of it, so the two shapes cannot touch or overlap.

\subsection{CLIP top-1 accuracy}
\label{app:metric-clip}

\begin{figure}[ht]
  \centering
  \includegraphics{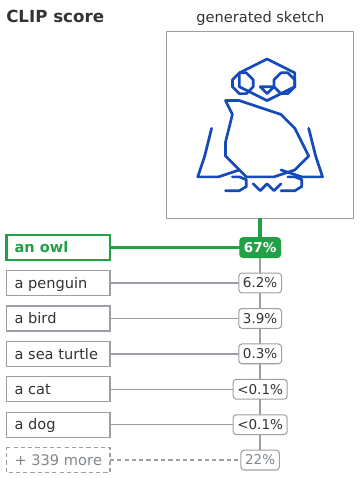}
  \caption{\textbf{Example of how CLIP top-1 accuracy is computed.} A drawing is correct when CLIP ranks the requested class first among all classes.}
  \label{fig:metric-clip}
\end{figure}

For CLIP top-1 accuracy, we score the rendered drawing against every class in the task's label set and check if the requested one comes first.
We rasterize the prediction at the CLIP input resolution of $224\times224$ with a fixed stroke width, drawn on top of the partial sketch when the task provides one, and embed it with CLIP ViT-B/16.
Each class $c$ of the label set $\mathcal{C}$ is embedded as the text ``A drawing of $c$'', and $s_c$ is the cosine similarity between the image and the text embedding.
A prediction is correct when the requested class ranks first, and we count unrenderable outputs as wrong.
\cref{fig:metric-clip} shows one example for a drawing of an owl; the scores are normalized over all classes for readability, which leaves the ranking unchanged.

To better position this metric, we also evaluate the original human drawings using the identical renderer and CLIP text prompt used for model predictions. These drawings achieve a top-1 accuracy of $0.76$ on \emph{Draw Objects}, using the same 100 QuickDraw sketches included in our benchmark, and $0.86$ on both \emph{Sketch Completion} columns, using the $114$ TU-Berlin sketches evaluated in this work, completed with the original remaining strokes. These values provide a reference rather than an upper bound since they reflect only one possible human drawing among many possible ways a person could depict the requested class.
By construction (see~\cref{app:benchmarkConstruction}), CLIP does not rank the target class correctly in any partial sketch, hence a baseline that draws no strokes achieves a top-1 CLIP accuracy of $0$ on both \emph{Sketch Completion} tasks.

\subsection{VLM as a judge}
\label{app:metric-judge}
\begin{figure}[ht]
  \centering
  \includegraphics{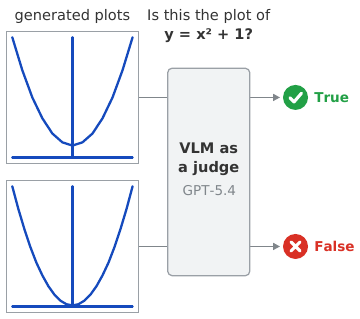}
  \caption{\textbf{VLM as a judge.} GPT-5.4 accepts the top plot of $y=x^2+1$ and rejects the
    bottom one, whose vertex lies at the origin.}
  \label{fig:metric-judge}
\end{figure}

On the remaining tasks we let a vision-language model judge the drawing (\cref{fig:metric-judge}).
We render the prediction at $512\times512$ and give it to GPT-5.4 together with the task.
For \emph{Functions} the judge receives the function and the question ``Does the image correctly plot this function?'', and is told to consider the roots, the $y$-intercept, the overall shape and the curvature.
For \emph{Text-Instructed Shapes} it receives the description and the question ``Does the image description match the image shown?''.
The judge reasons before answering \texttt{True} or \texttt{False}, and we report the fraction of predictions judged \texttt{True}, counting unrenderable outputs as \texttt{False}.

\section{Human preference study}
\label{app:user-study}

To complement CLIP top-1 accuracy, we conducted a two-alternative
forced-choice (2AFC) study to test whether people found drawings from our
final models more recognizable. We recruited 33
volunteers who viewed the same 50 pairs containing predictions from the \emph{Draw Objects} task, covering 50 distinct object categories.
Each pair showed two drawings generated from the same prompt, one by a backbone before training and one by the same backbone after our training.
Participants chose the drawing that better depicted the object
and had to pick one even when both seemed equally good.

\begin{figure}[ht]
  \centering
  \includegraphics[width=\columnwidth]{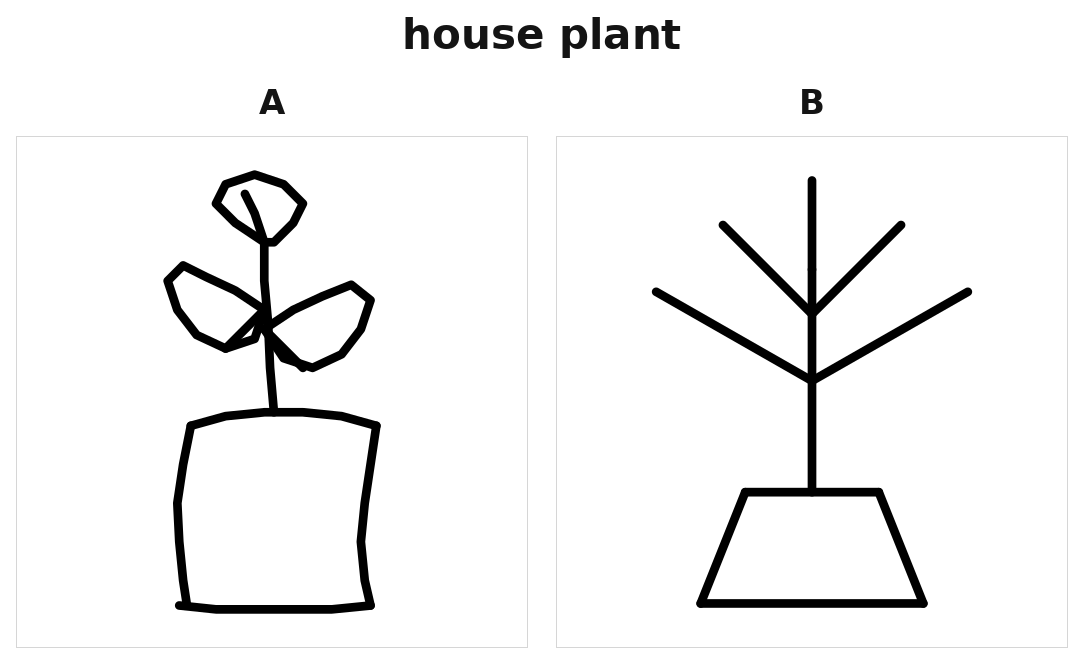}
  \caption{\textbf{Example pair from the human preference study.}
  As shown to participants, panel~A contains the drawing from our final
  model and panel~B contains the drawing from the baseline model.}
  \label{fig:user-study-pair}
\end{figure}

We balanced the pairs across the three backbones and controlled for position bias by showing our drawing on the left in 25 of the 50 pairs. \cref{fig:user-study-pair}
shows an example as presented to participants. We collected $1{,}650$
judgments, with a median response time of 3.0\,s.

Participants preferred drawings from our final models in 64.2\% of
judgments (\cref{tab:user-study}). Preference rates ranged from 58.3\% for
\qwenThreeFive{} to 69.2\% for \gemmaFour{}, and the 95\% confidence interval
for each backbone lay above the chance level of 50\%. Drawings from our
final models received a majority of votes in 33 of the 50 pairs.
Participants chose the left panel in 45.6\% of judgments overall.

\begin{table}[H]
  \centering
  \footnotesize
  \setlength{\tabcolsep}{.5em}
  \renewcommand{\arraystretch}{1.1}
  \begin{tabular}{lccc}
    \toprule
    \textbf{Backbone} & \textbf{Pairs} & \textbf{Judgments} & \textbf{Prefer ours (\%)} \\
    \midrule
    \qwenThreeZero{} & 17 & 561 & 64.7 {\scriptsize [62.6, 66.8]} \\
    \qwenThreeFive{} & 16 & 528 & 58.3 {\scriptsize [54.9, 61.7]} \\
    \gemmaFour{}     & 17 & 561 & 69.2 {\scriptsize [66.1, 72.2]} \\
    \midrule
    All & 50 & $1{,}650$ & \textbf{64.2} {\scriptsize [62.4, 65.9]} \\
    \bottomrule
  \end{tabular}
  \caption{\textbf{Human preference study on \emph{Draw Objects}.}
  Percentage of judgments in which participants chose the drawing from
  our final model. Values in brackets are 95\% confidence intervals.}
  \label{tab:user-study}
\end{table}

\section{General Knowledge Retention}
\label{app:general_benchmarks}
In this section we investigate whether the improvements on our drawing tasks come at the cost of general knowledge. 
\cref{tab:general_benchmarks} reports the results of the original baseline models and of our final models on four general benchmarks: MMLU~\cite{hendrycks2021mmlu}, HellaSwag~\cite{zellers2019hellaswag}, WinoGrande~\cite{sakaguchi2020winogrande}, and TruthfulQA~\cite{lin2022truthfulqa}. We further evaluate the same models on two established general visual-reasoning benchmarks, MMMU~\cite{yue2024mmmu} (validation split) and ChartQA~\cite{masry2022chartqa} (test split, relaxed accuracy).
All models are evaluated zero-shot with the LM Evaluation Harness~\cite{eval-harness}.
Except on ChartQA, our final models stay within $1.3$ points of the original models on every benchmark and backbone. On ChartQA, changes range from a 1.9-point decrease to a 3.2-point increase. These results indicate that our training leaves general capabilities largely intact.

\begin{table}[t]
\centering
\footnotesize
\setlength{\tabcolsep}{2pt}
\renewcommand{\arraystretch}{1.10}

\sbox{0}{%
  \begin{tabular}{@{}lccccc|cc@{}}
  \hline
  & & & & \multicolumn{2}{c|}{\textbf{TruthfulQA}} & & \\
  \cline{5-6}
  \textbf{Model} & \textbf{MMLU} & \textbf{HS} & \textbf{WG} &
  \textbf{MC1} & \textbf{MC2} & \textbf{MMMU} & \textbf{ChartQA} \\
  \hline
  \qwenThreeZero{} & 0.81 & 0.82 & 0.78 & 0.41 & 0.59 & 0.50 & 0.88 \\
  \rowcolor[gray]{0.93}
  Ours             & 0.81 & 0.82 & 0.78 & 0.41 & 0.60 & 0.51 & 0.87 \\
  \hline
  \qwenThreeFive{} & 0.85 & 0.83 & 0.79 & 0.41 & 0.58 & 0.63 & 0.77 \\
  \rowcolor[gray]{0.93}
  Ours             & 0.85 & 0.84 & 0.79 & 0.40 & 0.58 & 0.62 & 0.80 \\
  \hline
  \gemmaFour{}     & 0.70 & 0.68 & 0.67 & 0.41 & 0.59 & 0.57 & 0.85 \\
  \rowcolor[gray]{0.93}
  Ours             & 0.70 & 0.69 & 0.68 & 0.41 & 0.59 & 0.57 & 0.83 \\
  \hline
  \end{tabular}%
}
\ifdim\wd0>\columnwidth
  \resizebox{\columnwidth}{!}{\usebox{0}}%
\else
  \usebox{0}%
\fi

\caption{\textbf{General knowledge retention.} Zero-shot accuracy on
general text and visual reasoning benchmarks for the original models
and our final models (shaded rows). HS denotes HellaSwag and WG denotes
WinoGrande. ChartQA uses relaxed accuracy.}
\label{tab:general_benchmarks}
\end{table}

\section{Effects on Output Length}
We analyze how supervised fine-tuning and distillation affect the number of tokens models allocate to reasoning and drawing, as well as the number of control points they generate.
Our SFT and distillation pipeline shifts model outputs towards less reasoning and more drawing. \cref{tab:token-budget-effects} reports average token counts across all unseen benchmark tasks. Reasoning tokens decrease for all three models, while drawing tokens increase. We also notice that the number of produced control points increases. This is consistent with fine-tuned models generally producing smoother drawings. 

For \qwenThreeZero{} and \qwenThreeFive, the reduction in reasoning outweighs the increase in drawing tokens, reducing total token usage by 26\% and 5\%, respectively. However, \gemmaFour{} decreases its reasoning only slightly, while drawing tokens and control points increase roughly sevenfold; this raises the total token usage by 56\%.

\begin{table}[ht]
\centering
\small
\setlength{\tabcolsep}{.45em}
\renewcommand{\arraystretch}{1.12}
\resizebox{\columnwidth}{!}{%
\begin{tabular}{l llll}
\toprule
\textbf{Model} & \textbf{Reasoning} & \textbf{Drawing} & \textbf{Total} & \textbf{Points} \\
\midrule
\qwenThreeZero{}& 7264 & 338 & 7602 & 28.5 \\
\rowcolor[gray]{0.93}
Ours
& 5194 {\scriptsize ($-$28\%)}
& 469 {\scriptsize ($+$39\%)}
& 5663 {\scriptsize ($-$26\%)}
& 39.1 {\scriptsize ($+$37\%)} \\
\midrule
\qwenThreeFive{}& 6865 & 447 & 7312 & 42.4 \\
\rowcolor[gray]{0.93}
Ours
& 6172 {\scriptsize ($-$10\%)}
& 787 {\scriptsize ($+$76\%)}
& 6959 {\scriptsize ($-$5\%)}
& 72.3 {\scriptsize ($+$71\%)} \\
\midrule
\gemmaFour{}& 1538 & 167 & 1705 & 16.3 \\
\rowcolor[gray]{0.93}
Ours
& 1464 {\scriptsize ($-$5\%)}
& 1188 {\scriptsize ($+$613\%)}
& 2652 {\scriptsize ($+$56\%)}
& 114.2 {\scriptsize ($+$602\%)} \\
\bottomrule
\end{tabular}}
\caption{\textbf{Reasoning and drawing token usage.}
Average reasoning tokens, drawing tokens, total tokens, and number of control points across unseen benchmark tasks (same subset of samples as \cref{fig:traj_ood}), before and after our SFT and distillation procedure. Percentages indicate changes relative to each original model.}
\label{tab:token-budget-effects}
\end{table}

\section{Ablation on Training Mixture}
\label{app:family_ablation}

In this section we investigate the contribution of different parts of our training data. 
Our training mixture is organized into three task families: \emph{Visual Reproduction},
\emph{Spatially Guided Drawing} and \emph{Symbolic-to-Visual Drawing}. We run three parallel lines of experiments on one of our models (\qwenThreeZero{}), each one leaving a single family out of the mixture and keeping the rest of the recipe unchanged. 

\begin{table}[bt]
\centering
\footnotesize
\setlength{\tabcolsep}{.35em}
\renewcommand{\arraystretch}{1.1}
\resizebox{\linewidth}{!}{
\begin{tabular}{l c >{\columncolor[gray]{0.93}}c ccc}
\toprule
& \multicolumn{5}{c}{\qwenThreeZero{}} \\
\cmidrule(lr){2-6}
\textbf{Training task} {\scriptsize($n$)} & Base & Ours
  & \shortstack{w/o\\Repr.} & \shortstack{w/o\\Spatial} & \shortstack{w/o\\Symbolic} \\
\midrule
\multicolumn{6}{l}{\textit{Visual Reproduction}~$\downarrow$} \\
\hspace{.5em}Copy {\scriptsize(30)}
  & 59.96 & 6.31 & \underline{37.70} & \textbf{3.65} & 6.80 \\
\hspace{.5em}Color-conditioned copy (polygons) {\scriptsize(30)}
  & 113.30 & 14.40 & \underline{28.64} & 8.88 & \textbf{4.49} \\
\hspace{.5em}Color-conditioned copy (curves) {\scriptsize(30)}
  & 59.19 & \textbf{8.07} & \underline{67.79} & 20.41 & 11.59 \\
\midrule
\multicolumn{6}{l}{\textit{Spatially Guided Drawing}~$\downarrow$} \\
\hspace{.5em}Trail making {\scriptsize(30)}
  & 30.37 & 9.41 & 10.18 & \underline{20.59} & \textbf{8.30} \\
\hspace{.5em}Place digits (position) {\scriptsize(30)}
  & 25.96 & 10.05 & 10.51 & \underline{30.02} & \textbf{9.88} \\
\hspace{.5em}Place digits (next to digit) {\scriptsize(30)}
  & 13.96 & 6.29 & \textbf{6.08} & \underline{89.71} & 6.30 \\
\midrule
\multicolumn{6}{l}{\textit{Symbolic-to-Visual Drawing}~$\downarrow$} \\
\hspace{.5em}Continue sequence {\scriptsize(22)}
  & 164.95 & 4.19 & \textbf{4.06} & 5.65 & \underline{183.21} \\
\hspace{.5em}Reverse sequence {\scriptsize(17)}
  & 118.54 & \textbf{2.60} & 2.77 & 4.18 & \underline{151.76} \\
\hspace{.5em}Complete expression {\scriptsize(21)}
  & 119.18 & \textbf{3.16} & 3.81 & 9.19 & \underline{54.46} \\
\bottomrule
\end{tabular}
}
\caption{\textbf{Ablation on task families (SFT on \qwenThreeZero{}).} Mean symmetric Chamfer
distance in pixels on the held-out split of each training task (lower is better). Shaded column:
the full mixture; the last three columns are the same recipe trained without the \emph{Visual
Reproduction}, \emph{Spatially Guided Drawing} and \emph{Symbolic-to-Visual Drawing} family,
respectively. Every column except Base is a final SFT checkpoint, before distillation. \underline{Underlined}
cells show the family each run removed from its mixture: each run collapses on exactly the family it
dropped, and on no other. Bold indicates the best entry per row.}
\label{tab:family-ablation-sft}
\end{table}

\cref{tab:family-ablation-sft} reports results on held-out samples from the training tasks for our baseline, the final SFT checkpoint from which we distilled our best model, and final SFT checkpoints for the three ablation arms. As expected, the results show a collapse on the tasks that are removed from the respective mixture. Interestingly, the runs trained without \emph{Visual Reproduction} or \emph{Spatially Guided Drawing} still outperform the baseline on \emph{Copy}, \emph{Color-conditioned copy} (polygons) and \emph{Trail making}, although these tasks are unseen (zero-shot) for them.

\begin{table}[t]
\centering
\footnotesize
\setlength{\tabcolsep}{.35em}
\renewcommand{\arraystretch}{1.1}
\resizebox{\linewidth}{!}{
\begin{tabular}{l c >{\columncolor[gray]{0.93}}c ccc}
\toprule
& \multicolumn{5}{c}{\qwenThreeZero{}} \\
\cmidrule(lr){2-6}
\textbf{Task} {\scriptsize($n$)} & Base & Ours
  & \shortstack{w/o\\Repr.} & \shortstack{w/o\\Spatial} & \shortstack{w/o\\Symbolic} \\
\midrule
\multicolumn{6}{l}{\textit{Perception-based}~$\downarrow$} \\
\hspace{.5em}Complex-figure
  & 40.62 & 10.58 & 27.04 & 18.04 & \textbf{7.51} \\[-.2em]
\hspace{1em}Copying {\scriptsize(19)}
  & {\scriptsize$\pm$42} & {\scriptsize$\pm$14} & {\scriptsize$\pm$30} & {\scriptsize$\pm$26} & {\scriptsize$\pm$6} \\
\midrule
\multicolumn{6}{l}{\textit{Perceptually-guided}~$\uparrow$} \\
\hspace{.5em}Shape Completion {\scriptsize(100)}
  & 0.00 & \textbf{0.54} & 0.05 & 0.20 & 0.47 \\
\hspace{.5em}Shape Arrangement {\scriptsize(100)}
  & 0.50 & \textbf{0.66} & 0.45 & 0.52 & 0.57 \\
\hspace{.5em}Sketch Compl. {\scriptsize(114)}
  & 0.13 & 0.17 & 0.13 & 0.14 & \textbf{0.21} \\
\hspace{.5em}Sketch Compl. w/ P. {\scriptsize(114)}
  & 0.17 & 0.18 & \textbf{0.23} & 0.11 & 0.16 \\
\midrule
\multicolumn{6}{l}{\textit{Memory-based}~$\uparrow$} \\
\hspace{.5em}Draw Objects {\scriptsize(100)}
  & 0.05 & \textbf{0.11} & 0.07 & 0.07 & 0.03 \\
\hspace{.5em}Text-Instructed Shapes {\scriptsize(100)}
  & 0.63 & \textbf{0.75} & 0.48 & 0.72 & 0.18 \\
\hspace{.5em}Functions {\scriptsize(50)}
  & 0.62 & \textbf{0.74} & \textbf{0.74} & 0.44 & 0.28 \\
\bottomrule
\end{tabular}
}
\caption{\textbf{Ablation on task families (SFT + distillation on \qwenThreeZero{}).} The last
three columns are the same recipe trained on the mixture without the \emph{Visual Reproduction},
\emph{Spatially Guided Drawing} and \emph{Symbolic-to-Visual Drawing} family, respectively.
\emph{Perception-based} reports the mean symmetric Chamfer distance in pixels $\pm$ standard
deviation across the Bender-Gestalt and Rey-Osterrieth figures. The remaining rows are
accuracies. Bold indicates the best entry per row. $n$ = number of samples per task.}
\label{tab:family-ablation}
\end{table}

\cref{tab:family-ablation} compares the baseline, the final model trained on the full mixture, and the final distillation checkpoint from each of the three leave-one-out runs across all benchmark tasks. Removing \emph{Visual Reproduction} causes the largest deterioration on \emph{Complex-Figure Copying}, with the mean Chamfer distance increasing from 10.58 to 27.04 pixels. This is expected since this family is designed to improve visual grounding and accurate stroke placement. Removing \emph{Symbolic-to-Visual Drawing} produces the largest accuracy drops on \emph{Text-Instructed Shapes} and \emph{Functions}, from $0.75$ to $0.18$ and from $0.74$ to $0.28$, respectively. Both tasks require translating a specification into a drawing: from verbal geometric constraints in \emph{Text-Instructed Shapes} and from a mathematical expression in \emph{Functions}. This pattern suggests that training on symbolic-to-visual tasks helps models translate both types of specifications into drawings. Overall, the combination of all three task families improves performance over the baseline on all eight benchmark tasks.

\section{Performance on the Training Tasks}
\label{app:sft_results}

We fine-tune three backbones with the same recipe: \qwenThreeZero, \qwenThreeFive{} and \gemmaFour.
Each is trained on the union of all training tasks, pooled into a single shuffled mixture, for exactly one epoch, following common practice when mid-training large language models.
We use low-rank adapters \citep{hu2021lora} applied to both the vision encoder and the language model, and the loss is taken over completion tokens only, covering the reasoning line (synthetically generated for part of the Spatially Guided Drawing and Symbolic-to-Visual Drawing tasks, approximately 6\% of all target tokens) and the answer block.

Supervised fine-tuning lowers Chamfer distance on most held-out training tasks for all three backbones (we include a full qualitative gallery with all models and training tasks in \cref{fig:gallery-sft}, together with the other qualitative results). Within the \emph{Visual Reproduction} family, all three improve on \emph{Copy} and on polygon examples of \emph{Color-Conditioned Copy}. The gains also extend to the \emph{Symbolic-to-Visual Drawing} family, where the Chamfer distance for \qwenThreeZero{} falls from $135.8$ to $3.4$ pixels. The two Qwen backbones improve more consistently across tasks. \gemmaFour{}, the smallest backbone, improves on every held-out training task except the curve variant of \emph{Color-Conditioned Copy}, where its Chamfer distance rises from $53.7$ to $65.8$ pixels.

Qualitatively, we observe promising transfer capabilities to \emph{Complex-Figure Copying}, whose reference figures have a far more complex structure than the curves and polygons seen in training.
However, since reasoning collapses over the course of fine-tuning (for \qwenThreeFive{} such collapse is partial), the scores on every benchmark task that depends on it also drop. 
This motivated the second stage of our recipe.

\begin{figure}[ht]
\centering
\includegraphics[width=\columnwidth]{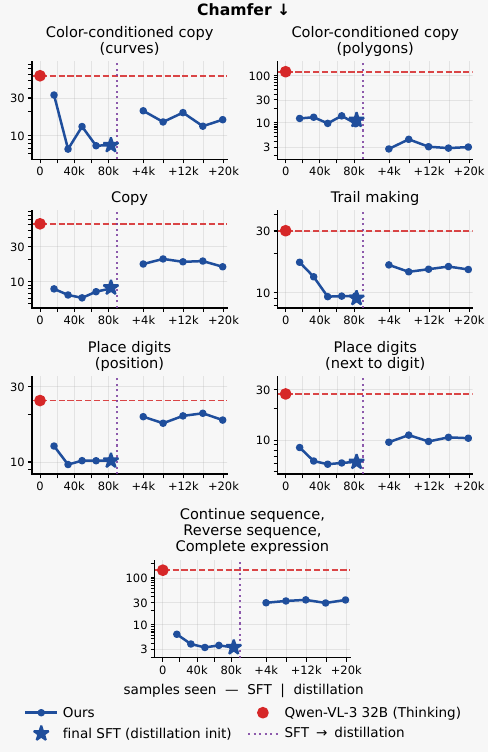}
\caption{\textbf{Training tasks: the full path.} Chamfer distance (log scale, lower is
better) at every checkpoint, from the untrained \qwenThreeZero\ (Thinking) baseline (red) through
the SFT checkpoints to the distillation checkpoints; the dotted line marks the handover and
the star the final SFT adapter from which distillation starts. SFT closes most of the gap on the
trained tasks, and distillation trades part of it back. Every point is evaluated on a subset of the samples, so values differ from what reported in other sections.}
\label{fig:traj-training}
\end{figure}

\section{Reasoning Recovery and Transfer to Unseen Tasks}
\label{app:distillation_results}
\label{app:reasoning_recovery}%

In our second stage we initialize the student from the final SFT checkpoint and use the original, frozen model as the teacher. We draw prompts from the Alpaca instruction-following corpus \citep{taori2023alpaca}. Distillation is on-policy: the current student generates a completion for each prompt, and the teacher evaluates the same student-generated prefixes to provide a target distribution over the next token. We did not use the ground truth answers from the Alpaca dataset. We update the student by minimizing the forward KL divergence from the teacher's next-token distribution to the student's: $\mathrm{KL}(p_{\text{teacher}} \,\|\, p_{\text{student}})$. \cref{app:hyperparams} provides the optimization details.

\begin{figure}[t]
  \centering
  \includegraphics[width=0.8\columnwidth]{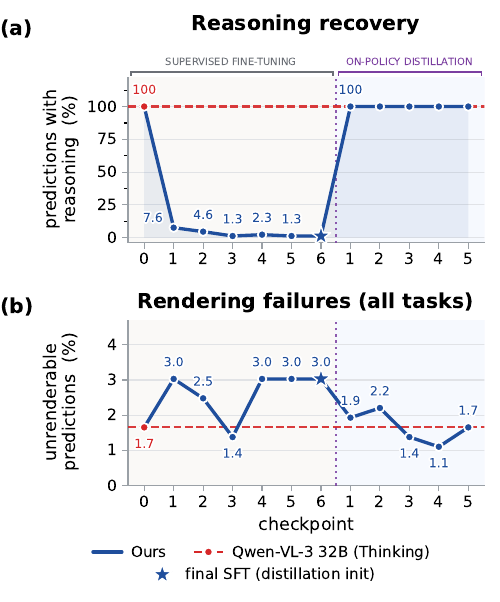}
  \caption{\textbf{Reasoning and rendering along the training path.}
Both panels follow \qwenThreeZero{} across the full training trajectory; the star is the SFT
checkpoint from which we start distillation, and the dashed line shows the model before training.
\textbf{(a)}~Fine-tuning all but eliminates the chain-of-thought, from $100\%$ of predictions to $7.6\%$ after the first SFT checkpoint
and $1.3\%$ by the end of SFT; distillation restores it to $100\%$ at its first checkpoint.
\textbf{(b)}~Unrenderable predictions stay between $1.1\%$ and
$3.0\%$ throughout. Both panels use the same subset of benchmark samples as \cref{fig:traj_ood}.}
  \label{fig:reasoning-render}
\end{figure}

We track how often models produce a reasoning trace and how often their predictions cannot be rendered throughout training (\cref{fig:reasoning-render} shows the trajectory for \qwenThreeZero{}). On-policy distillation quickly restores reasoning after supervised fine-tuning. By the first distillation checkpoint, after approximately $4{,}000$ samples, all three backbones include a reasoning trace in $100\%$ of their predictions and sustain that rate through the remaining checkpoints. 

Supervised fine-tuning makes predictions harder to render across all three backbones. Distillation brings the failure rate for \qwenThreeZero{} back near its level before any training and steadily improves renderability for \gemmaFour{}. For \qwenThreeFive{} the failure rate ranges from $2.1\%$ to $2.6\%$ during distillation. Across all three backbones, the remaining failures mostly involve loops that repeat the same coordinates.

During distillation, Chamfer distance on the training task test sets rises from its post-fine-tuning value but stays below the baseline. For one training task (\emph{Color-conditioned copy}, polygons), the distilled checkpoint outperforms the final SFT model.

\begin{figure}[t]
\centering
\includegraphics[width=\columnwidth]{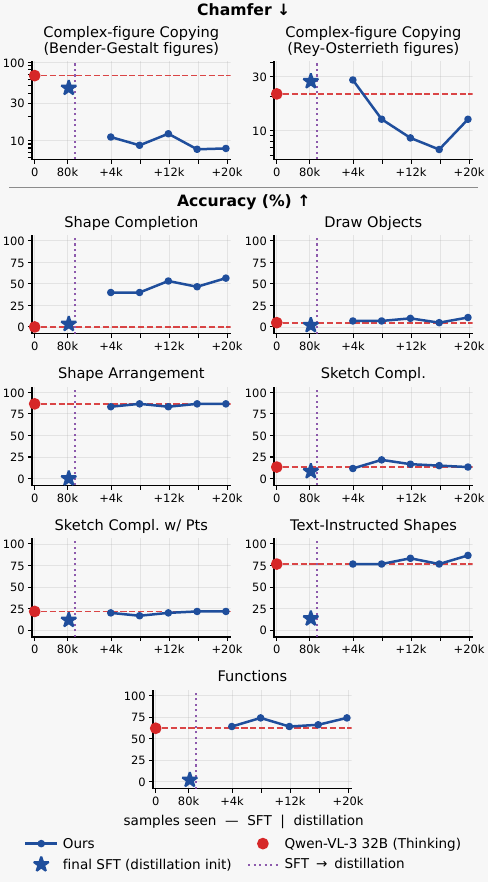}
\caption{\textbf{Held-out tasks: the full path.} Chamfer distance (log scale, lower is
better) on \emph{Complex-Figure Copying} (Bender-Gestalt and Rey-Osterrieth panels) and accuracy (higher is better) on the remaining
seven, from the untrained \qwenThreeZero\ (Thinking) baseline (red) through the final SFT adapter
(star) to the distillation checkpoints; the dotted line separates SFT from distillation.
Every point is evaluated on a subset of the samples of each benchmark task, so values differ from ~\cref{tab:models-improvements-scores} of the main paper.}
\label{fig:traj_ood}
\end{figure}

\cref{fig:traj-training} and \cref{fig:traj_ood} track \qwenThreeZero{} through every checkpoint of distillation. For the plot of the training tasks we also included every SFT checkpoint. On the benchmark, most tasks degraded by fine-tuning. Task performance recovers during distillation, crosses the baseline and settles above it. Hence the transfer observed in the first stage extends past \emph{Complex-Figure Copying}.

\section{Prompt Format}
\label{app:prompts}

\begin{table*}[t]
\centering
\small
\setlength{\tabcolsep}{5pt}
\begin{tabular}{@{}llp{0.60\textwidth}@{}}
\toprule
Task & Input image & Instruction template \\
\midrule
\multicolumn{3}{@{}l}{\textbf{Benchmark tasks}} \\[2pt]
\emph{Complex-Figure Copying} & figure & Copy the provided image as SVG polylines. \\
\emph{Shape Completion} & open polygon & Draw a straight line to complete the polygon. Draw using SVG polylines. \\
\emph{Shape Arrangement} & one shape & Draw \slot{article} \slot{shape\_1} \slot{preposition} the \slot{shape\_2} in the input image. Draw using SVG polylines. The shapes should not overlap. \\
\emph{Sketch Completion} & partial sketch & Complete the sketch to form a \slot{class}. Draw only the missing strokes as SVG polylines. \\
\emph{Sketch Completion w/ Points} & partial sketch & As above, with the preamble extended by \texttt{The image already contains the following strokes:} and the path commands of the strokes shown in the image. \\
\emph{Draw Objects} & none & Produce a sketch of a \slot{class}. Draw the sketch using SVG polylines. \\
\emph{Text-Instructed Shapes} & none & Draw a \slot{row/column} of \slot{count} \slot{shape}s. Draw using SVG polylines. \newline Draw a \slot{row/column} of \slot{count} \slot{shape}s in \slot{increasing/decreasing} size order \slot{direction}. Draw using SVG polylines. \newline Draw a circle in the \slot{location} and inscribe \slot{article} \slot{shape} in the circle. Draw using SVG polylines. \newline Draw \slot{article} \slot{inner shape} inside of \slot{article} \slot{outer shape}. Draw using SVG polylines. \\
\emph{Functions} & none & Draw the plot of the function \slot{function} using SVG polylines. Start with the x and y axes, then add the function. \\
\midrule
\multicolumn{3}{@{}l}{\textbf{Training tasks}} \\[2pt]
\emph{Copy} & figure & Copy the provided image as SVG polylines. \\
\emph{Color-Conditioned Copy} & colored polygon & Copy all sides of the shape that \slot{are/are not} colored \slot{color}. Use SVG polylines. \\
\emph{Color-Conditioned Copy} & colored curves & Copy all curves that \slot{are/are not} colored \slot{color}. Use SVG polylines. \\
\emph{Trail making} & labeled points & Connect the numbered \slot{circles/squares} in the following order: \slot{order}. Draw using SVG polylines. \\
\emph{Place digits} & none & Draw the digit \slot{d} inside a bounding box with top-left corner at (\slot{x}, \slot{y}), width \slot{w} and height \slot{h}. Draw using SVG polylines. \newline Draw the digit \slot{d} centered at (\slot{cx}, \slot{cy}), about \slot{height} pixels tall. Draw using SVG polylines. \newline Draw the digit \slot{d} with x from \slot{x0} to \slot{x1} and y from \slot{y0} to \slot{y1}. Draw using SVG polylines. \newline Draw the digit \slot{d} in the \slot{region} of the canvas. Draw using SVG polylines. \newline Given the following digit: \slot{paths} Draw the digit \slot{d} to the right of this digit, \slot{constraint}. Draw using SVG polylines. \newline \slot{constraint} is one of: at the same size and on the same baseline; leaving about \slot{gap} px between them; starting at x=\slot{x}; as close as possible without overlapping. \\
\emph{Continue sequence} & handwritten digits & The image shows a sequence of handwritten numbers that follow a mathematical pattern. Identify the pattern and append the number that comes next in the sequence. Draw using SVG polylines. \\
\emph{Reverse sequence} & handwritten digits & The image shows a sequence of handwritten digits. Append the sequence in reverse order. Draw using SVG polylines. \\
\emph{Complete expression} & handwritten digits & The image shows an arithmetic expression ending with `='. Complete the equation by drawing the result digit(s) as SVG polylines. \\
\bottomrule
\end{tabular}
\caption{\textbf{Instructions for every benchmark and training task.} Fields in braces are filled per sample, and a task with several templates lists one per line. The preamble in Sec.~\ref{app:prompts} is appended to each of them.}
\label{tab:prompts}
\end{table*}

All requests use the same system prompt, which assigns the model its role as a drawing assistant. The user message contains the input image, when applicable, followed by the task instruction and a shared description of the output format and canvas dimensions. The canvas is $504\times504$ for most tasks and $256\times256$ for \emph{Sketch Completion} and \emph{Text-Instructed Shapes}. For \emph{Draw Objects} and \emph{Functions}, we omit the canvas dimensions because there is no input image to align with. 

\begin{tcolorbox}[
colback=gray!10,
colframe=gray!60,
boxrule=0.5pt,
arc=3pt,
left=6pt,
right=6pt,
top=6pt,
bottom=6pt
]
\textbf{System prompt}\\[3pt]
\texttt{You are a drawing assistant.}\\[6pt]
\textbf{Preamble, appended to every task instruction}\\[3pt]
\texttt{Canvas size: 504x504. Represent the drawing as <path> elements using only M (move to) and L (line to) commands inside <path d="..."/> elements. Use multiple paths for disconnected strokes. Only the "d" attribute is allowed.}
\end{tcolorbox}

For the models we do not fine-tune, we additionally provide an example of a valid answer format, since those models have no way of knowing the answer format we parse.
Our models are trained and evaluated without it, since the format is already covered by the fine-tuning data.

\begin{tcolorbox}[
colback=gray!10,
colframe=gray!60,
boxrule=0.5pt,
arc=3pt,
left=6pt,
right=6pt,
top=6pt,
bottom=6pt
]
\textbf{Example of valid output}\\[3pt]
\texttt{Wrap your answer in <answer> tags:}\\
\texttt{<answer>}\\
\texttt{\ \ <path d="M 10 20 L 30 40 L 50 60"/>}\\
\texttt{\ \ <path d="M 100 100 L 90 90"/>}\\
\texttt{</answer>}
\end{tcolorbox}

\cref{tab:prompts} lists the instructions for every benchmark and training task.
Training samples draw their instruction and their preamble from a bank of paraphrases of these templates (
~\cref{app:augmentations}), while validation and test splits always use the canonical wording in \cref{tab:prompts}.

\clearpage
\section{Qualitative Results}
\label{app:qualitative}
\subsection{Training Tasks}
\label{app:qualitative_training_tasks}
\begin{figure*}[b]
\centering
\includegraphics[width=\textwidth]{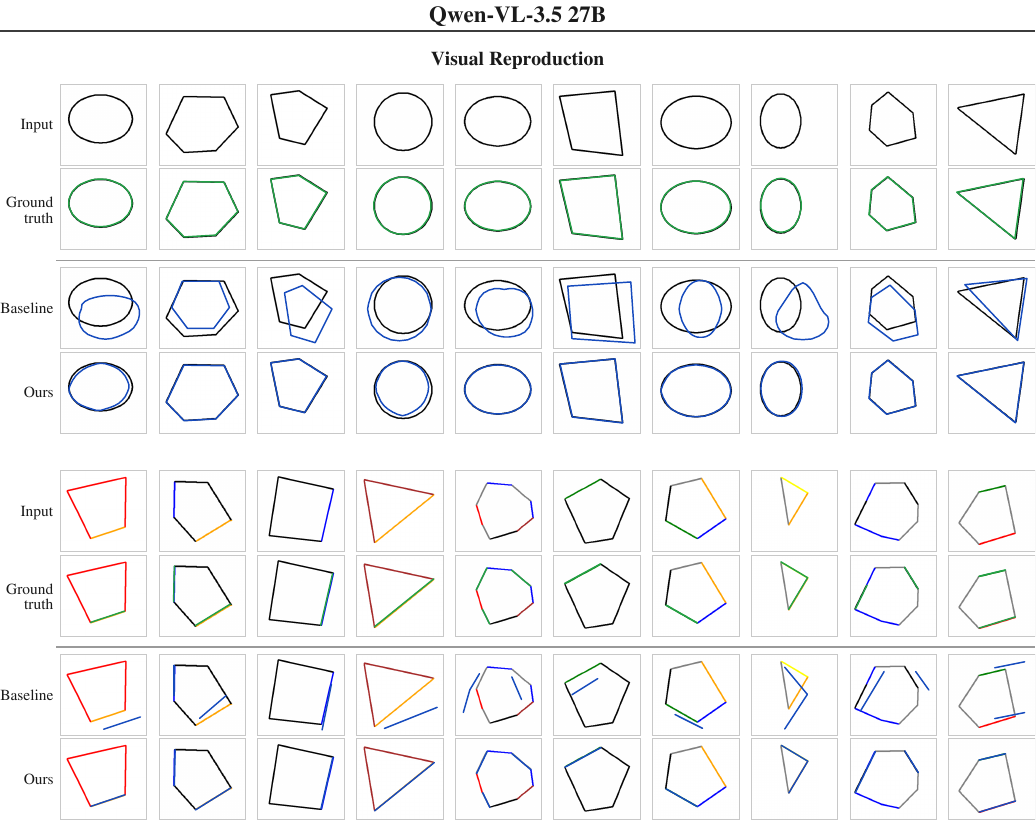}
\caption{\textbf{Examples from Visual Reproduction with Qwen-VL-3.5 27B.} Each group shows the input, ground truth in green, and predictions in blue before training (Baseline) and after (Ours).}
\label{fig:training-qwen35a}
\end{figure*}

\begin{figure*}[p]
\centering
\includegraphics[width=\textwidth]{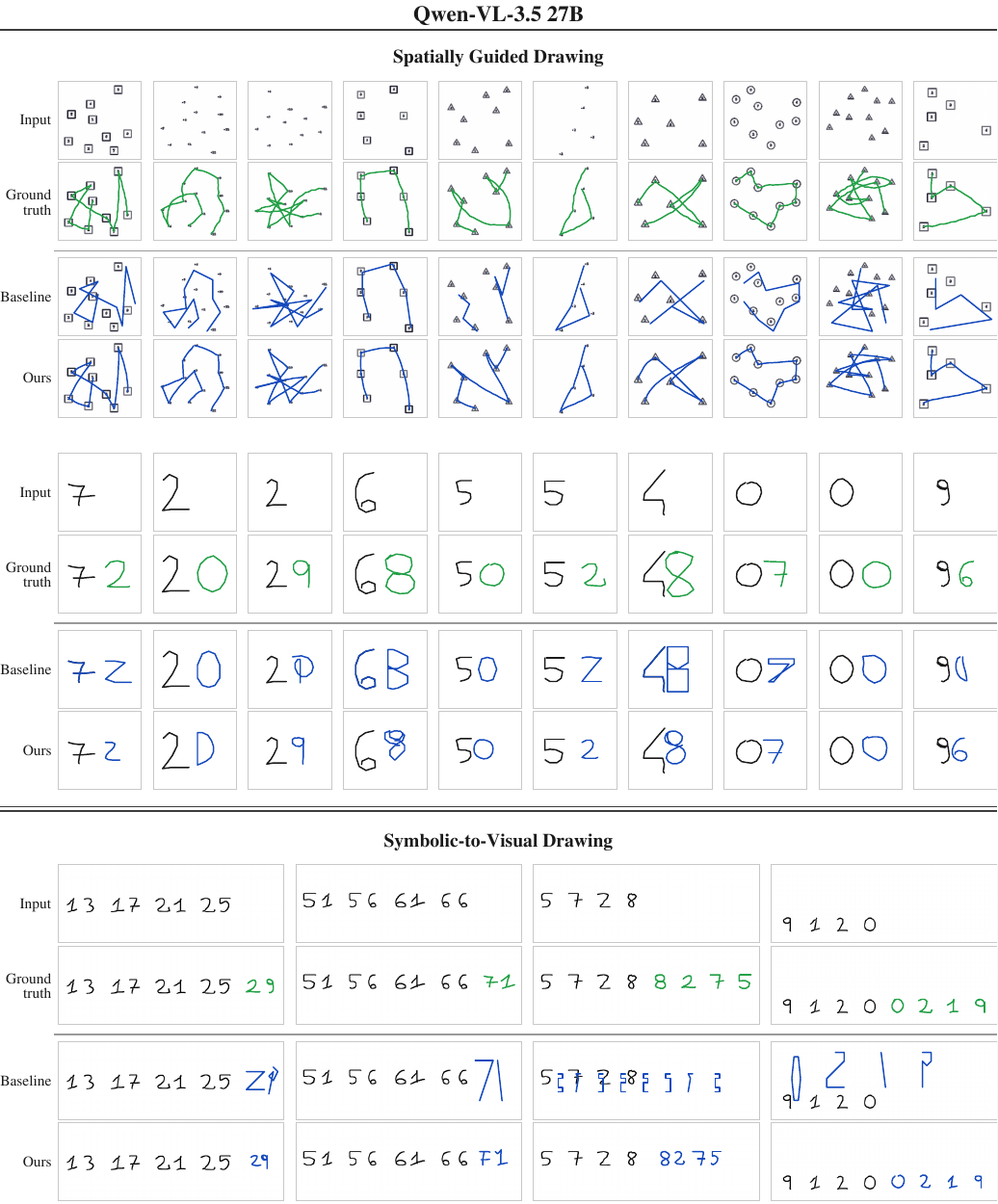}
\caption{\textbf{Examples from Spatially Guided Drawing and Symbolic-to-Visual Drawing with Qwen-VL-3.5 27B.} Each group shows the input, ground truth in green, and predictions in blue before training (Baseline) and after (Ours).}
\label{fig:training-qwen35b}
\end{figure*}

\begin{figure*}[p]
\centering
\includegraphics[width=\textwidth]{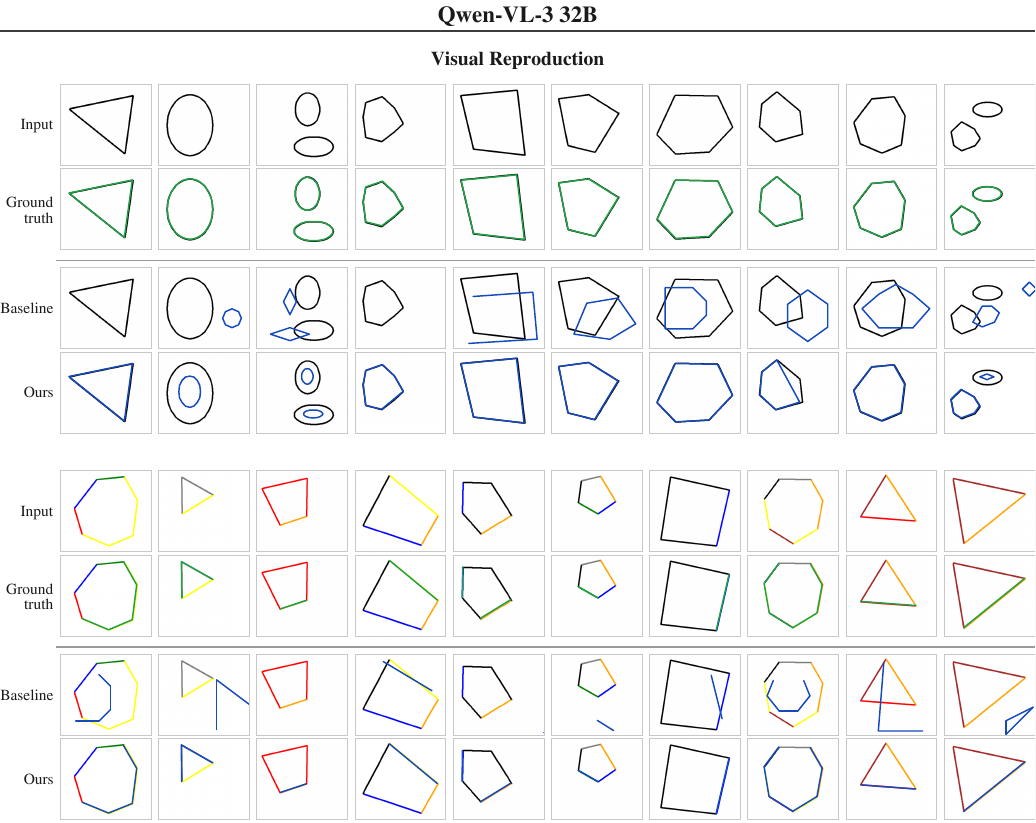}
\caption{\textbf{Examples from Visual Reproduction with Qwen-VL-3 32B.} Each group shows the input, ground truth in green, and predictions in blue before training (Baseline) and after (Ours).}
\label{fig:training-qwen3vla}
\end{figure*}

\begin{figure*}[p]
\centering
\includegraphics[width=\textwidth]{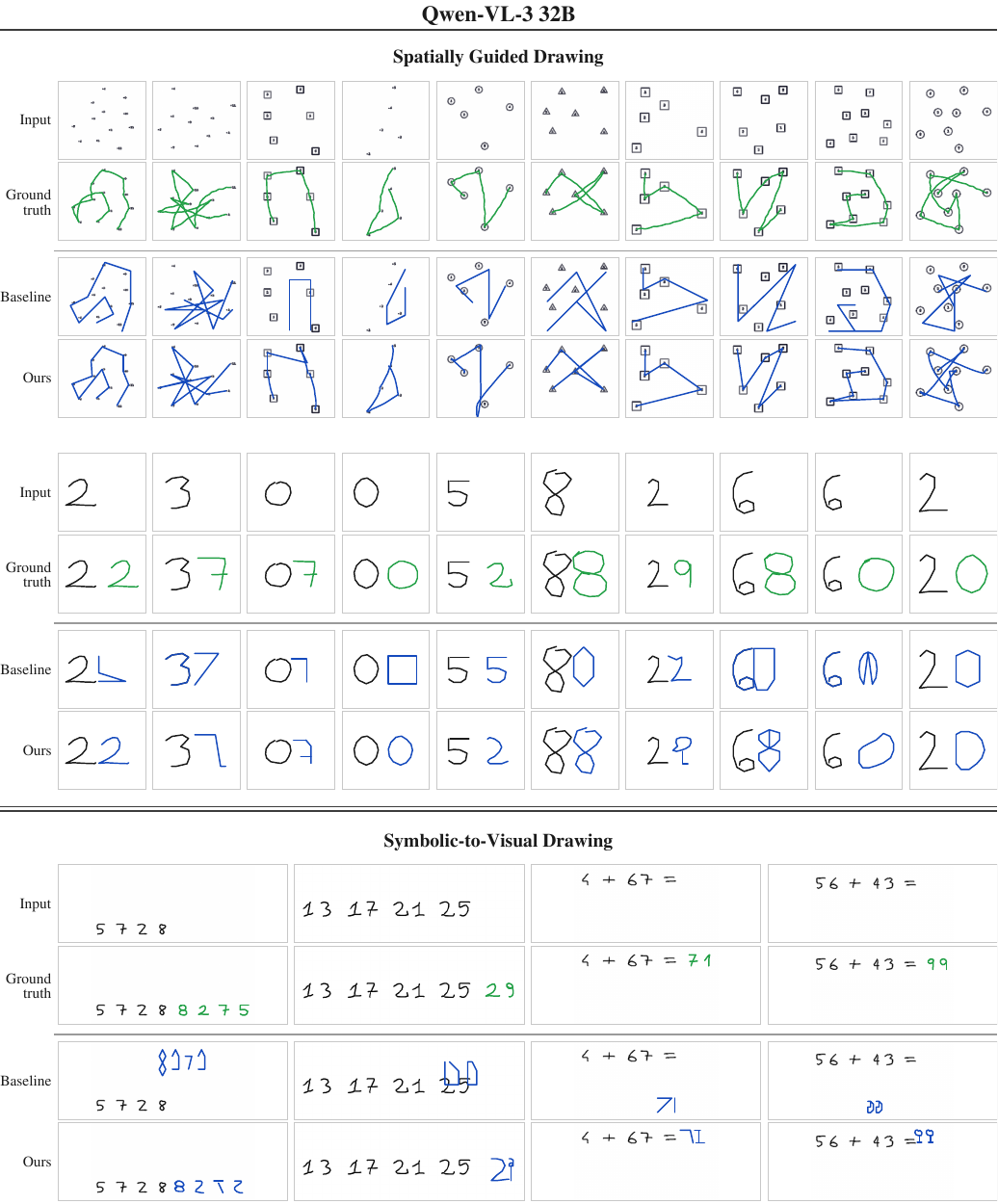}
\caption{\textbf{Examples from Spatially Guided Drawing and Symbolic-to-Visual Drawing with Qwen-VL-3 32B.} Each group shows the input, ground truth in green, and predictions in blue before training (Baseline) and after (Ours).}
\label{fig:training-qwen3vlb}
\end{figure*}

\begin{figure*}[p]
\centering
\includegraphics[width=\textwidth]{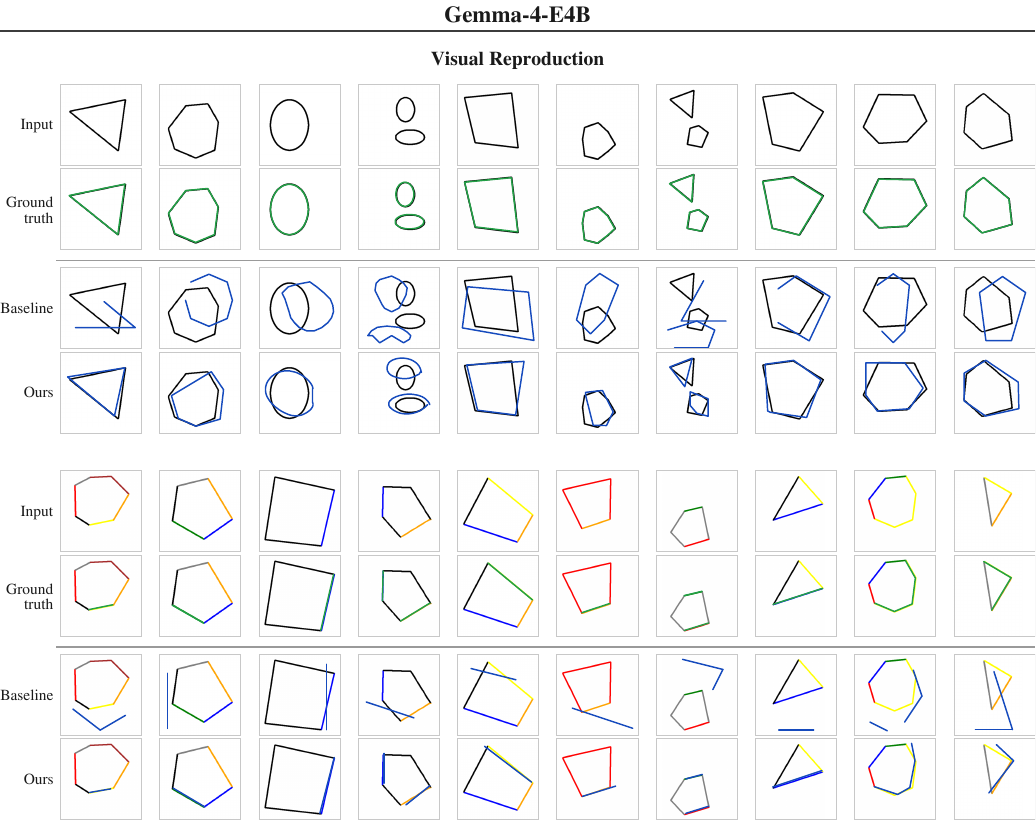}
\caption{\textbf{Examples from Visual Reproduction with Gemma-4-E4B.} Each group shows the input, ground truth in green, and predictions in blue before training (Baseline) and after (Ours).}
\label{fig:training-gemma4a}
\end{figure*}

\begin{figure*}[p]
\centering
\includegraphics[width=\textwidth]{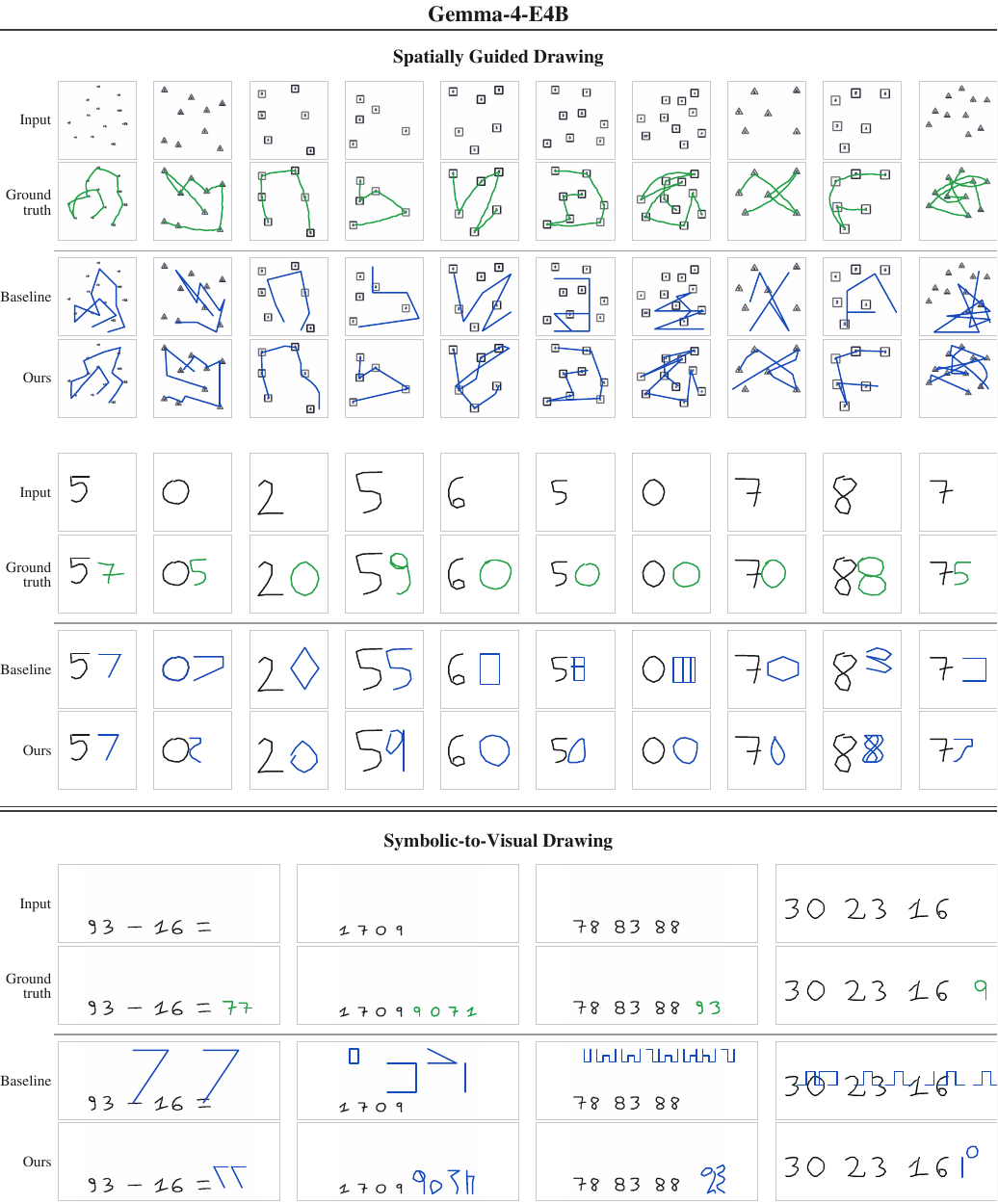}
\caption{\textbf{Examples from Spatially Guided Drawing and Symbolic-to-Visual Drawing with Gemma-4-E4B.} Each group shows the input, ground truth in green, and predictions in blue before training (Baseline) and after (Ours).}
\label{fig:training-gemma4b}
\end{figure*}

\begin{figure*}[p]
\centering
\includegraphics[width=\textwidth]{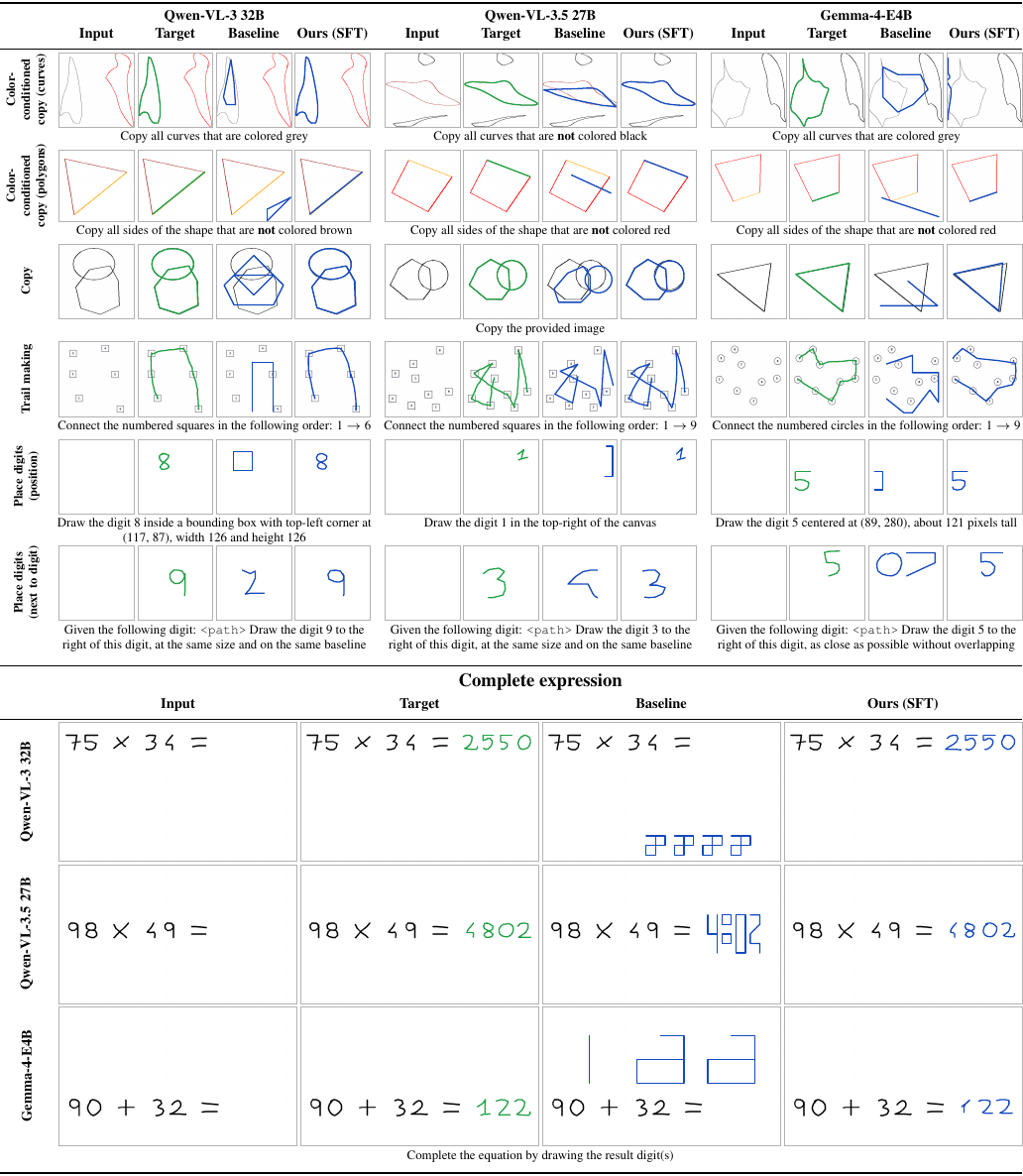}
\caption{\textbf{Training tasks, \qwenThreeZero{}, \qwenThreeFive{} and \gemmaFour{} before and after SFT.} Target in \textcolor{gtgreen}{green}, predictions in \textcolor{predblue}{blue}.}
\label{fig:gallery-sft}
\end{figure*}

\cref{fig:training-qwen35a,fig:training-qwen35b,fig:training-qwen3vla,fig:training-qwen3vlb,fig:training-gemma4a,fig:training-gemma4b} show held-out samples from every training task family for each of our three models, next to the same backbone before any training; ours come from the final checkpoint after on-policy distillation.
\cref{fig:gallery-sft} shows selected samples after SFT only.

\subsection{Benchmark Tasks}
\label{app:qualitative_benchmark}
\begin{figure*}[p]
\centering
\includegraphics[width=\textwidth]{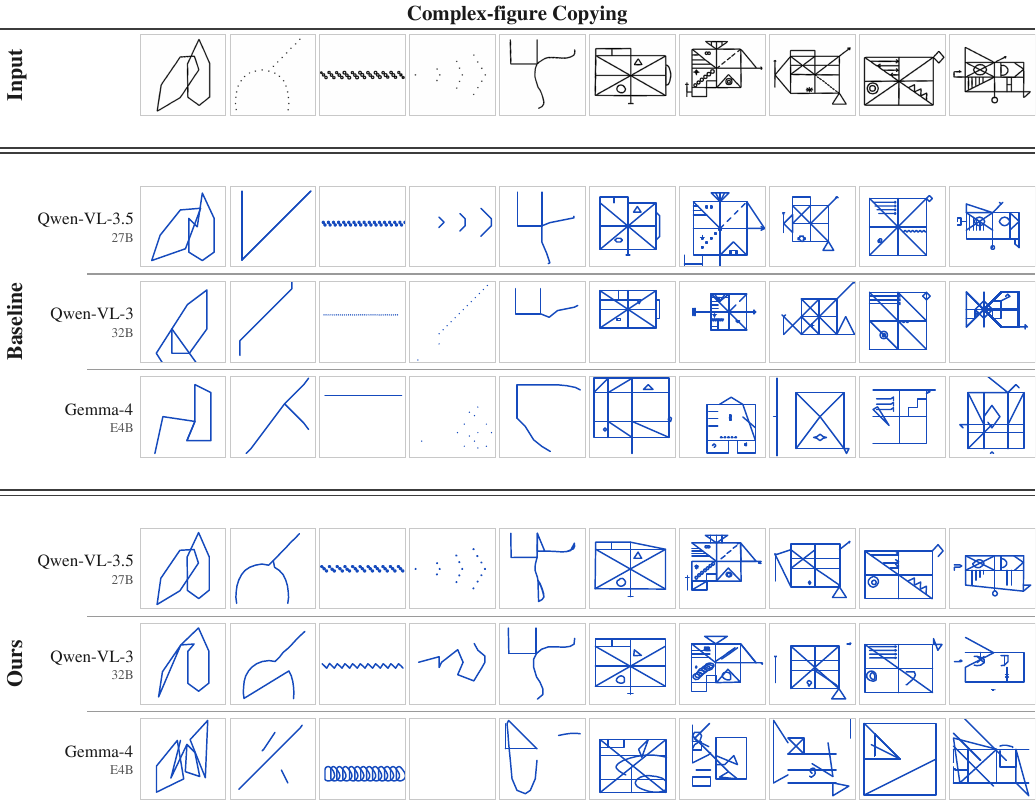}
\caption{\textbf{Examples from Complex-Figure Copying.} The top row shows the reference figures, followed by each backbone's predictions before training (Baseline) and after (Ours), shown in blue.}
\label{fig:gallery-figure_copying}
\end{figure*}

\begin{figure*}[p]
\centering
\includegraphics[width=\textwidth]{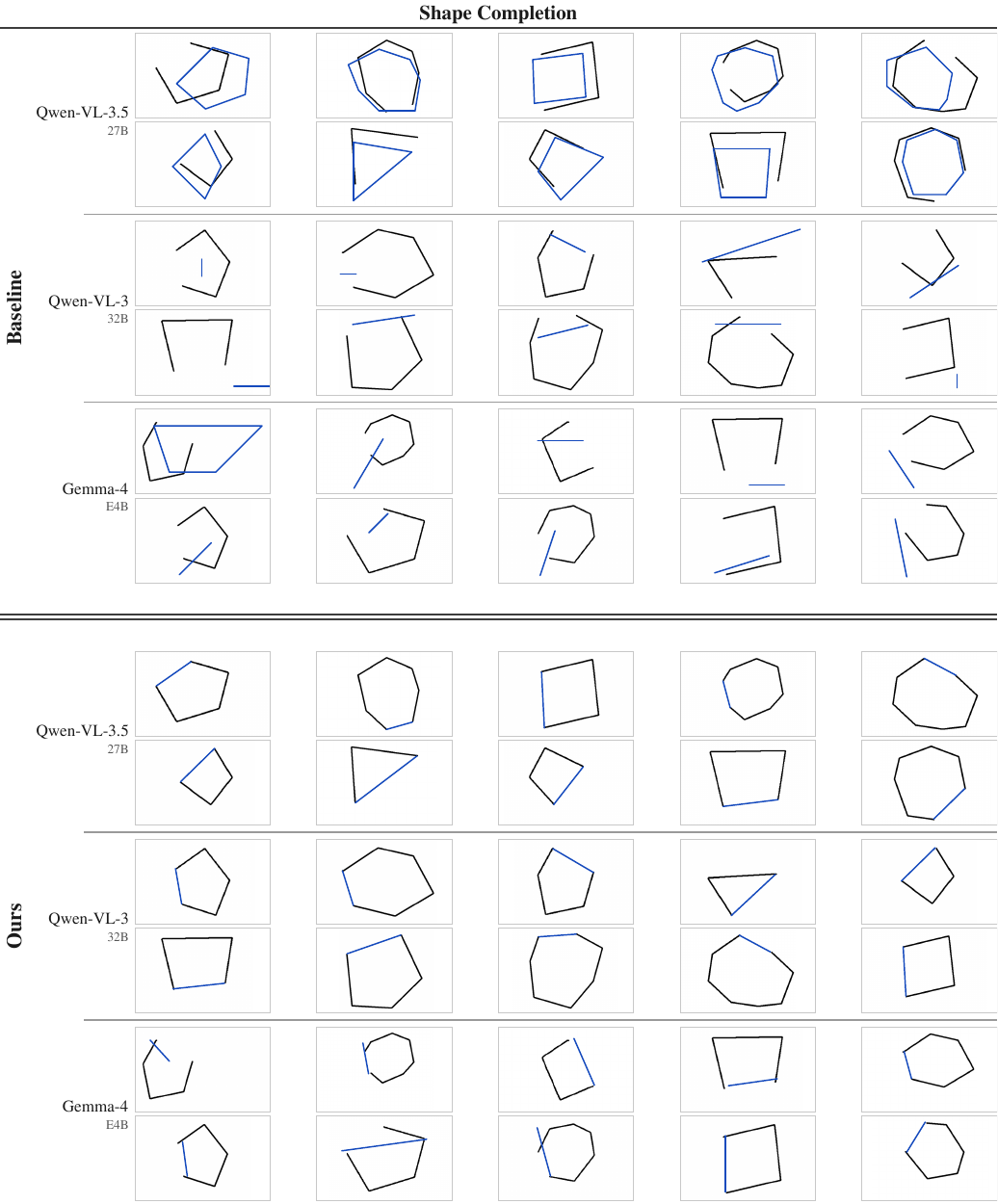}
\caption{\textbf{Examples from Shape Completion.} Blue strokes show each backbone's predictions over the input image, before training (Baseline) and after (Ours).}
\label{fig:gallery-complete_easy_shapes}
\end{figure*}

\begin{figure*}[p]
\centering
\includegraphics[width=\textwidth]{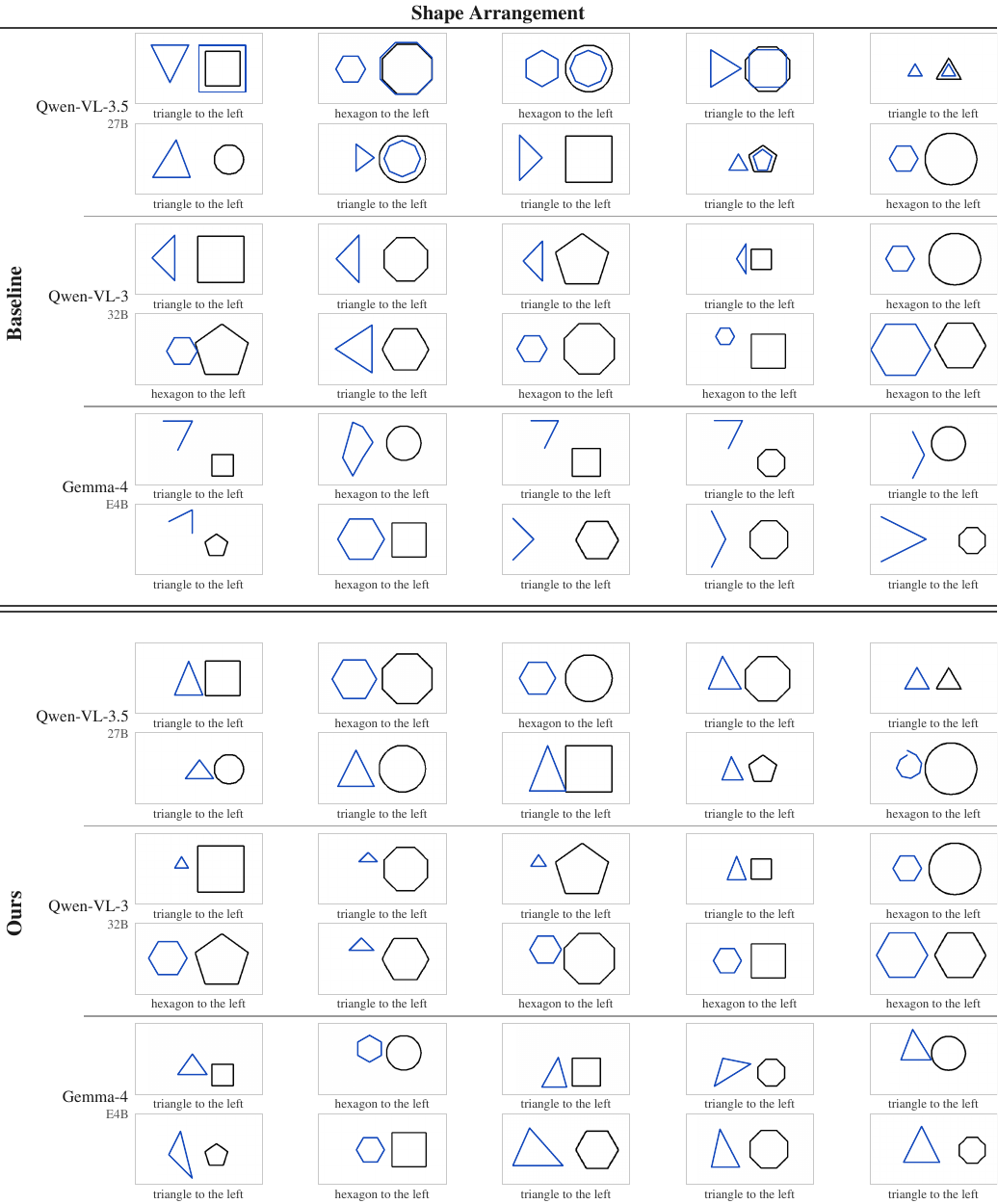}
\caption{\textbf{Examples from Shape Arrangement.} Blue strokes show each backbone's predictions over the input image, before training (Baseline) and after (Ours).}
\label{fig:gallery-shape_arrangements}
\end{figure*}

\begin{figure*}[p]
\centering
\includegraphics[width=\textwidth]{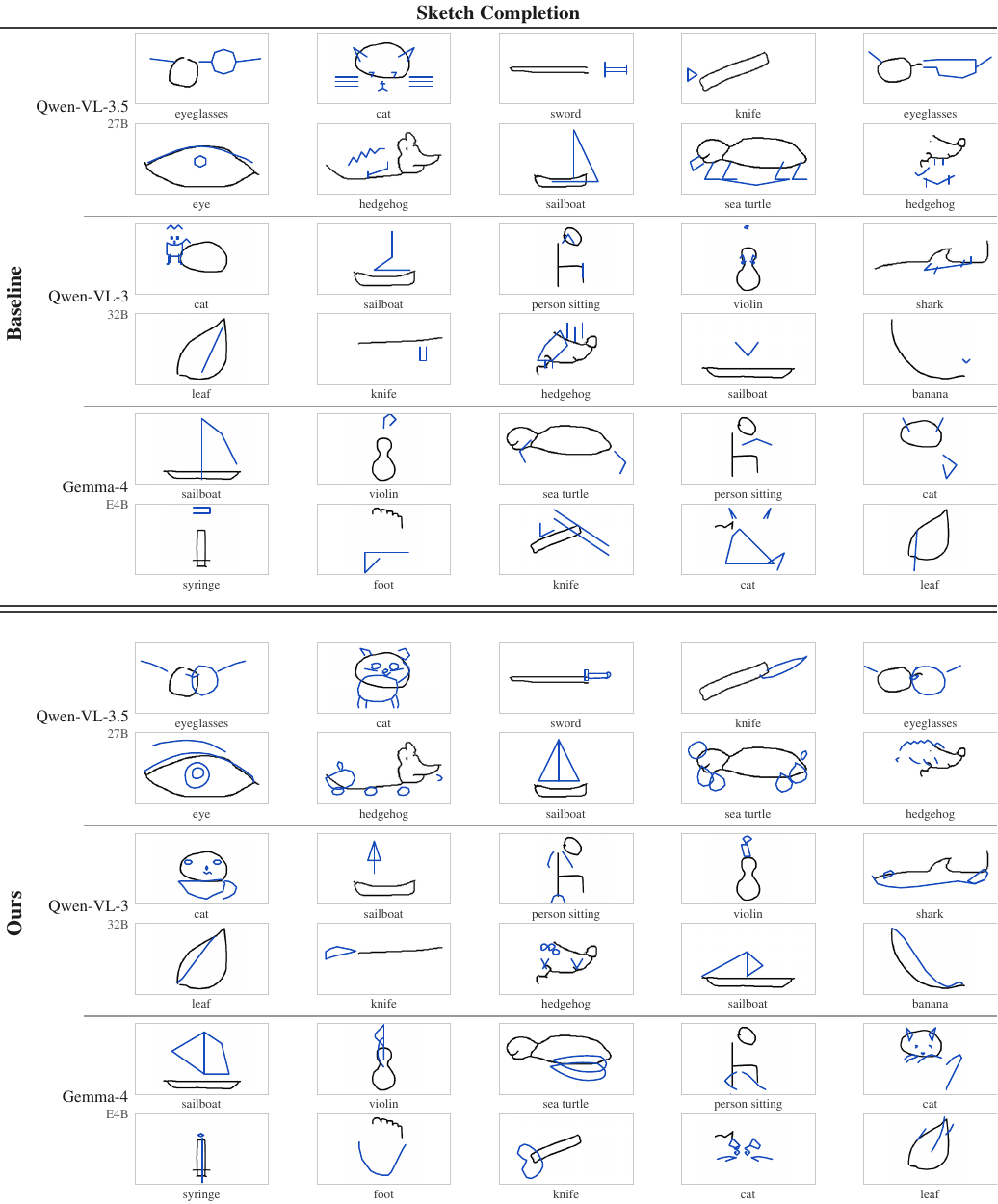}
\caption{\textbf{Examples from Sketch Completion.} Blue strokes show how each backbone completes the partial sketch, before training (Baseline) and after (Ours).}
\label{fig:gallery-sketch_completion}
\end{figure*}

\begin{figure*}[p]
\centering
\includegraphics[width=\textwidth]{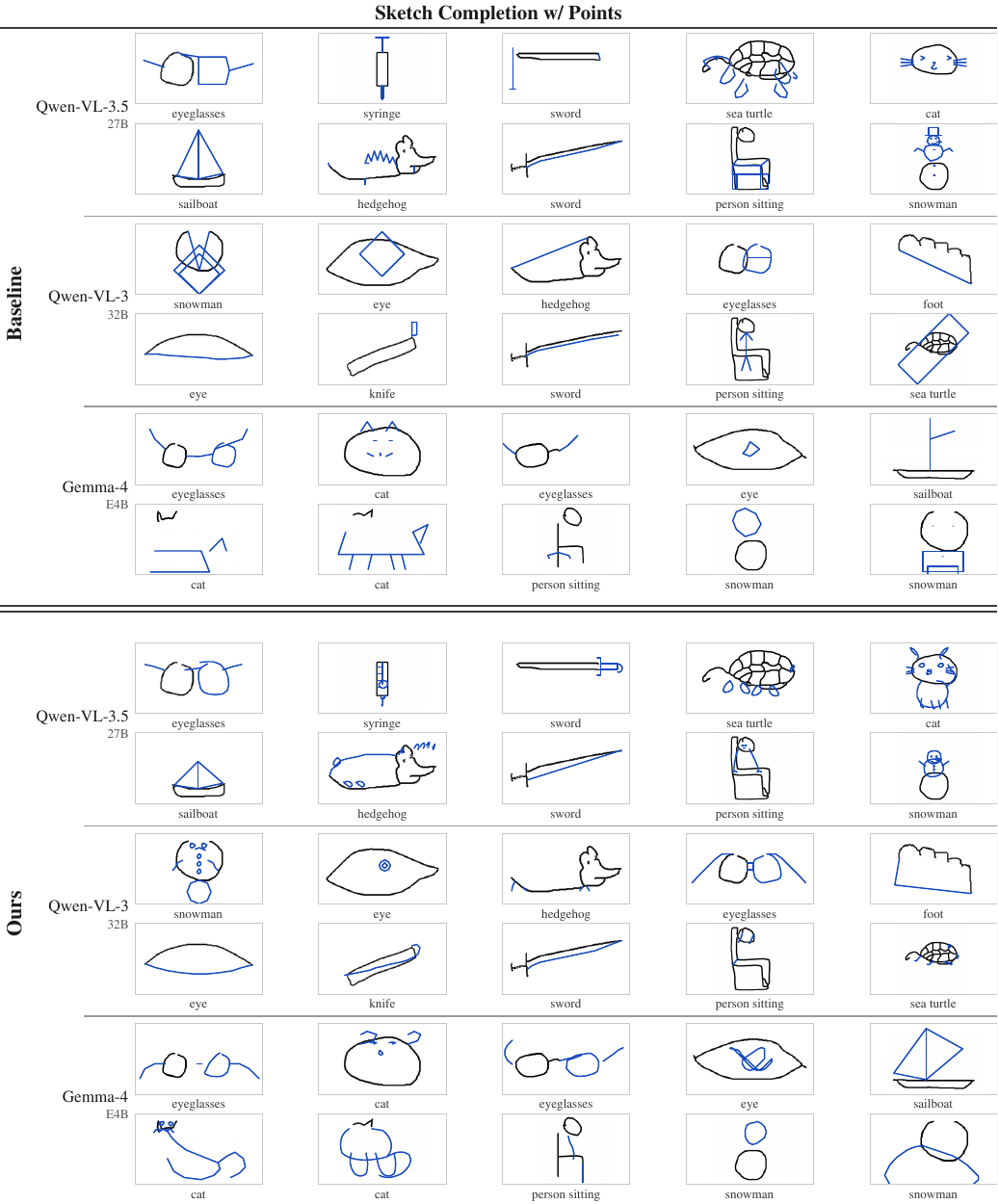}
\caption{\textbf{Examples from Sketch Completion w/ Points.} Models also receive the input stroke coordinates; blue strokes show their completions before training (Baseline) and after (Ours).}
\label{fig:gallery-sketch_completion_with_points}
\end{figure*}

\begin{figure*}[p]
\centering
\includegraphics[width=\textwidth]{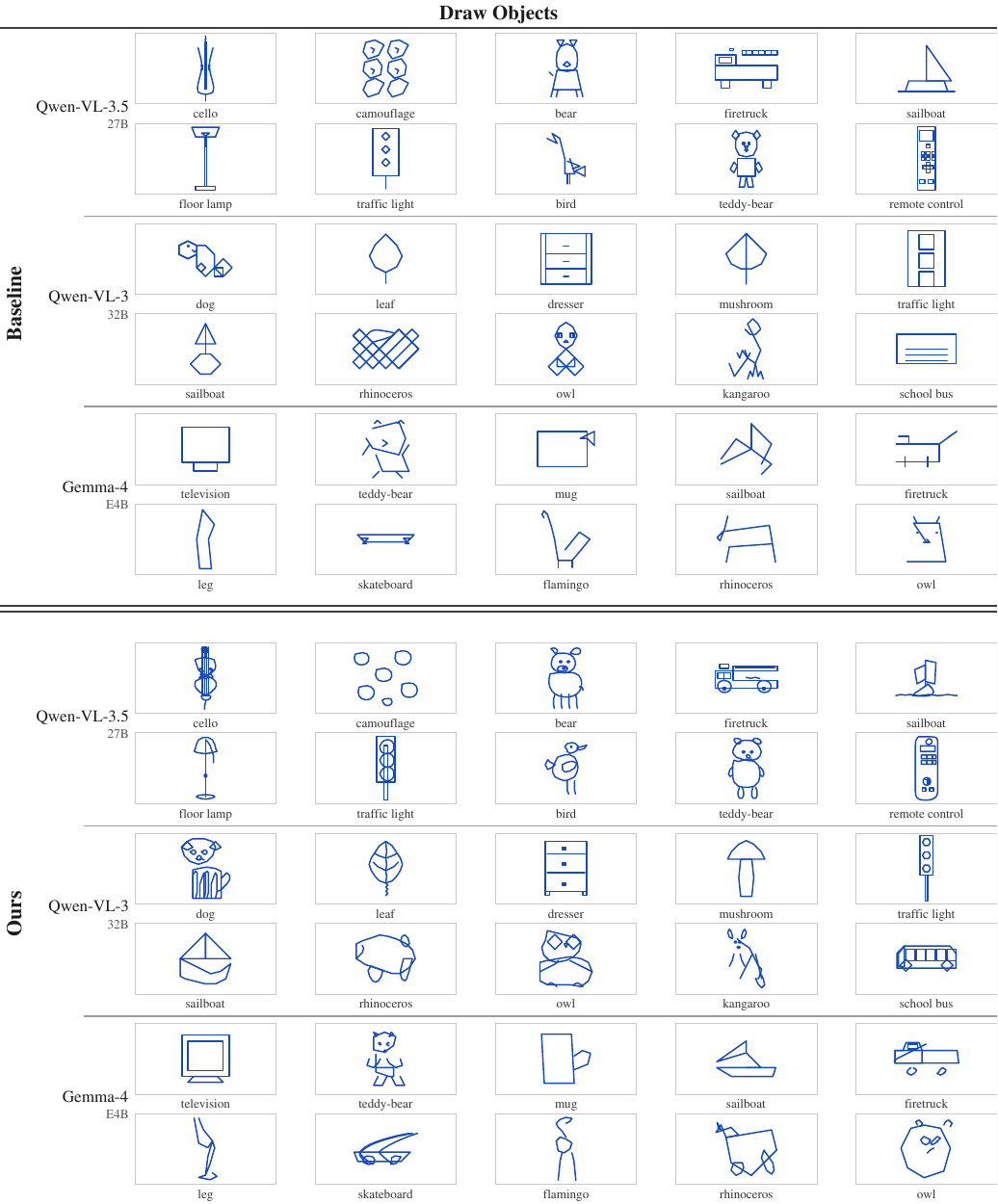}
\caption{\textbf{Examples from Draw Objects.} Blue strokes show sketches generated from object names, before training (Baseline) and after (Ours).}
\label{fig:gallery-draw_common_objects}
\end{figure*}

\begin{figure*}[p]
\centering
\includegraphics[width=\textwidth]{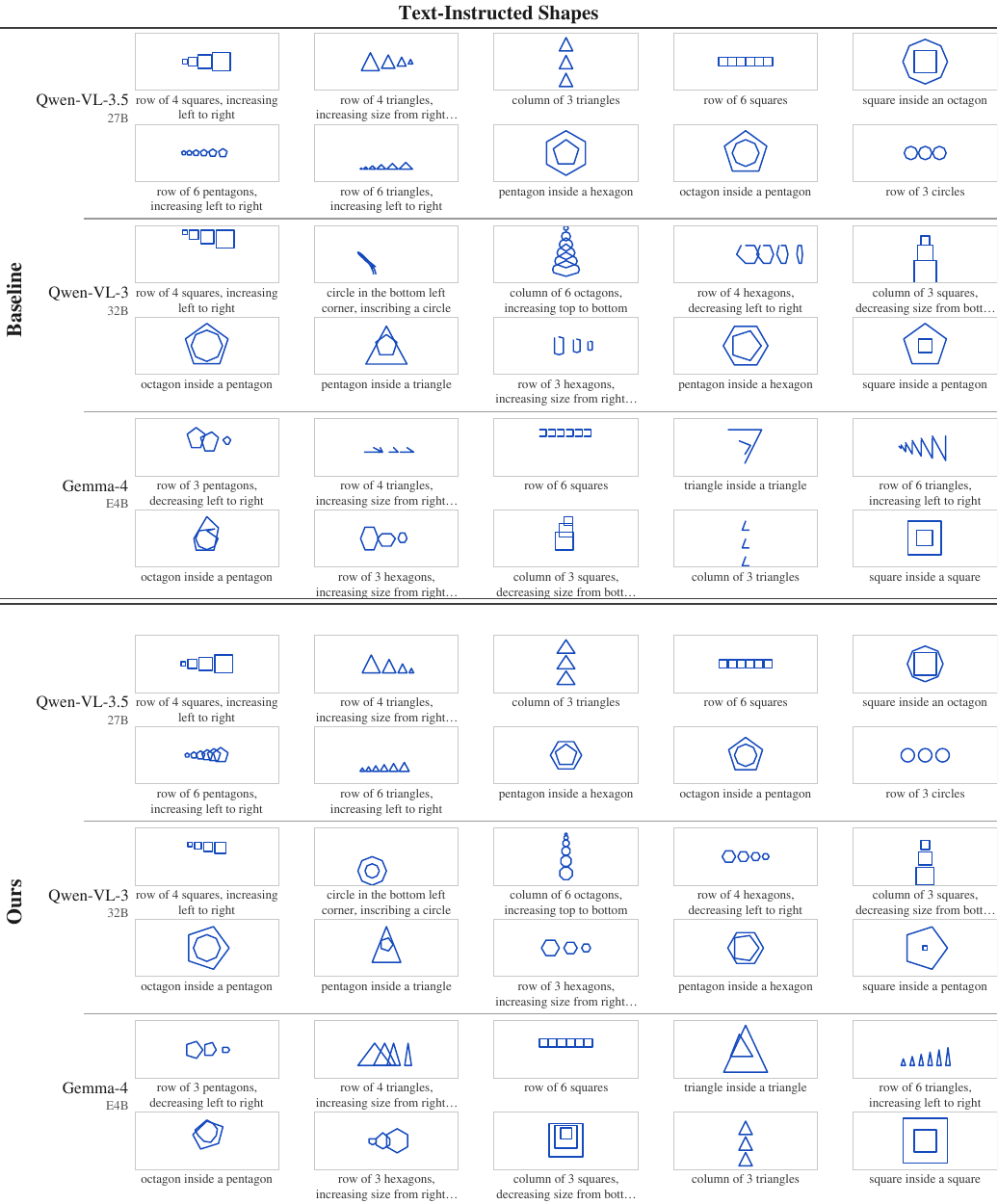}
\caption{\textbf{Examples from Text-Instructed Shapes.} Blue strokes show drawings generated from the instructions below each example, before training (Baseline) and after (Ours).}
\label{fig:gallery-text_instructed_shapes}
\end{figure*}

\begin{figure*}[p]
\centering
\includegraphics[width=\textwidth]{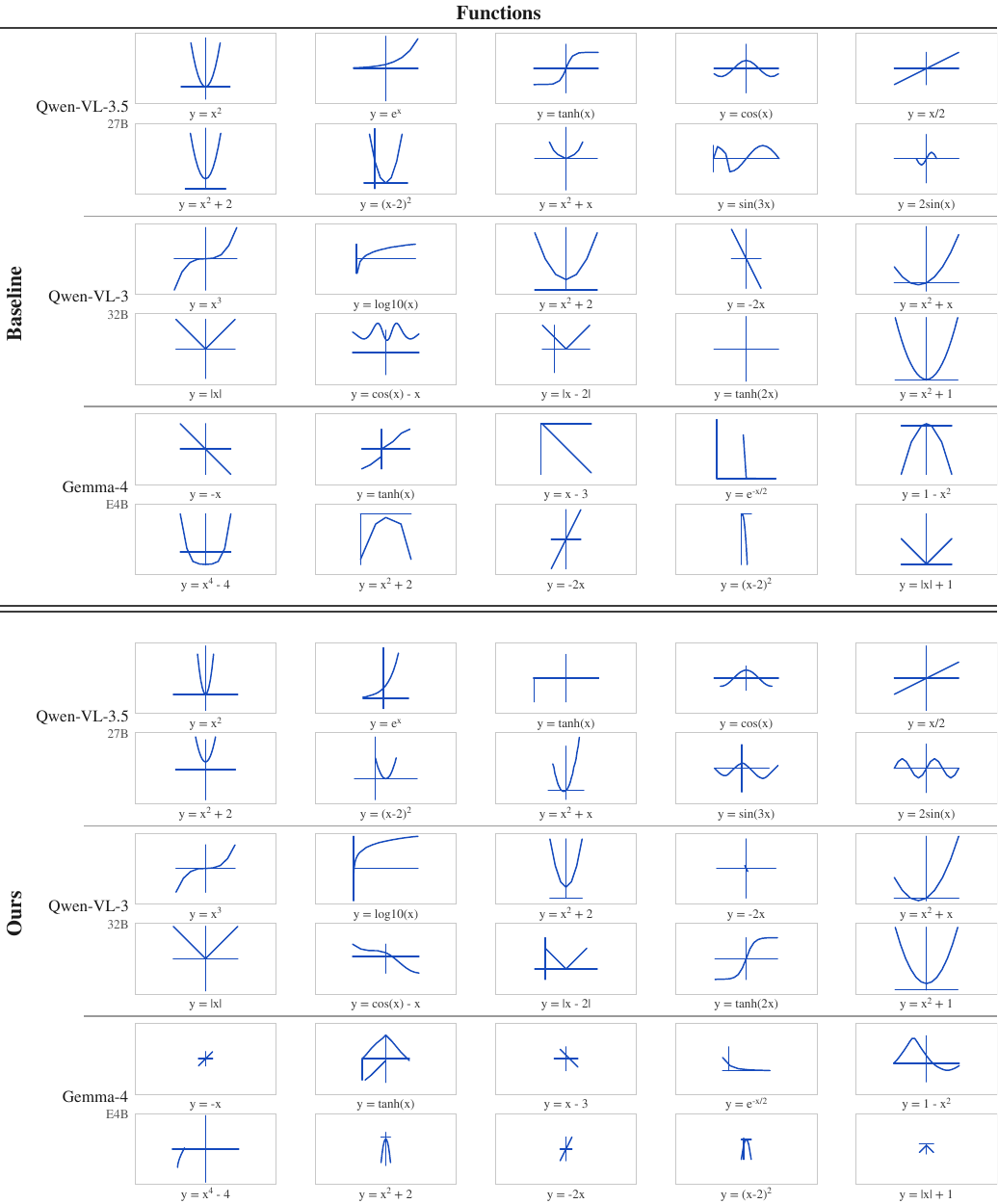}
\caption{\textbf{Examples from Functions.} Blue strokes show plots of the specified functions, before training (Baseline) and after (Ours).}
\label{fig:gallery-functions}
\end{figure*}

\begin{figure*}[p]
\centering
\includegraphics[width=\textwidth]{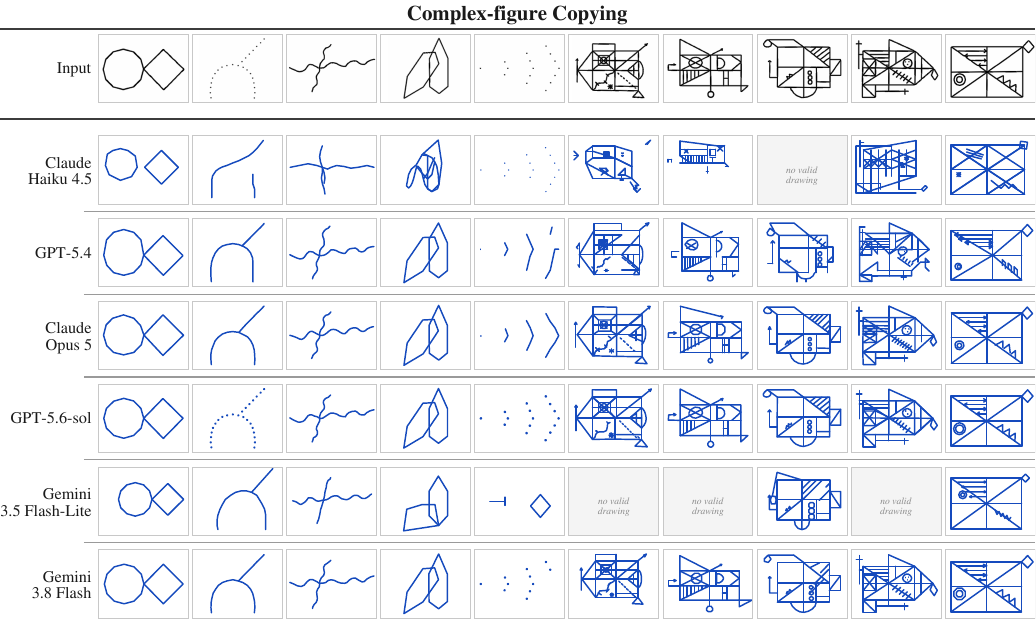}
\caption{\textbf{Examples from Complex-Figure Copying with commercial models.} The top row shows the reference figures, followed by each model's predictions in blue.}
\label{fig:closed-figure_copying}
\end{figure*}

\begin{figure*}[p]
\centering
\includegraphics[width=\textwidth]{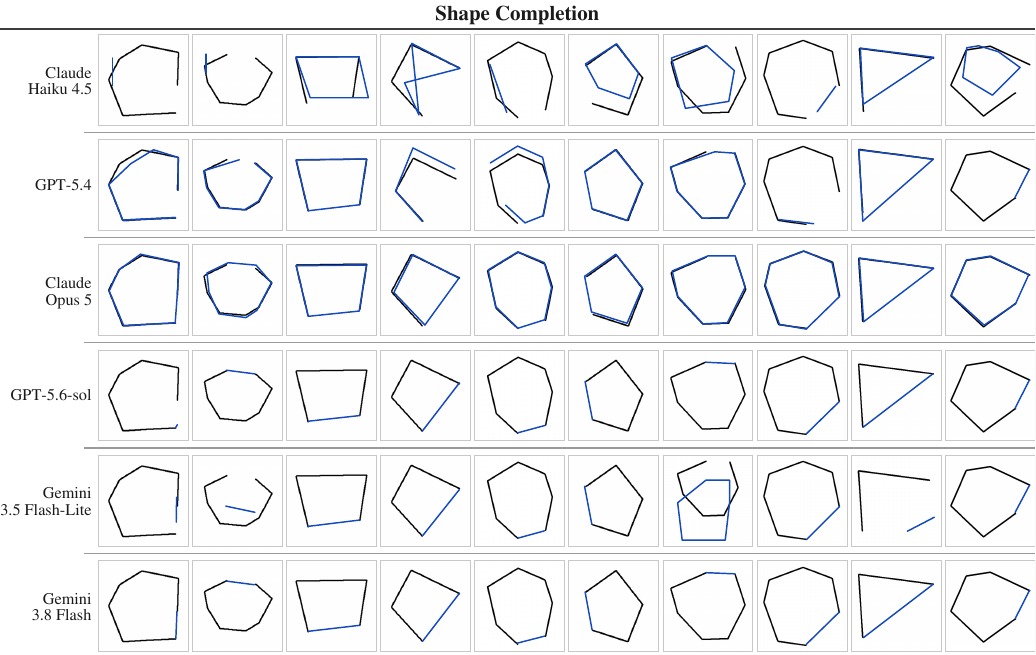}
\caption{\textbf{Examples from Shape Completion with commercial models.} Blue strokes show each model's predictions over the input image.}
\label{fig:closed-complete_easy_shapes}
\end{figure*}

\begin{figure*}[p]
\centering
\includegraphics[width=\textwidth]{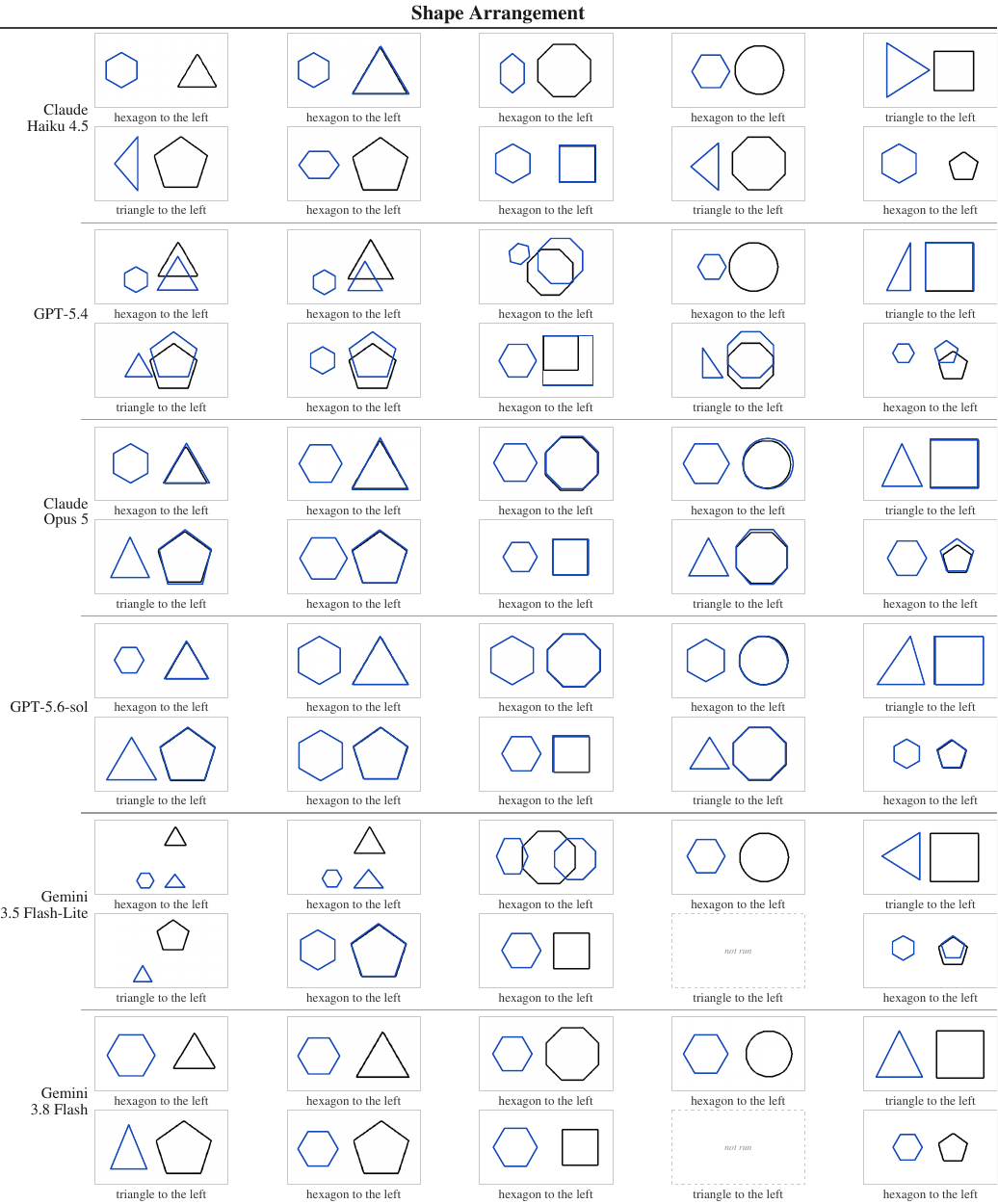}
\caption{\textbf{Examples from Shape Arrangement with commercial models.} Blue strokes show each model's predictions over the input image.}
\label{fig:closed-shape_arrangements}
\end{figure*}

\begin{figure*}[p]
\centering
\includegraphics[width=\textwidth]{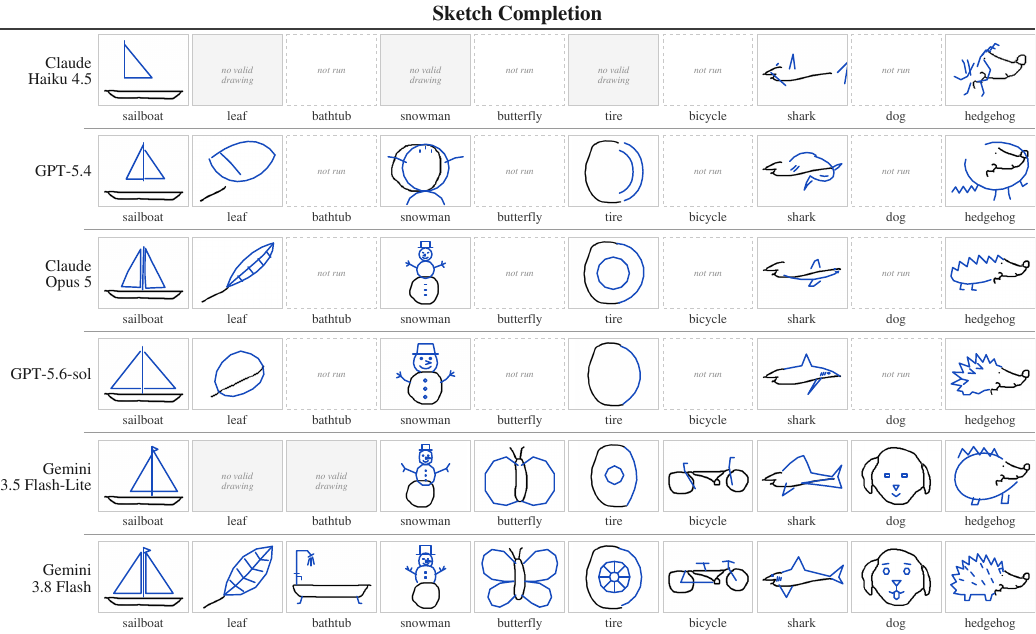}
\caption{\textbf{Examples from Sketch Completion with commercial models.} Blue strokes show how each model completes the partial sketch.}
\label{fig:closed-sketch_completion}
\end{figure*}

\begin{figure*}[p]
\centering
\includegraphics[width=\textwidth]{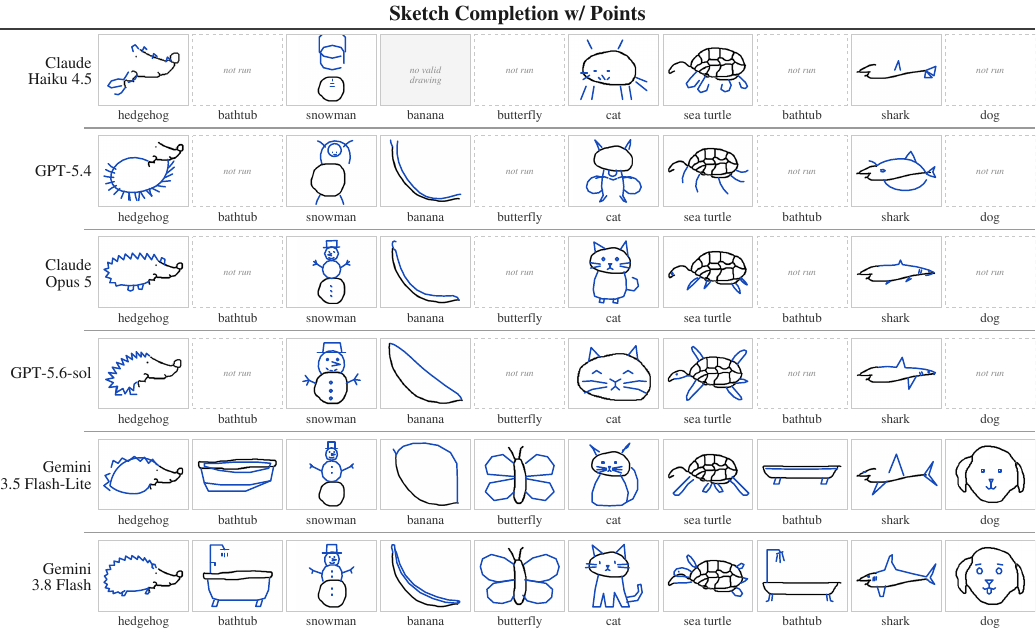}
\caption{\textbf{Examples from Sketch Completion w/ Points with commercial models.} Models also receive the input stroke coordinates; blue strokes show their completions.}
\label{fig:closed-sketch_completion_with_points}
\end{figure*}

\begin{figure*}[p]
\centering
\includegraphics[width=\textwidth]{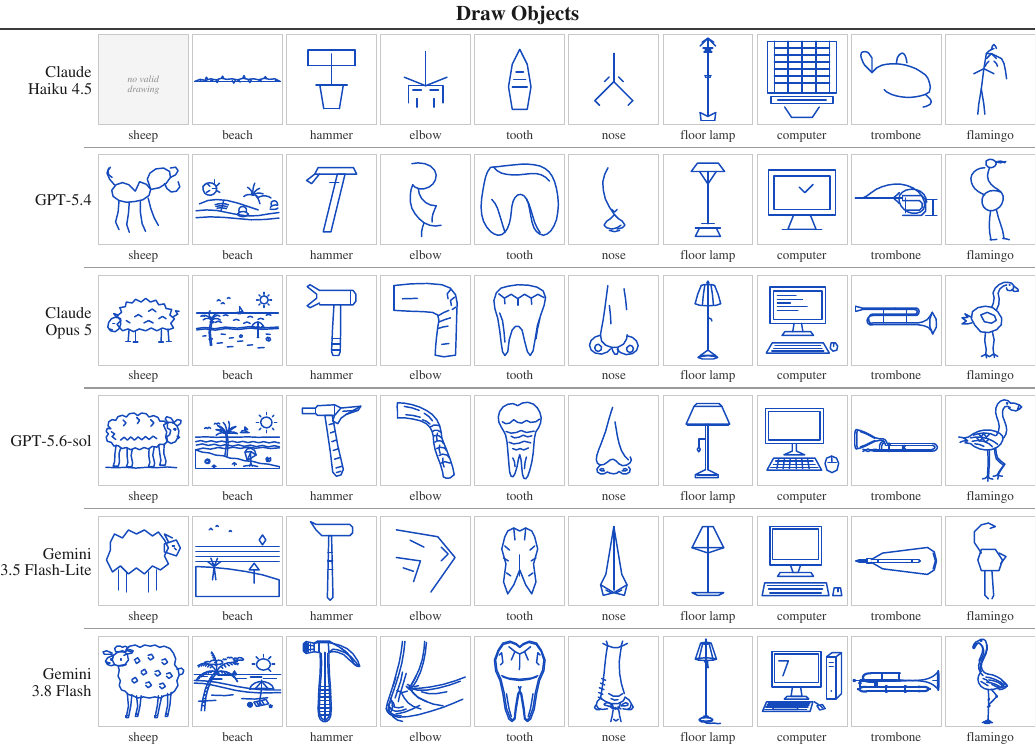}
\caption{\textbf{Examples from Draw Objects with commercial models.} Blue strokes show sketches generated from the object names below each example.}
\label{fig:closed-draw_common_objects}
\end{figure*}

\begin{figure*}[p]
\centering
\includegraphics[width=\textwidth]{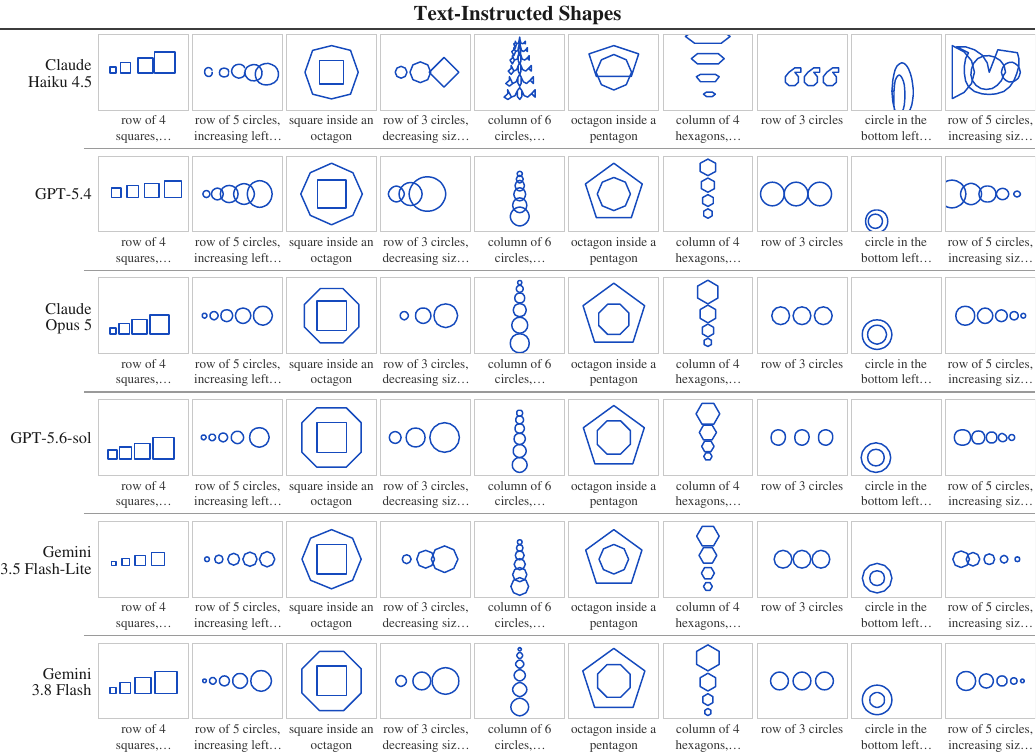}
\caption{\textbf{Examples from Text-Instructed Shapes with commercial models.} Blue strokes show drawings generated from the instructions below each example.}
\label{fig:closed-text_instructed_shapes}
\end{figure*}

\begin{figure*}[p]
\centering
\includegraphics[width=\textwidth]{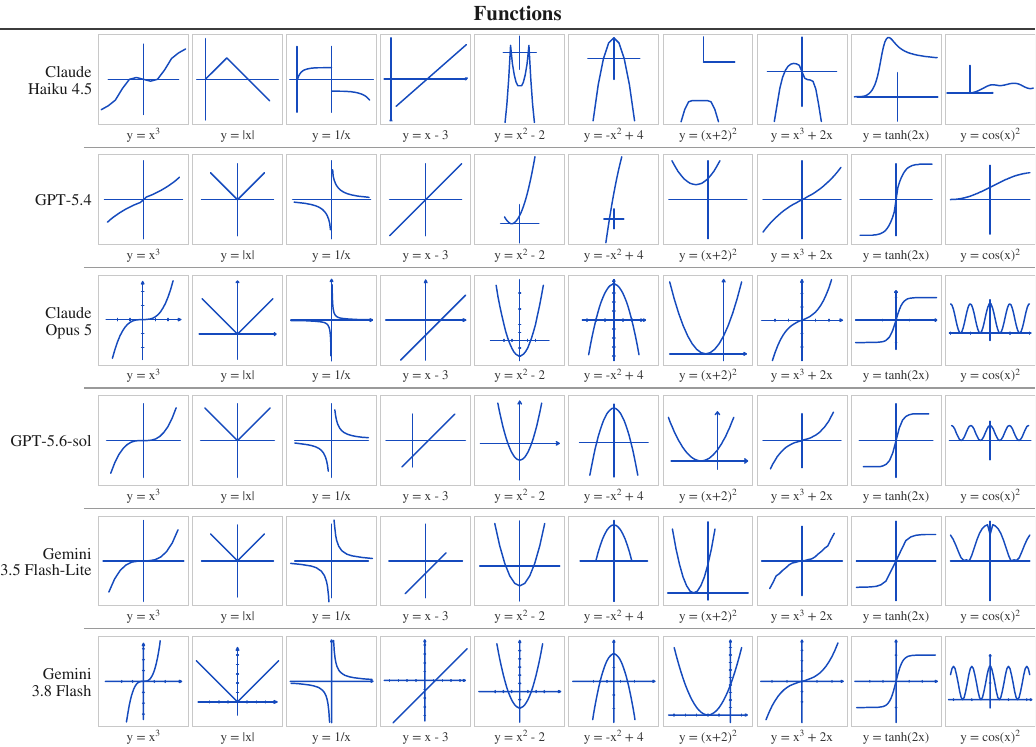}
\caption{\textbf{Examples from Functions with commercial models.} Blue strokes show plots of the functions specified below each example.}
\label{fig:closed-functions}
\end{figure*}

\cref{fig:gallery-figure_copying,fig:gallery-complete_easy_shapes,fig:gallery-shape_arrangements,fig:gallery-sketch_completion,fig:gallery-sketch_completion_with_points,fig:gallery-draw_common_objects,fig:gallery-text_instructed_shapes,fig:gallery-functions} compare the three backbones before and after our training on every benchmark task, and \cref{fig:closed-figure_copying,fig:closed-complete_easy_shapes,fig:closed-shape_arrangements,fig:closed-sketch_completion,fig:closed-sketch_completion_with_points,fig:closed-draw_common_objects,fig:closed-text_instructed_shapes,fig:closed-functions} show the six commercial models. In these figures, \emph{not run} denotes samples on which a model was not evaluated, and \emph{no valid drawing} denotes outputs that could not be parsed or rendered.


\end{document}